\documentclass{article}
\usepackage{iftex}
\ifPDFTeX
\fi
\ifLuaTeX
  \pdfvariable minorversion=7
\fi
\usepackage{exabs_preprint,times}
\usepackage[T1]{fontenc}
\ifPDFTeX
  \usepackage[utf8]{inputenc}
\fi
\usepackage{amsmath,amssymb,booktabs,tabularx,longtable,array,graphicx,xcolor}
\usepackage{colortbl}
\usepackage{ltcaption}
\usepackage{needspace}
\usepackage{placeins}
\usepackage{float}
\usepackage{wrapfig}
\usepackage{capt-of}
\usepackage{microtype}
\usepackage[hidelinks,hypertexnames=false]{hyperref}
\usepackage{xurl}
\hypersetup{pdftitle={ExAbs-JEPA: Learning Execution-Aware Abstractions for Hierarchical World Models},pdfauthor={Junhao Chen, Zhen Tian, Ling Chen, Liangjian Wen, Xia Hua, Richard Yu}}

\makeatletter
\newcommand{\AM@tablecaption}[2]{%
  \vskip\abovecaptionskip
  {\raggedright\noindent #1: #2\par}%
  \vskip\belowcaptionskip
}
\AddToHook{env/table/begin}{\let\@makecaption\AM@tablecaption}
\AddToHook{env/wraptable/begin}{\let\@makecaption\AM@tablecaption}
\makeatother
\newcommand{\AMtablenotemark}{\textsuperscript{\ensuremath{\ast}}}

\newcommand{\AMinputrows}[1]{\csname @@input\endcsname #1 }
\newcommand{\AMresulttable}{%
  \small
  \setlength{\tabcolsep}{5pt}%
  \renewcommand{\arraystretch}{1.12}%
}
\newcommand{\AMschematable}{%
  \small
  \setlength{\tabcolsep}{5pt}%
  \renewcommand{\arraystretch}{1.12}%
  \setlength{\LTpre}{4pt}%
  \setlength{\LTpost}{4pt}%
}
\newcommand{\AMtablenotes}[1]{%
  \par\vspace{2pt}%
  \begingroup
  \footnotesize
  \raggedright
  \setlength{\parskip}{0pt}%
  \noindent#1\par
  \endgroup
}

\newcolumntype{L}[1]{>{\hsize=#1\hsize\linewidth=\hsize\raggedright\arraybackslash}X}
\newcolumntype{C}[1]{>{\hsize=#1\hsize\linewidth=\hsize\centering\arraybackslash}X}

\usepackage{exabs_author_block}
\title{ExAbs-JEPA: Learning Execution-Aware\\Abstractions for Hierarchical World Models}
\author{%
{\normalfont\normalsize\bfseries
\hbox to\textwidth{%
Junhao Chen\textsuperscript{1,2}\hfil
Zhen Tian\textsuperscript{1,\textdagger}\hfil
Ling Chen\textsuperscript{1,2}\hfil
Liangjian Wen\textsuperscript{3}\hfil
Xia Hua\textsuperscript{4}\hfil
Richard Yu\textsuperscript{5}}\endgraf}
\vspace{4pt}
{\normalfont\small
\textsuperscript{1} Guangdong Laboratory of Artificial Intelligence and Digital Economy (SZ)\quad
\textsuperscript{2} Shenzhen University\\[1pt]
\textsuperscript{3} Southwestern University of Finance and Economics\quad
\textsuperscript{4} Shanghai University\quad
\textsuperscript{5} Carleton University\endgraf}}
\begin{document}
\raggedbottom
\maketitle
\begingroup
\setlength{\textfloatsep}{9pt plus 2pt minus 2pt}
\setlength{\floatsep}{7pt plus 2pt minus 2pt}
\setlength{\intextsep}{7pt plus 2pt minus 2pt}
\begin{abstract}
Hierarchical world models extend planning horizons by letting a high-level model propose waypoints for a short-horizon controller to reach. Their temporal abstractions, however, are typically learned from offline trajectories without regard to the controller that must realize them: a transition that is easy to predict may be infeasible for the controller within its budget, and similarity between full latent states can overlook the specific change a waypoint requests. In \emph{execution-aware abstraction learning} (ExAbs), the controller shapes both what the hierarchy learns to request and how each request is pursued. Trained on closed-loop outcomes, an Achievability Model (AM) estimates the probability that the controller reaches a waypoint within budget. AM uses these estimates to select segment boundaries for high-level training and to score candidate waypoints during planning. Planner-Executor Transition Abstraction Learning (PETAL) distills the decisions of a frozen planner into compact, source-relative effect representations, so that local search can compare requested and predicted changes while retaining the waypoint anchor. Collecting AM labels with the PETAL-enabled controller ties the learned temporal units to the executor that carries them out. Across seven primary simulated tasks on four world-model backbones and three physical-robot tasks, ExAbs improves success over the hierarchical baseline without lengthening the local planning horizon. Success rises from 77.5\% to 90.0\% on hard Maze queries and from 0\% to 21.7\% on sequential Button--Window trials. In separate ablations, learned effects improve on the waypoint anchor alone, and training AM on the deployed controller's own outcomes improves success across all four settings tested.
\end{abstract}

\section{Introduction}
\label{sec:introduction}
When a vase blocks the direct path to a cup, the reach may begin with a sideways movement. A useful intermediate target lies within the arm's reach and leaves a clear path to the cup. Such plans are not formed by the cortex alone: during movement preparation, motor cortex and cerebellum interact in a closed loop \citep{gao2018corticocerebellar}, and the cerebellum is thought to supply internal models that predict the consequences of motor commands \citep{wolpert1998internal,miall2007state}. Plans are thus shaped by what the motor system can execute, and execution follows the change the plan requests.

Hierarchical world models adopt a similar division of labor. Joint-embedding and latent world models learn task-agnostic dynamics from reward-free trajectories and solve downstream goals at deployment by planning in latent space \citep{zhou2025dinowm,assran2025vjepa2,sobal2025pldm,maes2026lewm}, but search spaces expand and rollout errors compound as horizons lengthen \citep{nair2020hierarchicalforesight,gurtler2025splates}. Hierarchies extend reach by pairing a high-level predictor of temporally extended transitions with a short-horizon controller that plans primitive actions toward intermediate waypoints \citep{gumbsch2024thick,zhang2026hwm,zhang2026hjepa}. Unlike the cortico-cerebellar loop, however, existing world-model hierarchies typically learn temporal abstractions through offline sequence prediction without feedback from the controller that carries out each request. This leaves two coupled gaps between what the high level requests and what the controller realizes.

The first gap concerns \emph{which transitions to request}. Unsupervised predictive hierarchies derive temporal units from adaptive intervals, predictable events, or context switches \citep{neitz2018asi,jayaraman2019tap,gumbsch2024thick}, yet offline-predictable transitions need not be reproducible by the controller within budget \citep{caselli2026hilewm}. Supervised hierarchies instead guide subgoals via discrete symbolic predicates \citep{liang2025visualpredicator,wang2026unipred}, actor hierarchies \citep{hafner2022director}, online subgoal relabeling \citep{nachum2018hiro,levy2019hac}, or offline trajectory supervision via relay imitation \citep{gupta2020relay}, goal-conditioned values \citep{park2023hiql}, and survival models \citep{nguimatsiatiofack2026svl}. Symbolic predicates, however, require discrete relational abstractions, while trajectory-supervised policies reflect dataset timing or actor values unavailable to world-model planners. Because offline boundaries define both the encoded macro-actions and the high-level prediction targets, grounding those units requires closed-loop feedback from the controller that executes them.

\begin{figure}[t]
\centering
\includegraphics[width=\linewidth]{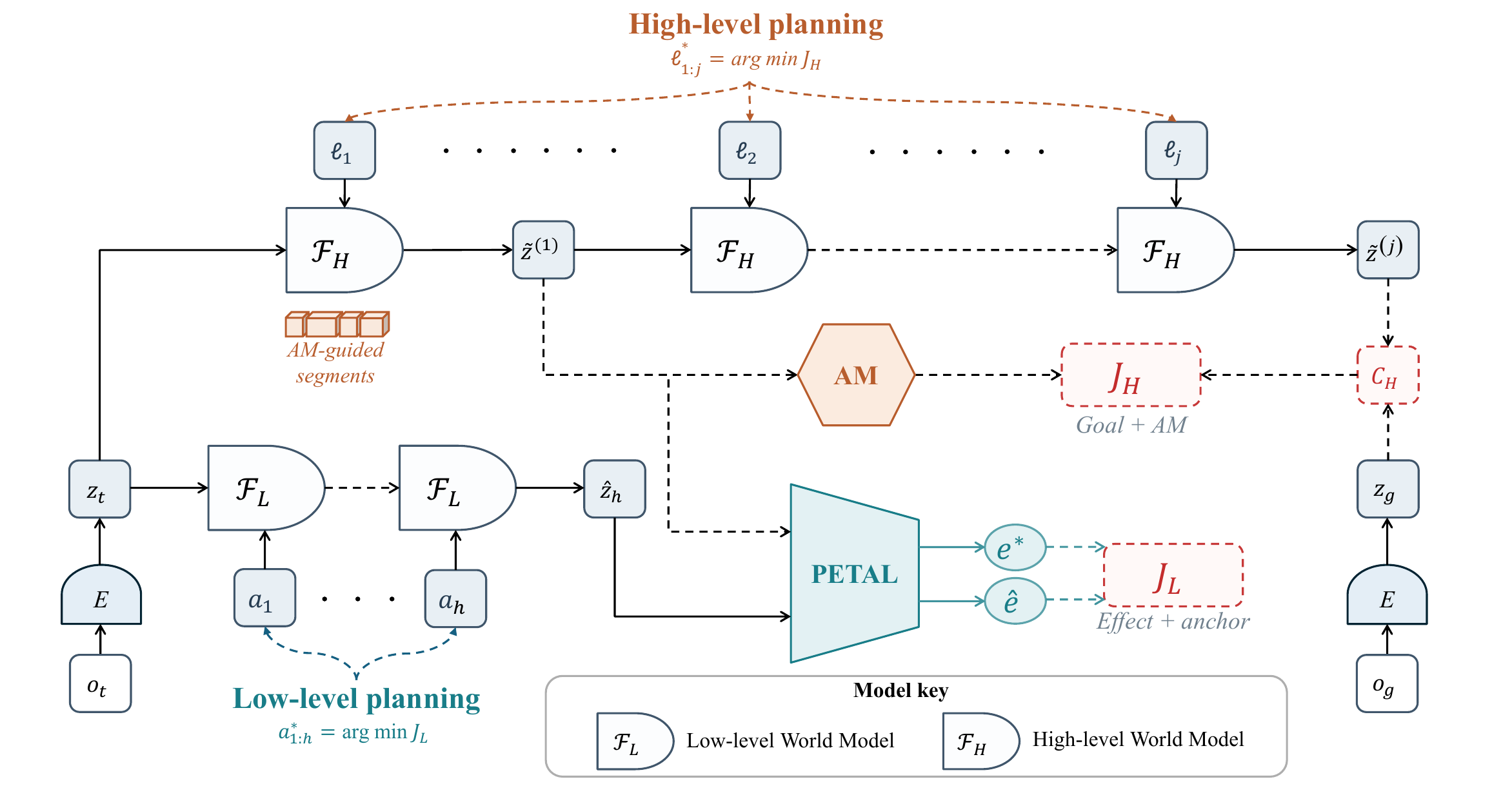}
\caption{\textbf{Execution-aware hierarchical control.}
An encoder $E$ maps the current observation $o_t$ and the goal observation $o_g$ to latents $z_t$ and $z_g$.
The high-level predictor $\mathcal F_H$ predicts the latent $\tilde z^{(j)}$ reached after a macro-action $\ell$, and high-level search minimizes the cost $J_H$.
Within $J_H$, the goal term $C_H$ measures the discrepancy between this latent and $z_g$, and the achievability model (AM) supplies a completion term.
The low-level predictor $\mathcal F_L$ predicts the latent $\hat z_h$ reached by primitive actions over the horizon $h$, and low-level search minimizes the cost $J_L$.
Planner--executor transition abstraction learning (PETAL) compares the requested effect $e^*$ with the predicted effect $\hat e$, while an anchor penalizes endpoint error to the waypoint.}
\label{fig:core}
\end{figure}

The second gap concerns \emph{how a request is pursued}. Self-supervised visual latents preserve the full scene, not just the part an action changes. Full-state distances can depend on the static background even when all candidates share it. The high-level predictor proposes a waypoint over a variable horizon, while the low-level predictor estimates candidate endpoints over a short, fixed horizon. Their predictions can therefore differ for reasons unrelated to the requested change. Over a short local horizon, candidates that stall near an obstacle and candidates that initiate a detour around it can also end at similar latent distances from the waypoint. Goal metrics \citep{srinivas2018upn} and temporal embeddings \citep{park2024hilp} reshape global state distances, whereas local search over a frozen world model needs to compare the \emph{requested transition effect} with the \emph{predicted effect} of each candidate action.

In \emph{execution-aware abstraction learning} (ExAbs), the local controller shapes both what the hierarchy requests and how each request is pursued, without external subgoal labels, symbolic predicates, or task rewards (Figure~\ref{fig:core}). Downward from plan to action, Planner-Executor Transition Abstraction Learning (PETAL) distills frozen-planner decisions into compact, source-relative effect representations while retaining the waypoint as a destination anchor. Upward from action to plan, an Achievability Model (AM) learns from closed-loop outcomes of this PETAL-enabled executor the probability of completing a waypoint within budget, selecting offline training boundaries and scoring waypoints online (Figure~\ref{fig:learning}).

The evaluation spans seven primary simulated tasks on four world-model backbones, two extended benchmarks on sequential manipulation and quadruped locomotion, and three physical-robot tasks. These tasks cover blocked routes, adverse dynamics, contact manipulation, and precondition chains. With the same local horizon, ExAbs improves success over the hierarchical baseline across the primary simulation and physical-robot tasks. It also shortens successful executions in Maze, PushT, and Cube. The contributions of this work are threefold.
\begin{enumerate}
\item \textbf{Execution-grounded world-model interface.} ExAbs links high-level planning and local control in a closed loop. High-level waypoints specify the changes the local controller should produce, and the controller's own completion feedback shapes which transitions the hierarchy learns and requests.
\item \textbf{Executor-matched temporal and effect abstractions.} PETAL distills planner decisions into source-relative transition effects. By expressing both the requested and predicted changes relative to the same starting state, PETAL lets the short-horizon controller compare what a high-level waypoint requires with what each candidate action sequence is predicted to achieve. AM models the resulting controller's budget-dependent completion probabilities to segment offline trajectories and guide online planning.
\item \textbf{Empirical and diagnostic evaluation.} The evaluation compares ExAbs with unsupervised hierarchies across four simulation backbones and on an AgileX PiPER arm, and with trajectory-supervised subgoal learners in simulation. ExAbs consistently improves goal-reaching success over the hierarchical baselines. Separate ablations test the learned effect representation and the choice of controller used to label AM training data.
\end{enumerate}

\section{Related Work}
\label{sec:related}
\textbf{Hierarchical world models and structured planning.} Model-based agents use learned latent dynamics for long-horizon planning and policy learning \citep{hafner2019planet,hafner2022director,wu2023daydreamer,hansen2024tdmpc2}. Self-supervised visual world models support planning in learned image representations \citep{zhou2025dinowm,assran2025vjepa2,sobal2025pldm,maes2026lewm,terver2026jepawms}. Prediction accuracy alone is an incomplete measure of a model's utility for control \citep{zhang2026wiw}. Prior work structures long-horizon plans by segmenting skills \citep{kipf2019compile}, detecting context switches \citep{gumbsch2024thick}, or representing action preconditions with neuro-symbolic predicates \citep{liang2025visualpredicator,wang2026unipred}. Among JEPA hierarchies, HWM shares a latent space across levels \citep{zhang2026hwm}, Hi-LeWM applies waypoint-based hierarchical planning to a frozen LeWM low-level model \citep{caselli2026hilewm}, and concurrent H-JEPA learns a representation for each level \citep{zhang2026hjepa}. ExAbs retains a shared latent space and uses the local controller's execution feedback to select high-level training segments and score candidate waypoints at deployment.

\textbf{Supervised subgoal learning and execution competence.} Online hierarchical reinforcement learning aligns subgoals with low-level behavior by relabeling transitions \citep{nachum2018hiro}, testing reachability \citep{levy2019hac,zhang2020hrac}, or segmenting demonstrations using primitive values \citep{singh2025pear}. Affordance-based planners use estimates of skill success to guide selection \citep{pmlr-v205-ichter23a}. Offline hierarchies learn subgoals through relay imitation \citep{gupta2020relay} or use goal-conditioned values for subgoal search and latent subgoal policies \citep{park2023hiql}. Other methods fit dynamical distance or survival models to trajectory data to estimate time to goal \citep{hartikainen2020ddl,nguimatsiatiofack2026svl}. SoRB and LEAP use learned value functions to assess subgoal reachability \citep{eysenbach2019sorb,nasiriany2019leap}. AM estimates the probability of reaching a waypoint within budget from the deployed controller's own attempts, treating timeouts as right-censored observations of the first-hit time.

\textbf{State metrics versus transition-effect representations.} Planning-supervised metrics \citep{srinivas2018upn} and Hilbert embeddings \citep{park2024hilp} learn distances between latent states. In a JEPA world model, the encoder also defines the space in which dynamics are predicted. Distances in that space can reflect static scene context as well as changes in agent or object pose. PETAL keeps the predictive representation fixed and distills planner decisions into source-relative transition effects. Local search retains the waypoint anchor and compares the requested and predicted changes from the same starting state.

\section{Learning Execution-Aware Abstractions}
\label{sec:execution-abstractions}
ExAbs (Figure~\ref{fig:core}) couples the two levels of a hierarchical world model through its local controller. PETAL maps each latent waypoint to the transition change that local search should pursue. AM estimates which waypoints that controller completes within budget, and these estimates select high-level training segments and score plans. Predictive dynamics are learned from reward-free offline trajectories, PETAL is distilled from frozen-planner rollouts, and AM is fitted to closed-loop attempts collected in a preparation stage.

\subsection{Predictive hierarchy}\label{sec:hierarchy}
Given offline observation--action trajectories, we seek to reach the state specified by a goal observation $o_g$ from the current observation $o_t$. An encoder maps both to latents $z_t=E(o_t)$ and $z_g=E(o_g)$. Following the shared-state hierarchy of \citet{zhang2026hwm}, the primitive-action predictor $\mathcal F_L$ and the macro-action predictor $\mathcal F_H$ both predict in this latent space. An encoder $M$ maps variable-length action chunks to fixed-dimensional macro-actions. After backbone adaptation, $E$ and $\mathcal F_L$ are frozen, and AM-selected segments train $M$ and $\mathcal F_H$. High-level search predicts a short sequence of macro-transitions toward $z_g$ and passes its first predicted state to the controller as waypoint $w$. Low-level search plans $h$ actions toward $w$ and executes the first $k\leq h$ before both levels replan from feedback. Full predictor definitions are in Appendix~\ref{app:A}. Success then depends on two questions: whether the controller can complete the requested transition within its budget (Section~\ref{sec:temporal}), and whether its local objective matches the requested change (Section~\ref{sec:effect}).

\subsection{Temporal abstraction from execution feedback}\label{sec:temporal}
AM estimates how likely the local controller is to reach waypoint $w$ from state $z$ within a budget of $B$ actions. In a labeling attempt, $w$ is held fixed while the controller replans from feedback until its waypoint-completion rule first holds after an action. Let $T$ be the number of actions this takes, with $T=\infty$ if completion never occurs; attempts still incomplete at the observation limit are right-censored. AM learns the budget-dependent completion probability
\begin{equation}
q(B\mid z,w)=\Pr(T\leq B\mid z,w)
\label{eq:am-petal-2}
\end{equation}
with a discrete-time survival model trained on first-hit and censored records. Unlike time-to-goal values learned from dataset trajectories \citep{nguimatsiatiofack2026svl} or predictability criteria \citep{gumbsch2024thick}, this distribution describes one fixed controller and is measured by running that controller. Calibration and ensemble disagreement yield separate scores for segmentation and planning (Appendix~\ref{app:B}).

AM then decides where the offline trajectories are cut. Within a trajectory window, each candidate segment $(i,j)$ receives an achievability score $s_{ij}$ computed from $\log q(j-i\mid z_i,z_j)$ after calibration and an ensemble-disagreement penalty (Appendix~\ref{app:B.3}). Dynamic programming selects the boundaries with the highest total score,
\begin{equation}
\max_{t_0<t_1<\dots<t_S}\ \sum_{n=1}^{S}s_{t_{n-1},t_n}
\quad\text{s.t.}\quad d_{\min}\leq t_n-t_{n-1}\leq d_{\max},
\label{eq:am-petal-3}
\end{equation}
where the outer endpoints $t_0,t_S$ of the window and the number of segments $S$ are fixed. The bounds $d_{\min}$ and $d_{\max}$ are the minimum and maximum number of actions allowed in one segment. Fixing the outer endpoints and the segment count prevents a partition from raising its score by covering less of the trajectory or adding waypoints. The selected boundaries determine the primitive-action chunks encoded by $M$ and the observed endpoints predicted by $\mathcal F_H$. $M$ and $\mathcal F_H$ are trained jointly, with AM frozen. Execution feedback thus directly shapes the temporal units of the high-level model (loss and recurrence in Appendices~\ref{app:A} and~\ref{app:C}).

\subsection{Effect-based local control}\label{sec:effect}
To let local search compare the change a waypoint requests rather than full-state proximity alone, PETAL encodes transitions into a compact, source-relative effect space. On spatial latents, a pretrained selector marks the support $\kappa^*$ of the change from $z_t$ to $w$ (Appendix~\ref{app:D.1}); on vector latents, which have no spatial grid, the encoder encodes $(z_t,z')$ directly without spatial masking. Sharing $\kappa^*$ across all candidates, the effect encoder $\Phi$ maps any endpoint $z'$ relative to $z_t$ as
\begin{equation}
e(z')=\Phi(z_t,z';\kappa^*).
\label{eq:am-petal-5}
\end{equation}
The requested effect is $e^*=e(w)$. Candidate $i$ has predicted effect $\hat e_i=e(\hat z_i)$, where $\hat z_i=\mathcal F_L(z_t,\mathbf a_i)$ is the endpoint of its primitive-action sequence $\mathbf a_i$. The low-level model has already rolled out this endpoint, so no extra dynamics call is needed. Effects are compared at the fixed local horizon $h$, whereas variable-length segments define the high-level units.

Each candidate combines two complementary signals: the effect discrepancy $D_i$ (a learned weighted distance between $e^*$ and $\hat e_i$) captures directional and contact agreement, while the anchor $A_i$ (endpoint error to $w$) prevents drift among candidates with similar relative motion. Local search minimizes
\begin{equation}
J_L(i)=\bigl[(1-\omega)A_i+\omega\widetilde D_i\bigr]_++R_i,
\label{eq:am-petal-6}
\end{equation}
where $[x]_+=\max(x,0)$, $\widetilde D_i$ rescales $D_i$ to the anchor's scale, $\omega$ sets the effect weight, and $R_i$ retains non-goal planner costs. Where a shortlist is configured, $\widetilde D_i$ is evaluated on the lowest-anchor candidates while remaining candidates retain $A_i$. In Maze, Two-room, Counterflow, Button--Window, and Button--Drawer, $A_i$ evaluates endpoint error on $\kappa^*$. This replaces path-aggregated costs on Maze, Two-room, and Counterflow, and full-grid endpoint error on the Button tasks. Reach-Wall, PushT, and Cube retain their native endpoint cost as $A_i$ (Appendix~\ref{app:D.2}). The effect compares the predicted endpoint. The anchor penalizes the waypoint error at that same endpoint, so both terms in the local cost ask for the same state.

PETAL learns directly from candidate evaluations of the frozen reference planner on offline states. Whereas the teacher scores full predicted trajectories, PETAL matches those decisions from endpoint effects. Under MPPI \citep{williams2017informationtheoretic}, teacher weights $p^T$ induce an action-sequence update $\Delta\mathbf a^T$, and PETAL's costs induce weights $\hat p$ and an update $\Delta\hat{\mathbf a}$ over the same candidate pool. Averaged over recorded queries, PETAL minimizes
\begin{equation}
\mathcal L_{\mathrm{PETAL}}=D_{\mathrm{KL}}(p^T\Vert \hat p)+\lambda_a\operatorname{MSE}(\Delta\hat{\mathbf a},\Delta\mathbf a^T)+\mathcal L_{\mathrm{aux}},
\label{eq:am-petal-7}
\end{equation}
where the KL term aligns candidate preferences, $\lambda_a$ weights the action-update error, $\operatorname{MSE}(\Delta\hat{\mathbf a},\Delta\mathbf a^T)$ averages squared errors across all entries of the $h$-step action update, and $\mathcal L_{\mathrm{aux}}$ adds elite-ranking, elite-distribution, and terminal-cost matching plus variance--covariance regularization \citep{bardes2022vicreg}. Only PETAL is updated in this stage (full loss and CEM variant in Appendix~\ref{app:D}).

\begin{figure}[t]
\centering
\includegraphics[width=\linewidth]{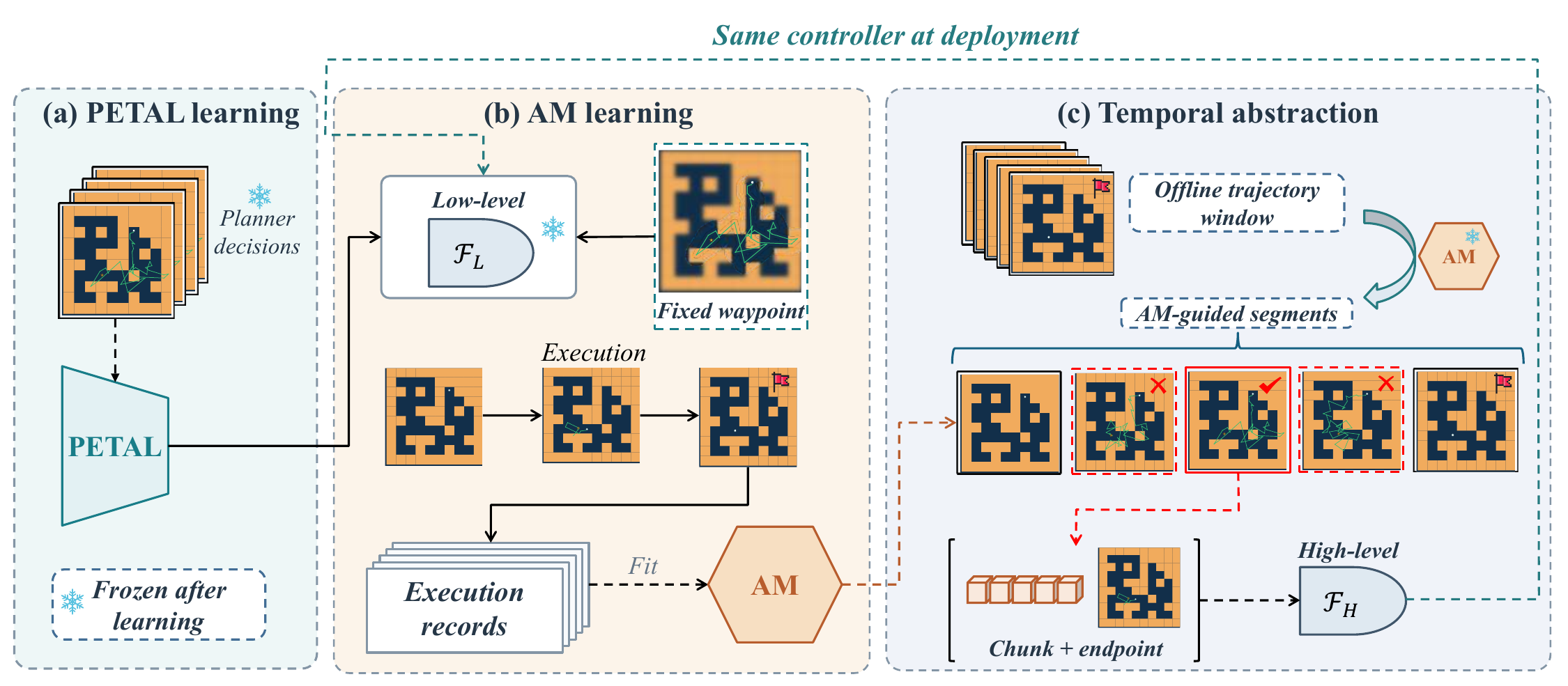}
\caption{\textbf{Execution feedback shapes high-level training units.} (a) Frozen-planner decisions supervise PETAL. (b) Fixed-waypoint execution with the PETAL-enabled controller supplies AM labels. Its low-level predictor is $\mathcal F_L$. (c) AM selects the action chunks and endpoints that train the macro-action encoder and the high-level predictor $\mathcal F_H$. Snowflakes mark frozen parameters; the upper dashed connection denotes reuse of the local controller at deployment.}
\label{fig:learning}
\end{figure}

\subsection{Executor-matched learning}\label{sec:alignment}
Because changing the local objective alters actions and completion times, AM must model the PETAL-enabled executor rather than the reference planner that supervised PETAL. Training therefore proceeds in three stages (Figure~\ref{fig:learning}). (a) PETAL is trained on imagined candidates, independently of the final high-level model. (b) PETAL and the remaining local-control configuration are frozen as the executor, and fixed-waypoint attempts in the environment collect first-hit and censored outcomes; AM is fitted and calibrated on separate preparation groups and then frozen. (c) AM selects offline boundaries for training the macro-action encoder and high-level predictor. Deployment reuses the labeling executor, and all final evaluation groups are held out (Appendix~\ref{app:E}).

\subsection{Closed-loop planning}\label{sec:planning}
At deployment, all learned parameters are fixed. A high-level candidate $r$ has base goal cost $C_H(r;z_g)$ and first predicted waypoint $w_r$. AM scores this waypoint at the reference budget $B_0$: $\rho_r$ denotes the calibrated, disagreement-corrected value of $q(B_0\mid z_t,w_r)$ (Appendix~\ref{app:B.3}). High-level search minimizes
\begin{equation}
J_H(r)=C_H(r;z_g)-\lambda_{\mathrm{AM}}\log\rho_r
+\lambda_{\mathrm{bar}}\frac{[\vartheta-\rho_r]_+}{1-\vartheta},
\label{eq:am-petal-8}
\end{equation}
where small positive lower bounds keep the logarithm and the denominator finite (Appendix~\ref{app:B.3}). The base term $C_H$ retains the backbone's goal aggregation, $\lambda_{\mathrm{AM}}$ weights the logarithmic term that favors completable waypoints, and $\lambda_{\mathrm{bar}}$ weights the threshold term that softly penalizes scores below the calibrated level $\vartheta$ at $B_0$ (Appendix~\ref{app:B}). The selected waypoint then defines PETAL's support and target effect, local search optimizes Equation~\eqref{eq:am-petal-6}, and after $k$ actions both levels replan (Appendices~\ref{app:E}--\ref{app:G}).

\Needspace{5\baselineskip}
\section{Experiments}
\label{sec:results}
A hierarchical planner must select waypoints its local controller can reach within budget. The controller, in turn, must choose actions that produce the change each waypoint requests. In ExAbs, PETAL guides this choice by comparing requested and predicted changes from a common start. AM uses completion feedback from that same controller to select high-level training segments and score candidate waypoints. The experiments test whether linking these two decisions improves goal attainment at a fixed local planning horizon.

The navigation tasks range from Maze, Two-room and Counterflow on PLDM \citep{sobal2025pldm} to quadruped locomotion in Visual AntMaze. The simulated manipulation tasks cover Reach-Wall on JEPA-WMs \citep{terver2026jepawms}, PushT and Cube on LeWM \citep{maes2026lewm}, and sequential interaction in Button--Window and Button--Drawer on DINO-WM \citep{zhou2025dinowm}. On hardware, three tasks require grasping, obstacle clearance and ordered interaction. Figure~\ref{fig:deployment-overview} shows the seven primary simulated tasks and the three robot tasks. Within each primary simulation task, world-model planners share the start--goal queries, execution budget and low-level world model. Hi-LeWM online \citep{caselli2026hilewm} adopts HWM's waypoint-based hierarchical planning approach \citep{zhang2026hwm} and serves as the hierarchical baseline on LeWM.

\begin{figure}[H]
\centering
\includegraphics[width=0.75\linewidth]{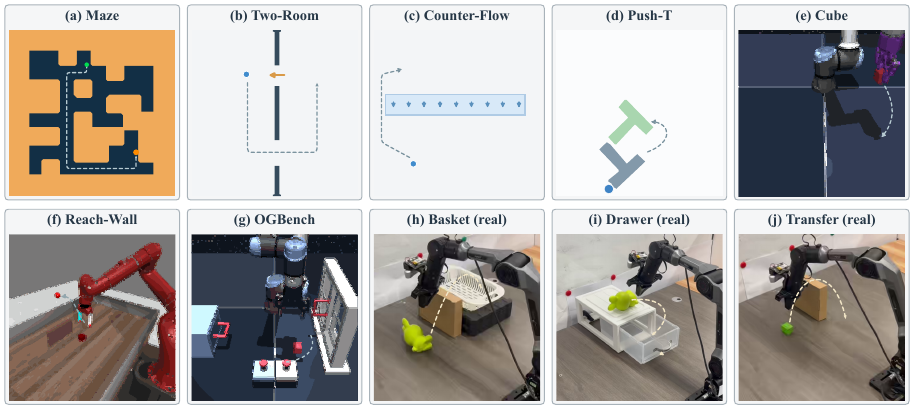}
\caption{\textbf{Evaluation settings.} Seven simulated tasks and three physical-robot tasks. Panel (g) is the adapted Button--Window task.}
\label{fig:deployment-overview}
\end{figure}

\subsection{Long-range route selection}\label{sec:results-maze}
\begingroup
\setlength{\columnsep}{10pt}
\setlength{\intextsep}{0pt}
\Needspace{12\baselineskip}
\begin{wraptable}{r}{0.49\textwidth}
\centering
\setlength{\abovecaptionskip}{0pt}
\caption{\textbf{Maze success (\%).}\AMtablenotemark{}}
\label{tab:results-1}
\small\setlength{\tabcolsep}{2pt}
\begin{tabular*}{\linewidth}{@{\extracolsep{\fill}}lccc@{}}
\toprule
Method & Easy & Medium & Hard\\
\midrule
GCIQL & 77.5 & 35.0 & 22.5\\
HIQL & 85.0 & 62.5 & 42.5\\
HILP & 40.0 & 12.5 & 7.5\\
PLDM & 90.0 & 65.0 & 57.5\\
\midrule
HWM & \textbf{100.0} & 92.5 & 77.5\\
ExAbs & \textbf{100.0} & \textbf{97.5} & \textbf{90.0}\\
\bottomrule
\end{tabular*}
\end{wraptable}
\textbf{Setup.} In Diverse Maze, nearby positions can lie on opposite sides of a wall, and leaving a dead end can require moving away from the goal. Path length determines the difficulty group for each query. The baselines include GCIQL \citep{kostrikov2022iql}, HIQL \citep{park2023hiql}, HILP \citep{park2024hilp}, flat PLDM and its HWM hierarchy (Table~\ref{tab:results-1}).{\renewcommand{\thefootnote}{\ensuremath{\ast}}\footnote[1]{All methods were rerun from public code on the data and queries used here. Success rates therefore differ from those reported by \citet{zhang2026hwm}.}} Both world-model hierarchies plan ten actions ahead and execute four before replanning. Appendix~\ref{app:extended-evaluations} (Table~\ref{tab:supervised-hierarchy-baselines}) compares ExAbs with additional trajectory-supervised hierarchical policies on Maze.
\par
\endgroup
\textbf{Results.} ExAbs and HWM solve all 40 easy queries, using 86.8 and 103.4 environment steps on average (Table~\ref{tab:s1}). With the local horizon fixed at ten actions, longer routes separate the two planners. Success rises from 92.5\% with HWM to 97.5\% with ExAbs on medium routes and from 77.5\% to 90.0\% on hard routes. Figure~\ref{fig:maze-rollouts} shows one reason waypoint choice matters on these routes. The ExAbs waypoint leads the agent back out of a dead end, turning a necessary detour into a target within local reach. HWM continues along the blocked approach. On held-out Maze layouts, the controller also completes waypoints selected by AM more often than those selected by latent distance (Section~\ref{sec:analysis-am}).

\begin{figure}[!htb]
\centering
\includegraphics[width=\linewidth]{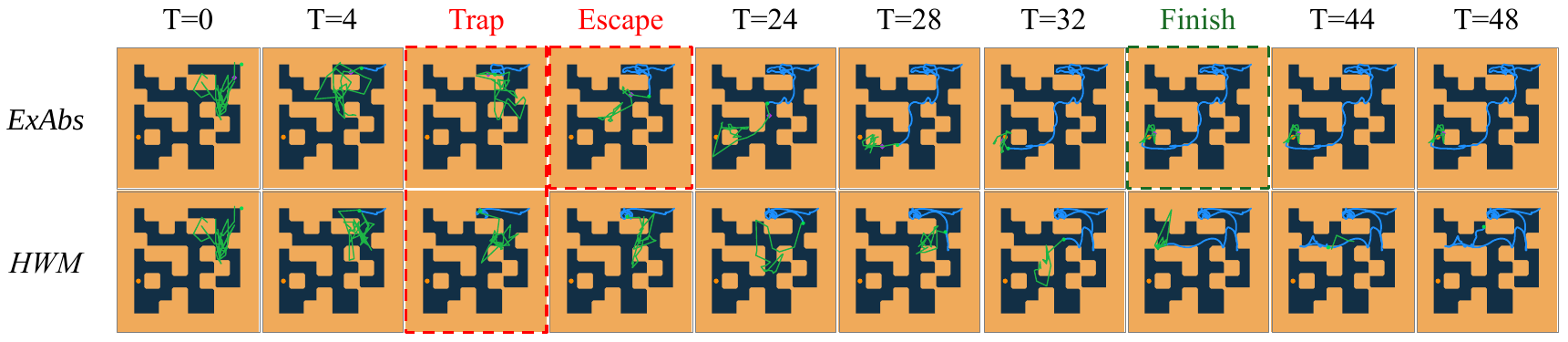}
\caption{\textbf{Escaping an unproductive Maze route.} Observed rollouts from the same query, with ExAbs above HWM. Event labels mark the dead-end region, escape, and completion; overlays show plans and execution.}
\label{fig:maze-rollouts}\label{fig:maze-route-choice}
\end{figure}

\subsection{Ordered interaction and navigation constraints}\label{sec:results-reach}
\begingroup
\setlength{\columnsep}{10pt}
\setlength{\intextsep}{0pt}
\Needspace{9\baselineskip}
\begin{wraptable}{r}{0.50\textwidth}
\centering
\vspace{-1pt}
\setlength{\abovecaptionskip}{0pt}
\caption{\textbf{Ordered-interaction and constraint-task success (\%).} Flat is the backbone planner of each task.}
\label{tab:constraint-success}\label{tab:button-window}
\small\setlength{\tabcolsep}{2pt}
\begin{tabular*}{\linewidth}{@{\extracolsep{\fill}}lccc@{}}
\toprule
Task & Flat & HWM & ExAbs\\
\midrule
Button--Window & 0.0 & 0.0 & \textbf{21.7}\\
Button--Drawer & 0.0 & 0.0 & \textbf{18.3}\\
Reach-Wall & 32.3 & 34.4 & \textbf{45.8}\\
Two-room & 0.0 & 7.8 & \textbf{20.3}\\
Counterflow & 26.0 & 35.5 & \textbf{54.5}\\
Visual AntMaze & 16.0 & 36.0 & \textbf{46.0}\\
\bottomrule
\end{tabular*}
\end{wraptable}
\textbf{Tasks.} Button--Window and Button--Drawer share a prerequisite. The goal image specifies the final configuration, and the arm must first press a button to unlock the mechanism. The navigation tasks impose spatial constraints. The arm must go around a wall in Reach-Wall, the agent must find the permitted passage in Two-room, and side corridors offer a route around the opposing current in Counterflow. Visual AntMaze tests route selection with an eight-degree-of-freedom quadruped.

\textbf{Results.} ExAbs completes 21.7\% of Button--Window and 18.3\% of Button--Drawer trials (\mbox{Table~\ref{tab:constraint-success}}). Flat DINO-WM and HWM score 0.0\% on both. Successful window trials average about 210 actions, over ten times the 20-action local horizon. Figure~\ref{fig:button-window-main} shows how the ExAbs high-level planner bridges that gap. It selects a waypoint at the unlocking button and then one at the window, letting successive local plans unlock and slide the window in order.

Counterflow yields the largest gain over HWM among the three constrained navigation tasks (54.5\% vs.\ 35.5\%). With the high-level model fixed, PETAL alone gives the highest success~(Table~\ref{tab:component-ablations}). Doubling HWM's candidate count or adding five actions to its local horizon recovers at most 6 of the 19 points~(Table~\ref{tab:counterflow-robustness}). These controls suggest that scoring detours matters more here than expanding the search.

On Visual AntMaze \citep{park2025ogbench}, ExAbs succeeds on 46.0\% of routes, HWM on 36.0\% and flat LeWM on 16.0\% (Table~\ref{tab:constraint-success}). Steering the eight-degree-of-freedom quadruped around walls requires coordinated joint torques at each turn. ExAbs links route choice to execution by favoring reachable waypoints (AM) and torque sequences whose predicted effects match the requested motion (PETAL).
\par
\endgroup

\begin{figure}[!htb]
\centering
\includegraphics[width=\linewidth,trim={0 687 0 0},clip]{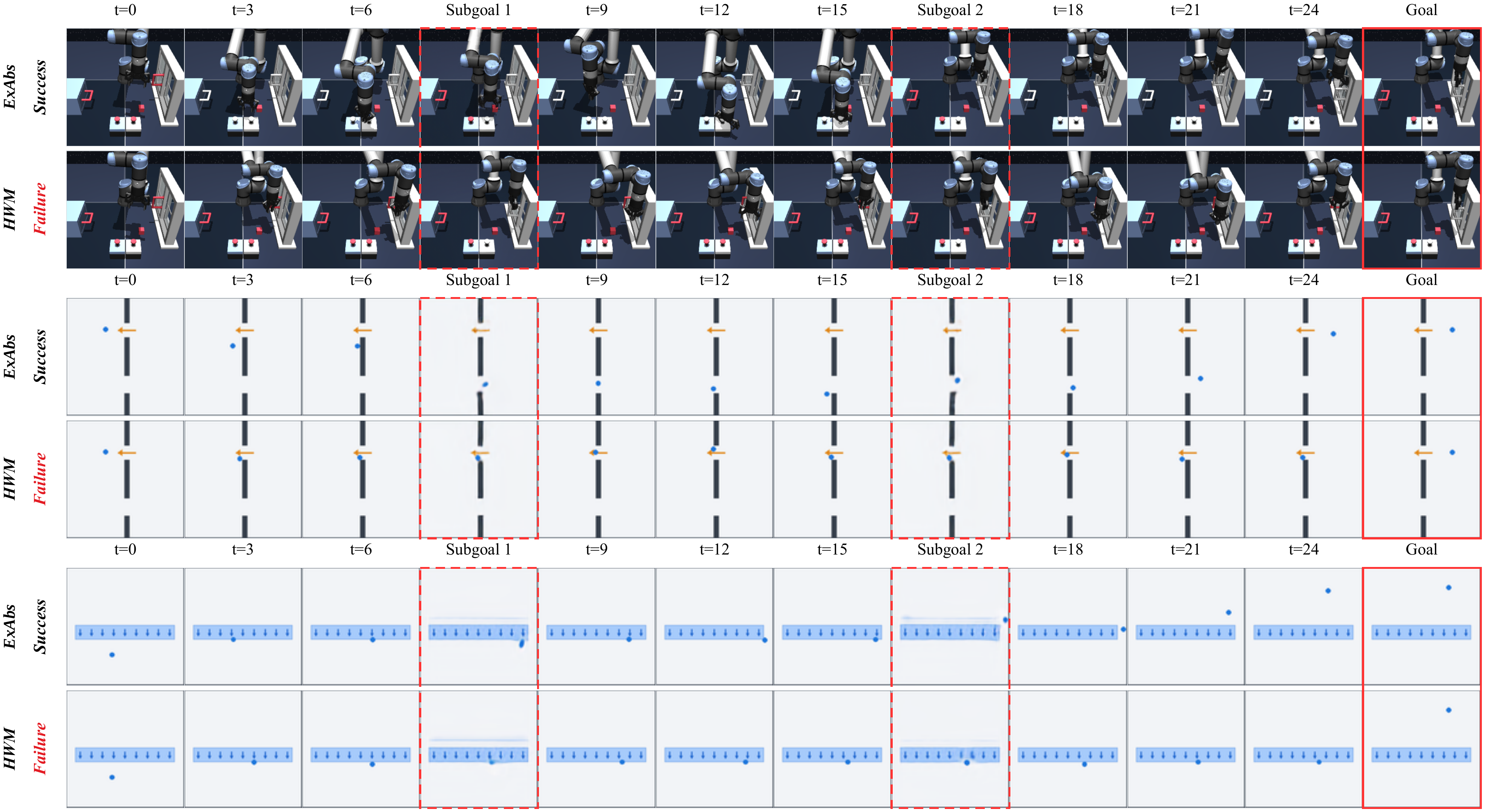}
\caption{\textbf{Button--Window.} ExAbs (top) requests the unlocking button (Subgoal~1) before the window (Subgoal~2); HWM (bottom) fails from the same start and goal.}
\label{fig:button-window-main}
\end{figure}

\Needspace{24\baselineskip}
\subsection{Contact-rich manipulation}\label{sec:results-manipulation}
\noindent\begin{minipage}[t]{0.485\linewidth}
\vspace{0pt}
\setlength{\intextsep}{0pt}
\begin{table}[H]
\centering
\setlength{\abovecaptionskip}{0pt}
\caption{\textbf{Manipulation success (\%).} Mean $\pm$ sample SD over three seeds; bold marks the highest mean. Hi-LeWM variants follow \citet{caselli2026hilewm}: C constrains high-level search; staged fixes the subgoal sequence. Full results in Table~\ref{tab:manipulation-full}.}
\label{tab:results-4}\label{tab:results-3}
\small\setlength{\tabcolsep}{1.5pt}
\begin{tabular*}{\linewidth}{@{\extracolsep{\fill}}lcc@{}}
\toprule
Method & $d=50$ & $d=75$\\
\midrule
\multicolumn{3}{l}{\textit{PushT}}\\
\AMinputrows{data/pusht_main_rows.tex}
\midrule
\multicolumn{3}{l}{\textit{Cube}}\\
\AMinputrows{data/cube_main_rows.tex}
\bottomrule
\end{tabular*}
\end{table}
\end{minipage}\hfill
\begin{minipage}[t]{0.485\linewidth}
\vspace{0pt}
\textbf{Tasks and comparisons.} In PushT, where the robot contacts the T-shaped block determines how the block translates and rotates. In Cube, the robot must move an object to a three-dimensional target. Start and goal states are sampled at separations of $d=25,50,75$ along the source trajectory. ExAbs, flat LeWM and the four Hi-LeWM variants of \citet{caselli2026hilewm} are evaluated across three seeds with the same frozen LeWM low-level model (Appendix~\ref{app:H.2}).
\setlength{\parskip}{5pt}

\textbf{Results.} ExAbs outperforms Hi-LeWM online at all three start--goal separations on PushT and Cube (Tables~\ref{tab:results-4} and~\ref{tab:manipulation-full}). At $d=75$, ExAbs leads the world-model planners tested, gaining 10 percentage points on PushT and 4 on Cube over Hi-LeWM online. With the low-level predictor held fixed, these gains point to the value of breaking a distant object goal into movements the local controller can execute.

\textbf{Execution efficiency.} ExAbs takes fewer environment steps than HWM on successful trials. On PushT, the means are 20.4 steps for ExAbs and 24.3 for HWM~(\mbox{Table~\ref{tab:s1}}).
\end{minipage}\par

\Needspace{4\baselineskip}
\subsection{Physical-robot execution}\label{sec:results-robot}
\textbf{Platform and tasks.} An AgileX PiPER arm with a parallel gripper performs three image-goal tasks from a fixed RGB camera and end-effector state. \emph{Basket transfer} requires grasping an object and carrying it over an obstacle into a basket; \emph{drawer loading} requires opening a drawer before placing an object inside; \emph{raised transfer} requires lifting an object over an obstacle without contact and releasing it at a target on the other side.

\begingroup
\setlength{\columnsep}{10pt}
\setlength{\intextsep}{4pt}
\Needspace{9\baselineskip}
\begin{wraptable}{r}{0.47\textwidth}
\centering
\setlength{\abovecaptionskip}{0pt}
\caption{\textbf{Physical-robot success (\%).} Fifty trials per method and task. Flat denotes \mbox{V-JEPA~2-AC}.}
\label{tab:robot-success}
\small\setlength{\tabcolsep}{2pt}
\begin{tabular*}{\linewidth}{@{\extracolsep{\fill}}lccc@{}}
\toprule
Task & Flat & HWM & ExAbs\\
\midrule
Basket transfer\AMtablenotemark{} & 4.0 & 20.0 & \textbf{28.0}\\
Drawer loading & 0.0 & 10.0 & \textbf{16.0}\\
Raised transfer & 0.0 & 24.0 & \textbf{30.0}\\
\bottomrule
\end{tabular*}
\AMtablenotes{\AMtablenotemark{} An independent 50-trial repeat of basket transfer used the frozen ExAbs model (Appendix~\ref{app:H.1}).}
\end{wraptable}
\textbf{Setup.} All methods share a \mbox{V-JEPA~2-AC} low-level predictor \citep{assran2025vjepa2} adapted to the robot with its visual encoder frozen, and use matched goals, action limits, local horizons, and budgets. The planners use CEM, whose elite selection and distribution updates supervise PETAL; AM labels come from the frozen PETAL-enabled controller. Each method runs on ten held-out start--goal configurations with five repetitions, for 50 trials per task.

\textbf{Results.} ExAbs achieves the highest success on all three tasks (Table~\ref{tab:robot-success}), extending the simulation results to physical execution. Its predicted subgoals depict grasping and obstacle clearance (Figure~\ref{fig:robot-execution}), emerging from planning rather than from manually specified task stages (Appendix~\ref{app:robot-sequences}). Failures occurred during grasp closure and drawer-handle engagement, where depth can be difficult to judge from a single camera view (Appendix~\ref{app:H.1}).
\par
\endgroup

\begin{figure}[H]
\centering
\includegraphics[width=\linewidth,trim={30 0 24 0},clip]{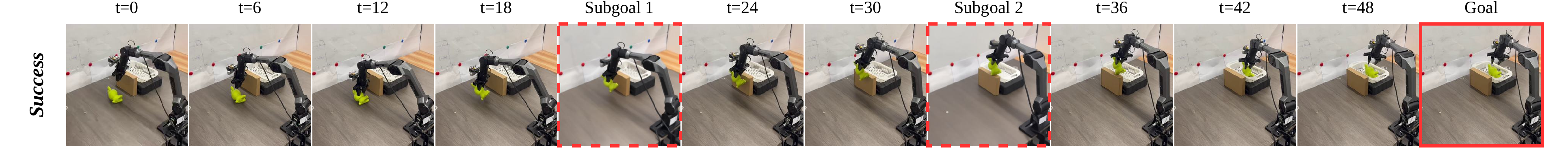}
\caption{\textbf{Physical basket transfer.} Observed execution interleaved with reconstructed model-predicted subgoals (dashed red), followed by the deployment goal (solid red). Display time is normalized.}
\label{fig:robot-execution}
\end{figure}
\FloatBarrier

\section{Analysis}
\label{sec:analysis}

The analysis tests whether AM identifies waypoints the controller can reach and whether PETAL helps it choose actions that produce the requested change. Closed-loop ablations then examine how training on AM-selected segments and using each module during planning affect task success.

\subsection{Does AM identify executable transitions?}
\label{sec:analysis-am}

Across 400 waypoint attempts on six held-out Maze layouts, AM predicts completion within ten actions with an AUROC of 0.79, compared with 0.55 for latent distance (Figure~\ref{fig:am-executability}a). AM thus more reliably ranks waypoints the frozen controller reaches ahead of those it misses. Its Brier score is 0.191, compared with 0.218 for a constant forecast based on the validation success rate (Appendix~\ref{app:am-diagnostics}). Conditioning on the start and waypoint improves the accuracy of the predicted completion probabilities.

This difference matters when the planner must choose among waypoints from the same start. At the same budget, the controller completes 82.3\% of waypoints selected by AM, 71.5\% of those selected by minimum latent distance, and 67.1\% under uniform selection (Figure~\ref{fig:am-executability}b). The paired gain of 10.8 percentage points shows that completion feedback helps distinguish reachable waypoints among candidates from the same start.

\begin{figure}[!htb]
\centering
\includegraphics[width=\linewidth]{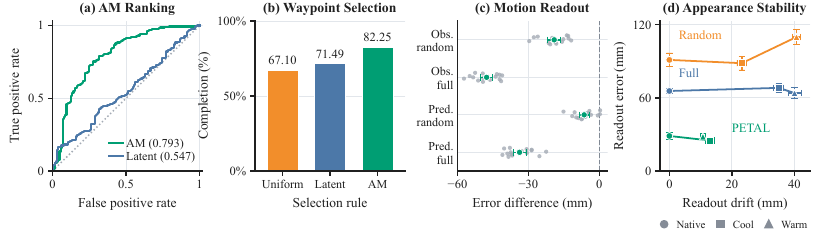}
\caption{\textbf{Completion-aware selection and control-relevant effects.} (a) Executability ROC curves, with AUROC in the legend. (b) Fixed-budget waypoint completion. (c) PETAL-minus-reference displacement error; negative values favor PETAL, and gray dots are episode means. (d) Readout error versus recoloring-induced drift; Full denotes full-state features. Intervals are 95\% bootstrap intervals. Protocols in Appendices~\ref{app:am-diagnostics} and~\ref{app:petal-diagnostics}.}
\label{fig:module-diagnostics}\label{fig:am-executability}\label{fig:petal-mechanism}
\end{figure}

\subsection{Do PETAL effects capture control-relevant change?}
\label{sec:analysis-petal}

The first diagnostic asks whether PETAL preserves the motion a waypoint requests when appearance changes. On Reach-Wall, a probe recovers end-effector displacement from frozen PETAL features with a mean error of 17.5\,mm, compared with 23.9\,mm for matched random features and 51.3\,mm for full-state features (Figure~\ref{fig:module-diagnostics}c). In a separate cohort, recoloring the same physical transitions shifts PETAL's displacement estimates 63--73\% less than the full-state estimates (Figure~\ref{fig:module-diagnostics}d). PETAL thus retains motion information under changes in appearance, despite receiving no displacement labels during training.

To test whether appearance also affects action choice, a second diagnostic changes the background shared by the goal and candidates while holding the candidate actions and their observed outcomes fixed. Full-state scoring then selects a successful outcome less often on three of five tasks. PETAL reduces the drop on all three (Appendix~\ref{app:petal-bg-controls}, Table~\ref{tab:petal-bg-controls}), indicating that scoring the requested change makes action selection less sensitive to the shared background in these cases.

The closed-loop ablations test whether this representation also helps the controller reach its goals. With the waypoint anchor fixed and online AM disabled, PETAL improves success on all seven tasks. Across 560 episodes per condition, it gains 9.1 percentage points over the anchor alone and 11.1 over a frozen random encoder with a retrained scorer (Table~\ref{tab:matched-controls}). The latter comparison isolates the benefit of learning the effect representation. Varying the base cost, metric, spatial weights or candidate shortlist yields smaller changes in the corresponding controls (Tables~\ref{tab:petal-endpoint-control} and~\ref{tab:petal-design-choices}).

A matched comparison keeps the anchor, planner distillation and evaluation budget fixed, and varies what the scorer encodes. Encoding each endpoint as a change from the common start raises pooled success from 41.0\% with full-state scoring to 49.4\% with PETAL, with gains of 5.0 to 12.5 percentage points across the six settings (Tables~\ref{tab:matched-controls} and~\ref{tab:fs-scorer}). Comparing what a candidate would change with what the waypoint requests improves local action selection across these settings.

\subsection{How do the modules contribute to closed-loop success?}
\label{sec:analysis-components}

Table~\ref{tab:component-ablations} traces the framework from HWM to ExAbs. L2 denotes the high-level model retrained on AM-selected segments and deployed without AM or PETAL scoring; the remaining columns use L2 and add completion-aware waypoint selection (+AM), effect-based local control (+PETAL), or both.

\begin{table}[!htb]
\centering
\caption{\textbf{Module contributions (success, \%).} All augmented columns build on L2. PushT and Cube results are averaged over three seeds. The HWM column reports Hi-LeWM online for these tasks. Full results in Appendix~\ref{app:ablation-details}.}
\label{tab:component-ablations}
\begingroup\small\setlength{\tabcolsep}{5pt}\renewcommand{\arraystretch}{1.0}
\begin{tabular*}{\linewidth}{@{\extracolsep{\fill}}lccccc@{}}
\toprule
Setting & HWM & L2 & +AM & +PETAL & ExAbs\\
\midrule
\AMinputrows{data/ablation_main_rows.tex}
\bottomrule
\end{tabular*}
\endgroup
\end{table}

Retraining on AM-selected segments alone improves over HWM in 9 of 11 settings, indicating that execution-aware boundaries yield better temporal units. ExAbs improves over HWM in all 11 settings and attains the highest or tied-highest success in 9; in the other two (Reach-Wall and Counterflow), PETAL alone is best and ExAbs is within 2.1 points. The modules are complementary: AM helps most where route choice dominates (Two-room, Counterflow), PETAL where precise local motion matters (Reach-Wall, Counterflow), and their combination yields the most consistent gains.

With PETAL fixed at deployment, training AM on that controller's own outcomes raises pooled success from 44.1\% with anchor-only controller labels to 49.8\% over 410 episodes (Table~\ref{tab:matched-controls}). With the high-level model held fixed, using the executor-matched AM for online waypoint scoring improved task success in all four settings.

\begin{table}[!htb]
\centering
\caption{\textbf{Matched controls for effect scoring and executor feedback.}}
\label{tab:matched-controls}
\begingroup\small\setlength{\tabcolsep}{3pt}\renewcommand{\arraystretch}{1.0}
\begin{tabular*}{\linewidth}{@{\extracolsep{\fill}}llrrr@{}}
\toprule
Model & Comparator & Model success & Comparator success & Gain (pp)\\
\midrule
PETAL & Anchor only & 258/560 (46.1) & 207/560 (37.0) & +9.1\\
PETAL & Random encoder & 258/560 (46.1) & 196/560 (35.0) & +11.1\\
PETAL & Trained full-state scorer & 247/500 (49.4) & 205/500 (41.0) & +8.4\\
Matched AM & Anchor-label AM & 204/410 (49.8) & 181/410 (44.1) & +5.6\\
\bottomrule
\end{tabular*}
\AMtablenotes{Successes/trials (\%) on matched queries with one seed. Gains use unrounded rates. With online AM off, the full-state control uses six of the seven PETAL settings (Tables~\ref{tab:petal-arp} and~\ref{tab:fs-scorer}). The AM comparison uses separate trials in four settings with PETAL deployed (Table~\ref{tab:executor-matching}).}
\endgroup
\end{table}

\FloatBarrier
\section{Conclusion}
ExAbs coordinates high-level planning and local control by breaking long-horizon tasks into transitions the controller can execute. AM uses closed-loop outcomes to segment offline trajectories and select waypoints within the controller's budget. PETAL expresses each waypoint request as a compact effect target. It compares the requested change with each candidate action sequence's predicted effect, both relative to the same starting state. In controlled tests, this reduced the influence of background changes on action selection relative to full-state scoring.

Across four simulation backbones and three tasks on an AgileX PiPER arm, ExAbs improves long-range goal attainment over the hierarchical baselines, with shorter successful executions on Maze, PushT, and Cube. These results suggest that hierarchical abstractions are more effective when they reflect what the controller can execute. A next step is to test whether multiple camera views improve waypoint execution in longer manipulation tasks.

\label{page:main-end}
\endgroup
\bibliographystyle{exabs_preprint}
\bibliography{references}
\clearpage
\appendix
\setlength{\textfloatsep}{9pt plus 2pt minus 2pt}
\setlength{\floatsep}{7pt plus 2pt minus 2pt}
\setlength{\intextsep}{7pt plus 2pt minus 2pt}
\setcounter{topnumber}{3}
\setcounter{totalnumber}{4}
\setcounter{table}{0}
\renewcommand{\thetable}{S\arabic{table}}
\setcounter{figure}{0}
\renewcommand{\thefigure}{S\arabic{figure}}

\section{Predictive backbone and temporal conventions}
\label{app:A}

\subsection{Inherited and learned components}
\label{app:A.1}

The macro-action encoder maps primitive-action chunks to $\ell_j=M_\eta(a_{t_j:t_{j+1}-1})$ (written $M$ in Section~\ref{sec:execution-abstractions}). For candidate plan $r$ and primitive-action sequence $\mathbf a_i$, the predictors are
\begin{equation}
\tilde z_r^{(j)}=\mathcal F_{H,\phi}(z_t,\ell_{r,1:j}),
\tag{A1}\label{eq:am-petal-1}
\end{equation}
\begin{equation}
\hat z_i=\mathcal F_L(z_t,\mathbf a_i),
\tag{A2}
\end{equation}
where $w_r=\tilde z_r^{(1)}$ denotes the first predicted waypoint in Section~\ref{sec:planning}. Observed waypoint history supplies teacher-forced inputs for the high-level prediction term
\begin{equation}
\mathcal L_H(\phi,\eta)=\mathbb E_{\mathcal W\sim\mu_{\mathcal D}}
\left[\frac1S\sum_{j=0}^{S-1}\mathcal D_H\left(f_{H,\phi}((z_{t_m},\ell_m)_{m=0}^j),\operatorname{sg}(z_{t_{j+1}})\right)\right].
\tag{A3}\label{eq:am-petal-4}
\end{equation}
Here $f_{H,\phi}$ denotes the history-conditioned form of $\mathcal F_{H,\phi}$, $\mu_{\mathcal D}$ samples trajectory windows, and $\operatorname{sg}$ stops target gradients. The discrepancy $\mathcal D_H$ follows the backbone configuration.

Following HWM \citep{zhang2026hwm}, the hierarchy retains the adapted $E,\mathcal F_L$ and learns $M_\eta,f_{H,\phi}$ on selected windows with AM frozen. The boundaries in Section~\ref{sec:temporal} jointly specify the action chunks and endpoint targets in Equation~\eqref{eq:am-petal-4}. The high-level predictor consumes interleaved state and macro-action history, using observed waypoints during training and autoregressive predictions during planning. PETAL effects guide local control while the predictors retain their state representation.

The Maze action encoder is a Transformer with a pooled classification token and masked variable-length chunks. It uses width 64, four heads, two layers, feedforward width 128, and maximum length 32, without explicit duration context. The high-level discrepancy $\mathcal D_H$ in Equation~\eqref{eq:am-petal-4} is the mean squared error.

\subsection{Steps, history, and prediction indices}
\label{app:A.2}

A primitive step is one action in the environment interface, with simulator substeps and action repetition converted explicitly. Duration $d$ counts primitive steps between recorded endpoints, $H$ counts macro-transitions, and $h,k$ count low-level planning and execution steps. Macro-action latents do not encode an explicit duration.

For $n$ actions, remove frame zero only from an $(n+1)$-frame output containing the context frame. Retain outputs with exactly $n$ post-action frames. The Maze reference uses $h=10$, $k=4$, and $\tau_0=10$.

The base objective $C_H$ retains backbone-specific temporal aggregation, separately from AM terms. In Maze, the high-level goal cost is accumulated over the predicted waypoints.

\section{Execution labels and AM}
\label{app:B}

\subsection{Completion is a measured event}
\label{app:B.1}

Each record binds a source initialization, fixed waypoint, completion rule, and low-level runtime. Initialization includes physical state, planner history, nominal actions, and the random-number convention. The conditional completion distribution averages over the initialization and execution randomness of this collection protocol. Physical measurements used to assign labels remain separate from the planner's observation inputs.

Maze supports physical-waypoint labels with observed targets and physical completion rules, and imagined-latent labels comparing executed observations with a supplied latent waypoint. The latter thresholds the raw effect discrepancy and the fixed-support endpoint error,

\begin{equation}
\mathcal C^{\mathrm{latent}}(o_b,w)
=\mathbf1\!\left\{
D_{\mathrm{raw}}\bigl(e_0^*,e_b;h\bigr)\leq\theta_e
\ \land\ d_{\kappa_0^*}\bigl(E(o_b),w\bigr)\leq\theta_A
\right\}.
\tag{B1}
\label{eq:app-B1}
\end{equation}

The source, target effect $e_0^*$, and support $\kappa_0^*$ remain fixed throughout labeling. Initially completed queries are excluded, and completion is checked after each action for up to 32 steps. Lower-budget views reuse the same attempt. In the observed-waypoint diagnosis of Appendix~\ref{app:am-diagnostics}, the frozen host controller completes a request at planar distance at most 0.5 or positive environment reward. That diagnosis uses raw CDF scores at budgets 8, 10, 16, 24, and 32. Task-level goal attainment is measured by the environment's task rule (Appendix~\ref{app:H}).

\subsection{Hazard estimation and censored supervision}
\label{app:B.2}

To estimate $q(B\mid z,w)$ in Equation~\eqref{eq:am-petal-2}, AM averages $M_{\mathrm{AM}}$ head logits $g_{m,b}(z,w)$ before computing its aggregate CDF, while disagreement uses individual head CDFs,

\begin{equation}
\begin{aligned}
F_m(B)&=1-\prod_{b=1}^{B}\bigl(1-\sigma(g_{m,b})\bigr),\\
\bar g_b&=\frac{1}{M_{\mathrm{AM}}}\sum_{m=1}^{M_{\mathrm{AM}}} g_{m,b},\qquad
\bar F(B)=1-\prod_{b=1}^{B}\bigl(1-\sigma(\bar g_b)\bigr).
\end{aligned}
\tag{B2}
\label{eq:app-B2}
\end{equation}

These raw CDFs are nondecreasing, starting at zero. Let $\delta_q$ indicate a first hit and $\bar T_q$ its time, or $B_{\max}$ for an unsuccessful valid attempt. With $f_q(b)=\bar F_q(b)-\bar F_q(b-1)$ and $N_{\mathrm{risk}}=\sum_q\bar T_q$, the event form and its equivalent stepwise form are

\begin{equation}
\begin{aligned}
\mathcal L_{\mathrm{hit}}
&=-\frac{1}{N_{\mathrm{risk}}}\sum_q
\left[\delta_q\log f_q(\bar T_q)
+(1-\delta_q)\log\bigl(1-\bar F_q(\bar T_q)\bigr)\right]\\
&=\frac{\sum_{q,b}m_{qb}\,\ell_{\mathrm{BCE}}\bigl(\sigma(\bar g_{qb}),y_{qb}\bigr)}
{\max(1,\sum_{q,b}m_{qb})},\qquad
y_{qb}=\mathbf1\{\delta_q=1,\ b=\bar T_q\}.
\end{aligned}
\tag{B3}
\label{eq:app-B3}
\end{equation}

The risk mask $m_{qb}$ includes valid steps through the first hit or censoring limit, and unsuccessful valid attempts enter as right-censored records observed through $B_{\max}$. Observation after every primitive action yields first-hit labels; observations at control-cycle boundaries yield interval labels.

\subsection{Calibration and the two score maps}
\label{app:B.3}

Held-out calibration fits $c_B(p)=\sigma(a_B\operatorname{logit}(\operatorname{clip}_{[\epsilon,1-\epsilon]}p)+b_B)$ with $a_B>0$ for each supported budget. Segmentation uses $u^{\mathrm{seg}}(B)=\operatorname{Std}_m[c_B(F_m(B))]$, whereas planning uses $u^{\mathrm{plan}}(B)=\operatorname{Std}_m[F_m(B)]$, both with population standard deviations. Their corrected scores are
\begin{equation}
\begin{aligned}
q^{\mathrm{seg}}(B)&=\operatorname{clip}_{[\epsilon,1]}
\bigl(c_B(\bar F(B))-\beta_{\mathrm{seg}}u^{\mathrm{seg}}(B)\bigr),\\
\rho^{\mathrm{plan}}(B)&=\operatorname{clip}_{[0,1]}
\bigl(c_B(\bar F(B))-\beta_{\mathrm{plan}}u^{\mathrm{plan}}(B)\bigr).
\end{aligned}
\tag{B4}\label{eq:app-B4}
\end{equation}

In Equation~\eqref{eq:am-petal-8}, $\rho_r=\rho^{\mathrm{plan}}(B_0\mid z_t,w_r)$, the logarithmic term uses $\log\max(\rho_r,\epsilon)$, and the threshold term uses unfloored $\rho_r$ with denominator $\max(1-\vartheta,\epsilon_{\mathrm{bar}})$ at the calibrated budget-$B_0$ threshold $\vartheta$. The reference has $\epsilon=10^{-6}$ and $\epsilon_{\mathrm{bar}}=10^{-3}$. The raw CDFs in Equation~\eqref{eq:app-B2} are monotone in the budget, calibration is fitted per budget, and the disagreement-corrected values serve as ranking scores.

In Equation~\eqref{eq:am-petal-3}, the segment score is $s_{ij}=\log q^{\mathrm{seg}}(j-i\mid z_i,z_j)-\lambda_u u^{\mathrm{seg}}(j-i\mid z_i,z_j)$. Its coefficient $\lambda_u$ acts outside the logarithm separately from $\beta_{\mathrm{seg}}$, which adjusts the score before logarithmic transformation.

Threshold selection takes the largest descending-score prefix meeting the minimum count and one-sided Wilson failure-bound criterion on the calibration population, and we record the accepted count and failure rate for each budget. Calibration is tied to the executor and query distribution that produced these records.

\subsection{Auxiliary AM objectives}
\label{app:B.4}

The auxiliary losses available for AM training are listed below; each checkpoint enables a subset of them.

\par\medskip
\begingroup
\AMschematable
\noindent\begin{tabularx}{\linewidth}{@{}>{\raggedright\arraybackslash}p{0.27\linewidth}X@{}}
\toprule
Term & Definition \\
\midrule
Integrated Brier & Mean squared error between $\bar F_q(b)$ and $\mathbf1\{1\leq T_q\leq b\}$ over valid records and observed budgets \\
Progress & Smooth-L1 regression of predicted progress to the recorded normalized progress target \\
Terminal residual & Smooth-L1 regression to the recorded log-residual target \\
Realized value & Smooth-L1 regression to $v_q=\mathbf1\{1\leq T_q\leq d_q\}v_q^{\mathrm{target}}$, where $d_q$ is the observed gap of record $q$ \\
Listwise value & Cross-entropy from $\operatorname{softmax}(v/\lambda_v)$ to $\operatorname{softmax}(\hat v)$ within a valid source group \\
Relative value & Smooth-L1 regression of $\hat v_i-\hat v_{i_0}$ to $v_i-v_{i_0}$, where $i_0$ is the group's maximum-gap candidate \\
Same-gap success ranking & For success $p$ and failure $n$ in one gap stratum, average $\operatorname{softplus}(-(l_p-l_n)/\lambda_s)$ with $l=\operatorname{logit}(\operatorname{clip}\bar F(d))$ \\
Same-gap time ranking & Pairwise logistic loss over successful attempts with unequal hit times, preferring shorter predicted truncated hit time for earlier hits \\
Member supervision & Mean member survival loss plus member realized-value regression under the deterministic group masks \\
\bottomrule
\end{tabularx}
\endgroup
\par\medskip

Each head is supervised on a fixed, head-specific two-thirds of the source groups, which defines the deterministic group masks. Truncated time is $\mathbb E[\min(T,B+1)]=1+\sum_{b=1}^{B}(1-\bar F(b))$. Pair losses average within gap strata, then across available strata; empty sets contribute zero.

\section{Boundary optimization and training windows}
\label{app:C}

Maze windows end at demonstrated terminal frame $T_{\mathrm{ep}}$, with starts from $\max(0,T_{\mathrm{ep}}-Sd_{\max})$ to $T_{\mathrm{ep}}-Sd_{\min}$. A seeded permutation visits starts without replacement, repeating cycles as needed. The Maze configuration samples 40 windows per episode with six macro-transitions each, so boundaries are selected per window.

Let $V_n(j)$ be the maximum score reaching $j$ with $n$ segments. Initialize $V_0(t_0)=0$ and other entries to negative infinity. The implementation also supports optional seeded edge perturbations $\zeta_{ij}$,

\begin{equation}
V_n(j)=\max_{d_{\min}\leq d\leq d_{\max}}
\left[V_{n-1}(j-d)+s_{j-d,j}+\zeta_{j-d,j}\right],\qquad n=1,\ldots,S.
\tag{C1}
\label{eq:app-C1}
\end{equation}

Mask invalid predecessors and positions beyond the endpoint, then backtrack from $V_S(t_S)$. Zero perturbation recovers Equation~\eqref{eq:am-petal-3}. Ascending duration order and strictly improving predecessor updates resolve ties.

With $W$ visited positions and $N_d=d_{\max}-d_{\min}+1$ durations, recurrence cost is $O(SWN_d)$ after edge scoring. Edge scores are cached and shared across overlapping windows.

Selected chunks use duration-aware padding masks and observed endpoint targets. Reference durations include every integer from 10 to 32. These intervals determine the action chunks and endpoint targets used to retrain the macro-action encoder and high-level predictor.

\section{PETAL representation, runtime, and supervision}
\label{app:D}

\subsection{Spatial context and encoder}
\label{app:D.1}

The separately pretrained action-grounded selector $K$ uses spatial features $z,w\in\mathbb R^{C\times H_z\times W_z}$ and $\Delta=w-z$. With learned map $S_\chi$ and change energy $\nu_u=C^{-1}\sum_c\Delta_{c,u}^2$, it selects

\begin{equation*}
\begin{aligned}
s_u^K&=S_\chi([z,w,\Delta])_u+
\log\left(\frac{\nu_u}{\max(\max_v \nu_v,\epsilon_K)}+\epsilon_K\right),\\
K_u(z,w)&=\mathbf1\{u\in\operatorname{TopK}(s^K,n_K)\}.
\end{aligned}
\end{equation*}

Here $n_K=\max(1,\min(H_zW_z,\lceil\alpha_KH_zW_z\rceil))$, with retained fraction $\alpha_K=0.2$ and $\epsilon_K=10^{-6}$ in the reference. The selector uses 16 input feature channels, hidden width 32, two $3\times3$ GroupNorm--SiLU blocks, and a scalar-output $1\times1$ convolution. Frozen during PETAL training and deployment, it supplies shared source-target support for all candidates.

Selector pretraining predicts ten-action prefixes from support-pooled source, target, and difference features plus observed gap divided by 32. A two-hidden-layer width-128 decoder uses action MSE. A straight-through mask uses a sigmoid surrogate around the detached top-k threshold at temperature 0.25. Deployment retains only the hard-mask selector, without decoder, labels, or gap input.

The reference training set contains 1,527 pairs, with 549 validation pairs and gaps of at least 20. Training uses 50 epochs, batch size 128, AdamW learning rate $3\times10^{-4}$, weight decay $10^{-4}$, and gradient clipping at 5. Coverage cycles over $\{0.1,0.2,0.3,0.4,0.5\}$; mean validation action MSE selects the checkpoint.

Support $\kappa^*$ defines a centroid translation on the normalized feature grid. Shared bilinear resampling centers source, destination, and support with zero padding and aligned corners. Normalize support by its sum for pooling and maximum for feature masking; absolute reference coordinates remain outside the encoder.

The encoder concatenates masked source, destination, difference, and support channels, followed by two $3\times3$ GroupNorm--SiLU blocks. Support-weighted pooling, four relative support statistics, and a Fourier duration embedding feed a two-layer LayerNorm--GELU projection. Maze uses effect dimension 96, hidden width 128, duration embedding dimension 32, and comparison-network width 256.

In Section~\ref{sec:effect}, $\Phi(z,z';\kappa^*)=\Phi_\psi(z,z';\kappa^*)=P_\psi(\Gamma(z,z';\kappa^*),\tau_0)\in\mathbb R^{d_e}$ abbreviates this shared preprocessing $\Gamma$ and effect encoding at the fixed comparison scale $\tau_0=h$, without an additional network or adapter; on vector latents (LeWM), $\Phi$ encodes $(z,z')$ and $\tau_0$ directly without spatial resampling $\Gamma$ or mask $\kappa^*$.

\subsection{Discrepancy, anchoring, and shortlist}
\label{app:D.2}

The comparison network maps target effect and candidate horizon to raw outputs $r_m,r_\gamma$, defining positive dimension weights and scale,

\begin{equation}
\begin{aligned}
v_m&=\frac{\operatorname{softplus}(r_m)}
{\max\left(d_e^{-1}\sum_n\operatorname{softplus}(r_n),\epsilon_D\right)},\\
\gamma&=\operatorname{softplus}(r_\gamma)+\gamma_{\min},\qquad
D_i=\frac\gamma{d_e}\sum_m v_m(e_m^*-\hat e_{i,m})^2.
\end{aligned}
\tag{D1}
\label{eq:app-D1}
\end{equation}

For support weights $\kappa_u^*$, the anchor averages squared endpoint errors over feature channels and the target support. Define active-set population means $\mu_D,\mu_A$ and standard deviations $s_D,s_A$. Scale matching is

\begin{equation}
\begin{aligned}
A_i&=\frac{\sum_u\kappa_u^*\,C^{-1}\sum_c(\hat z_{i,c,u}-w_{c,u})^2}
{\max(\sum_u\kappa_u^*,\epsilon_D)},\\
\widetilde D_i&=\mu_A+\max(s_A,\epsilon_D)
\operatorname{clip}_{[-c,c]}
\left(\frac{D_i-\mu_D}{\max(s_D,\epsilon_D)}\right).
\end{aligned}
\tag{D2}
\label{eq:app-D2}
\end{equation}

Maze applies Equation~\eqref{eq:app-D2} to the lowest-anchor 128 candidates, separately per world-model member before inherited ensemble reduction. Other candidates retain anchors. Blending precedes clamping and addition of retained planner terms. Reference settings are $1-\omega=0.9$, $c=2$, $\epsilon_D=10^{-6}$, and $\gamma_{\min}=0.05$. Across domains, the support-weighted endpoint anchor $A_i$ in Equation~\eqref{eq:app-D2} is used in Maze, Two-room, Counterflow, Button--Window, and Button--Drawer, replacing path-summed errors in Maze, path-averaged errors in Two-room, a final five-step average in Counterflow, and full-feature endpoint errors in Button--Window and Button--Drawer. Reach-Wall, PushT, and Cube instead retain each backbone's native endpoint cost as $A_i$.

The learned scale $\gamma$ enters the raw discrepancy used for latent completion labels (Equation~\eqref{eq:app-B1}); in the planning cost, within-query standardization normalizes it away, so runtime weighting is set by $\omega$ and the anchor scale. Setting $\omega=0$ recovers the anchor alone.

\subsection{Teacher records and the training cost}
\label{app:D.3}

The collector takes frozen observation pairs and records the first ten-step low-level query without environment execution or the final AM-trained high-level model. Teacher goal cost sums full-feature errors over predicted steps and averages world-model members,

\begin{equation}
G_i^T=\sum_{b=1}^{h}\frac1{M_L}\sum_{m=1}^{M_L}
\operatorname{MSE}(\hat z_{i,b}^{(m)},w),\qquad
R_i^T=J_i^T-G_i^T,\qquad
J_i^{\psi,\mathrm{train}}=G_i^{\psi,\mathcal V}+R_i^T.
\tag{D3}
\label{eq:app-D3}
\end{equation}

Here superscript $T$ denotes the teacher and $J_i^T$ is the recorded total teacher cost. The student retains residual $R_i^T$, including action-perturbation correction and other active terms. Its goal score $G_i^{\psi,\mathcal V}$ uses the anchored blend and clamp over the entire retained pool $\mathcal V$, without the runtime shortlist. Thus Equation~\eqref{eq:am-petal-7} supervises decisions on the training pool, whereas Equation~\eqref{eq:am-petal-6} uses the deployment shortlist. Training retains 500 candidates per query; deployment refines 128.

Teacher records retain ensemble-averaged trajectory costs alongside the endpoint features used by PETAL. Candidate subsampling renormalizes teacher probabilities and recomputes updates on the retained pool. The objective therefore distills the recorded candidate decisions into an endpoint-based comparison.

For nominal sequence $\bar{\mathbf a}$, student probabilities ($\hat p$ in Equation~\eqref{eq:am-petal-7}) and the full sequence update ($\Delta\hat{\mathbf a}$ in Equation~\eqref{eq:am-petal-7}) are

\begin{equation*}
p_i^\psi=\frac{\exp(-J_i^{\psi,\mathrm{train}}/\lambda_p)}
{\sum_{j\in\mathcal V}\exp(-J_j^{\psi,\mathrm{train}}/\lambda_p)},\qquad
\Delta\mathbf a^\psi=\sum_{i\in\mathcal V}p_i^\psi(\mathbf a_i-\bar{\mathbf a}).
\end{equation*}

Recorded teacher probabilities $p^T$ define $\Delta\mathbf a^T$ on the same pool. Equation~\eqref{eq:am-petal-7} averages squared errors over all $h\times d_a$ entries of the sequence update, not only the first action.

\subsection{Spatial MPPI distillation loss}
\label{app:D.4}
Let $\mathcal E$ contain the lowest-cost teacher elites. Standardization $Z_{\mathcal V}(x)$ subtracts the valid-pool mean and divides by its population standard deviation with a positive floor. The auxiliary losses complementing Equation~\eqref{eq:am-petal-7} are

\begin{equation}
\begin{aligned}
\mathcal L_{\mathrm{rank}}&=\underset{i\in\mathcal E,j\in\mathcal V\setminus\mathcal E}{\operatorname{mean}}
\operatorname{softplus}(J_i^{\psi,\mathrm{train}}-J_j^{\psi,\mathrm{train}}),\\
\mathcal L_{\mathrm{elite}}&=D_{\mathrm{KL}}\left(
\operatorname{Unif}(\mathcal E)\ \middle\Vert\
\operatorname{softmax}\bigl(-Z_{\mathcal V}(J^{\psi,\mathrm{train}})/\lambda_e\bigr)
\right),\\
\mathcal L_{\mathrm{cost}}&=\operatorname{mean}_{i\in\mathcal V}
\left[Z_{\mathcal V}(G^{\psi,\mathcal V})_i-Z_{\mathcal V}(C^{\mathrm{end}})_i\right]^2,\\
C_i^{\mathrm{end}}&=\operatorname{MSE}(\hat z_i,w).
\end{aligned}
\tag{D4}
\label{eq:app-D4}
\end{equation}

Cost matching uses terminal errors, not path-summed $G^T$. Elite counts round the configured fraction, retaining at least one candidate; empty ranking-pair sets contribute zero. Cost standardization has a separate numerical floor from runtime scale matching.

For the valid target and candidate effects in a minibatch, let $\Sigma$ be their sample covariance and $d_e$ their dimension. The representation terms follow variance and covariance regularization adapted from \citet{bardes2022vicreg},

\begin{equation}
\mathcal L_{\mathrm{var}}=\frac1{d_e}\sum_m[1-\sqrt{\Sigma_{mm}+\epsilon_v}]_+,\qquad
\mathcal L_{\mathrm{cov}}=\frac1{d_e(d_e-1)}\sum_{m\ne n}\Sigma_{mn}^2.
\tag{D5}
\label{eq:app-D5}
\end{equation}

The covariance uses the unbiased sample denominator. The spatial reference configuration uses KL and update weights 1, ranking weight 0.25, elite-distribution weight 1, and terminal-cost weight 0.1. Variance and covariance weights are 0.1 and 0.01, with $\epsilon_v=10^{-4}$. The elite fraction is 0.1 and its standardized-cost temperature is 1. The MPPI distillation temperature is 0.0025.

The equations above describe the spatial MPPI implementation. CEM-based planners supervise PETAL through elite preferences and their induced candidate-distribution updates, as described for the robot configuration in Section~\ref{sec:results-robot}.

\section{Executor matching and budget semantics}
\label{app:E}

\subsection{Executor definition}
\label{app:E.1}

An executor is identified by its encoder, predictor, PETAL, selector, action normalization, optimizer, candidate counts, precision, local objective, $h$, $k$, action repetition, initialization, warm starts, and random-number scope. AM data are further tied to the waypoint representation and completion predicate. Any change to action selection is therefore matched by corresponding AM supervision.

Related queries and repeated attempts remain grouped. Model selection and calibration use preparation groups, with final evaluation groups reserved.

Appendix~\ref{app:D} defines the spatial MPPI executor, and Appendix~\ref{app:B} defines its completion rules and score maps. The diagnostic AM in Appendix~\ref{app:am-diagnostics} is trained for the frozen full-latent controller without PETAL, which isolates AM's predictive quality from the effect-based objective. For Cube, the +AM and ExAbs columns use AM trained with the full-latent and PETAL-enabled executors, respectively (Appendix~\ref{app:ablation-details}). In the physical-robot configuration, the frozen PETAL-enabled controller supplies AM labels for boundary selection and planning. The three robot tasks share these learned components (Appendix~\ref{app:H.1}). Task completion rules and special control phases are specified in Appendix~\ref{app:H}; budget roles are distinguished below.

\subsection{Reference budget and local control}
\label{app:E.2}

Boundary selection queries AM at the observed duration of each candidate training segment. Online selection instead scores first-waypoint completion at the fixed reference budget $B_0$. The local prediction horizon $h$, execution prefix $k$, and comparison scale $\tau_0$ remain controller settings. Thus variable training boundaries and a fixed online comparison budget serve different roles within the same hierarchy.

\section{Domain-specific realization}
\label{app:F}

Task-specific models share the roles of temporal abstraction, effect comparison, and executor-matched supervision, with adapters that preserve each backbone's observation and action interfaces. The PLDM spatial reference uses target-conditioned support and MPPI weight and action-update supervision (Appendix~\ref{app:D}). The physical-robot realization uses V-JEPA 2-AC with visual and proprioceptive inputs. Its CEM planner supervises PETAL through elite selection and candidate-distribution updates, with AM labels collected under the frozen PETAL-enabled controller. Parameters are not shared across backbone families. Appendix~\ref{app:H} identifies the remaining task backbones and completion rules, and Appendix~\ref{app:I} defines task success and interaction steps.

\section{Online planning algorithm}
\label{app:G}

All learned parameters remain fixed; only candidate sequences and optimizer statistics change within each control round.

\noindent\textbf{Algorithm G1: Closed-loop planning with AM and PETAL.}\par\smallskip

\noindent\textbf{Inputs.} Trained modules, current and goal observations, causal history, $H,h,k$, and fixed high-level and low-level search configurations.

\noindent\textbf{Control loop.} Repeat until environment termination or exhaustion of the task execution budget.

\begin{description}
\item[1] Encode the current and goal observations, retaining causal history; initialize or warm-start high-level search.
\item[2] At each high-level iteration, predict candidate macro-rollouts, score their first waypoints with AM, and update the plan using Equation~\eqref{eq:am-petal-8}.
\item[3] Take the returned plan's first predicted state as $w$; compute shared support $\kappa^*=K(z_t,w)$ and effect target using Equation~\eqref{eq:am-petal-5}.
\item[4] Initialize or warm-start low-level search. At each iteration, predict primitive-action outcomes, compute endpoint effects and anchors, and update actions using Equation~\eqref{eq:am-petal-6}.
\item[5] Execute the returned sequence's first $k$ actions, stopping on environment termination; update observations and history, then replan at both levels.
\end{description}

Both searches use their configured iterations and return optimized action sequences. AM's budget, local horizon $h$, and execution prefix $k$ follow the definitions in Appendix~\ref{app:E}. PETAL's support and target effect stay fixed across candidates and are recomputed for each new waypoint. Deployment replans both levels after feedback while retaining the labeling executor's local action-selection configuration. Task-specific direct-goal phases bypass high-level waypoint selection, including Reach-Wall's final 15 environment actions (Appendix~\ref{app:H.1}).

\section{Evaluation protocols}\label{app:H}

\subsection{Tasks and predictive backbones}\label{app:H.1}

The simulated comparisons use seven primary tasks and four backbone families, complemented by two additional long-horizon evaluations in Appendix~\ref{app:H.4}. PLDM supplies the low-level model for Diverse Maze and separately adapted models for Two-room and Counterflow Navigation. LeWM supplies the PushT and Cube backbones. Reach-Wall uses JEPA-WMs, and Button--Window uses DINO-WM. Every primary simulated task (as well as Button--Drawer) uses a single world-fixed camera rather than an egocentric view, with constant camera pose within and across episodes: global two-dimensional renderings in Counterflow and Two-room, fixed top-down views in Maze and PushT, and fixed external views in Cube, Reach-Wall, Button--Window, and Button--Drawer (supplementary Visual AntMaze follows OGBench's default agent-tracking third-person camera). Goal images are rendered by the same simulator under the same camera, lighting, and materials as episode observations, whereas intermediate hierarchical waypoints are model-predicted latent states. Each setting uses task-specific AM, PETAL, and high-level parameters.

\textbf{Diverse Maze.} Each method is evaluated once on each of 40 queries per difficulty group, giving 120 trials per method. Difficulty follows HWM's shortest grid-path distance $L$, with easy, medium, and hard groups defined by $L\in[5,8]$, $[9,12]$, and $[13,16]$, respectively \citep{zhang2026hwm}. All methods share the same queries, success criterion, and execution budget. Every baseline, including HWM and the offline goal-conditioned methods, is rerun from its public implementation on our offline dataset and query set, so all comparisons in Table~\ref{tab:results-1} share one protocol; absolute rates therefore differ from those reported by \citet{zhang2026hwm}. Both hierarchies use a ten-action local horizon and execute four actions before replanning. Table~\ref{tab:results-1} reports success separately for the three groups, and Table~\ref{tab:fixed-counts} lists the underlying counts.

\textbf{PushT and Cube.} Source-trajectory separations $d\in\{25,50,75\}$ define start--goal queries. Cube uses trajectory-goal queries rather than the standard OGBench goal distribution \citep{park2025ogbench}. Success is reported as mean $\pm$ sample standard deviation over three seeds, separately for each query separation.

\textbf{Reach-Wall.} All configurations use the same 96 queries and a 100-step budget. Success in Tables~\ref{tab:constraint-success} and~\ref{tab:component-ablations} means reaching the goal at least once within budget. Flat, HWM, and ExAbs reach the goal on 31, 33, and 44 queries, giving 32.29\%, 34.38\%, and 45.83\%, respectively. For reference, terminal success after the full budget is 21/96 (21.88\%), 28/96 (29.17\%), and 35/96 (36.46\%), respectively. The deployment policy switches to direct-goal low-level control for the final 15 environment actions.

\textbf{Two-room.} In the original layout, the upper passage permits only left-to-right motion, opposite to the evaluated crossing, whereas the lower passage is bidirectional. Evaluation uses original and mirrored layouts, 64 test episodes, and a 300-step budget.

\textbf{Counterflow Navigation.} The agent starts below a goal in the upper region. An adverse-flow region opposes direct upward travel, while narrow side corridors permit alternative routes. Evaluation comprises 200 tasks with a 250-step budget. Success rates are 26.00\%, 35.50\%, and 54.50\% for the flat planner, HWM, and ExAbs, respectively.

\textbf{Button--Window.} The task requires pressing a button to unlock a window before moving it to the target position. Each method runs once on each of 60 distinct start--goal configurations, giving 180 episodes across the three methods. Initial states, goal images, target window positions, and the 300-action budget are shared across methods. Success requires an active button-unlock state and a window-position error of at most 3\,cm, maintained simultaneously for five consecutive action steps. Execution stops when this condition is first completed, and the fifth qualifying step defines the completion time. Trials that do not complete this condition within 300 actions are failures. Flat DINO-WM, HWM, and ExAbs succeed on 0, 0, and 13 of 60 trials, respectively (Table~\ref{tab:button-window}).

\textbf{Physical robot.} An AgileX PiPER six-degree-of-freedom arm receives a fixed-view RGB image, end-effector pose, and gripper state. The deployment goal comprises an RGB image and its end-effector state. Actions specify end-effector pose increments, converted to joint commands by inverse kinematics, and a gripper command, matching the end-effector action interface of V-JEPA 2-AC \citep{assran2025vjepa2}. Each task uses ten start--goal configurations and five repetitions per method. Configurations are excluded from training, AM label collection, and tuning; the physical scene is reset and methods are interleaved. Timeouts, safety stops, and human interventions count as failures.

Basket transfer succeeds when the released object lies entirely inside the basket. Drawer loading succeeds when the released object lies inside the opened drawer; closing is not required. Raised transfer succeeds when the object passes over the obstacle without contact and is released with its center within 3\,cm of the planar target. The initial object position and the target lie on opposite sides of the obstacle. Camera and scene fixtures remain fixed while object, target, and arm starts vary. All three tasks share the adapted low-level predictor and, for ExAbs, the learned abstraction components and high-level model. Parameters are frozen during evaluation. An independent 50-trial repeat of basket transfer under the same held-out configurations and reset protocol yields 15/50 successes (30.00\%), consistent with the primary 14/50 (28.00\%) evaluation. Across failed hardware episodes, high-level subgoal ordering remains consistent while errors arise mainly from depth ambiguity under the single third-person RGB view during fine grasp closure or drawer-handle engagement. Model-predicted subgoals and deployment goal images are shown in Appendix~\ref{app:robot-sequences}.

\subsection{Baseline identities}\label{app:H.2}

GCIQL denotes goal-conditioned IQL; HIQL is a hierarchical goal-conditioned method, and HILP learns goal-conditioned policies from Hilbert representations. HWM denotes the PLDM hierarchy in Maze. ExAbs denotes our complete method, which integrates the AM and PETAL modules into the hierarchy.

In PushT and Cube, the HWM reference is Hi-LeWM \citep{caselli2026hilewm}, which adds an HWM-style high-level macro-action predictor to a frozen LeWM low-level planner. We evaluate the released Hi-LeWM checkpoints and planning configurations (Zenodo record 21353240, \url{https://doi.org/10.5281/zenodo.21353240}) without modification under our seeds and query sets. The four configurations in Tables~\ref{tab:results-4} and~\ref{tab:manipulation-full}, Hi-LeWM and Hi-LeWM-C under online and staged execution, are defined by \citet{caselli2026hilewm}. Hi-LeWM uses standard high-level CEM, whereas Hi-LeWM-C constrains the search around macro-actions encoded from training trajectories. Online replans the high level periodically, whereas staged commits to a sequence of high-level targets computed at the start of the episode; neither updates parameters during deployment. Hi-LeWM thus provides the HWM hierarchy on the same LeWM backbone as ExAbs, and all four configurations are evaluated on the same query sets and protocol as ExAbs. The physical-robot comparison shares one adapted V-JEPA 2-AC predictor. Its HWM-style reference uses randomly selected valid internal training boundaries, whereas ExAbs uses AM-selected boundaries.

In Table~\ref{tab:constraint-success}, Flat uses DINO-WM on Button--Window and Button--Drawer, JEPA-WMs on Reach-Wall, separately adapted PLDM models on Two-room and Counterflow, and LeWM on Visual AntMaze.

\begin{table}[!htbp]
\centering
\caption{\textbf{Complete manipulation success (\%).} Mean $\pm$ sample SD over three seeds at all source-trajectory separations. Hi-LeWM and Hi-LeWM-C follow \citet{caselli2026hilewm} (Appendix~\ref{app:H.2}). Bold marks the highest mean within each task and separation, including ties.}
\label{tab:manipulation-full}
\begingroup\small\setlength{\tabcolsep}{3pt}
\begin{tabular*}{\linewidth}{@{\extracolsep{\fill}}lccc@{}}
\toprule
Method & $d=25$ & $d=50$ & $d=75$\\
\midrule
\multicolumn{4}{l}{\textit{PushT}}\\
\AMinputrows{data/pusht_table_rows.tex}
\midrule
\multicolumn{4}{l}{\textit{Cube}}\\
\AMinputrows{data/cube_table_rows.tex}
\bottomrule
\end{tabular*}
\endgroup
\end{table}

\subsection{Training stages}\label{app:H.3}

After backbone adaptation, the encoder and low-level predictor remain fixed while the abstraction components and high-level dynamics are learned. AM additionally uses preparation-time execution outcomes, separate from predictive-training trajectories and evaluation episodes. In the robot experiment, these outcomes are collected with the frozen PETAL-enabled controller. Baselines keep their own search configurations (the released ones for Hi-LeWM), and execution budgets, counted in environment actions, are shared within each task.

\subsection{Additional sequential and locomotion tasks}\label{app:H.4}

To examine multi-stage precondition manipulation and higher-degree-of-freedom locomotion beyond the primary suite, we evaluate Button--Drawer and Visual AntMaze alongside Button--Window (Table~\ref{tab:extended-tasks}).

\textbf{Button--Drawer.} Using DINO-WM under the same visual-goal interface and 20-step local planning horizon as Button--Window, a robot arm must press a button to unlock a drawer before opening the drawer to its target configuration. Only the final goal image is provided, without stage annotations, and pressing the button alone does not satisfy the task rule. In Button--Window, successful ExAbs episodes average roughly 210 environment steps, exceeding ten times the local planning horizon. Evaluated across 60 start--goal configurations, ExAbs completes 11/60 trials (18.33\%), whereas HWM completes 0/60 (0.00\%).

\textbf{Visual AntMaze.} On OGBench \texttt{visual-antmaze-medium} \citep{park2025ogbench}, an eight-degree-of-freedom quadruped driven by joint torque commands must route around maze walls from pixels. All three planners use the official 50-task evaluation set with a 350-step execution budget. Flat uses a separately trained LeWM checkpoint. HWM and ExAbs share the released low-level model \citep{zhang2026hjepa} and task definitions, with physical initial states sampled separately for the two evaluations. Table~\ref{tab:extended-tasks} reports successes out of 50 tasks.

\section{Completion and action metrics}\label{app:I}

\subsection{Success and repetitions}\label{app:I.1}

Success is the percentage of scheduled trials satisfying the task's completion rule. AM labels describe fixed-waypoint completion, while task-level success concerns the final requested goal. Reach-Wall counts a trial as successful once the goal is reached within budget. Terminal success after the full budget is recorded separately for reference in Appendix~\ref{app:H.1}.

PushT and Cube report means and sample standard deviations over three seeds separately for each query separation. Other tasks report observed rates on fixed query sets, and Table~\ref{tab:fixed-counts} gives the underlying success counts. Main-text tables and three-seed appendix tables round rates to one decimal; fixed-set appendix tables report two decimals.

\begin{table}[!htbp]
\centering
\caption{\textbf{Success counts on fixed query sets.} Entries are successes/trials with the rate (\%) in parentheses.}
\label{tab:fixed-counts}
\begingroup\small\setlength{\tabcolsep}{3pt}
\begin{tabular*}{\linewidth}{@{\extracolsep{\fill}}lccc@{}}
\toprule
Maze method & Easy & Medium & Hard\\
\midrule
GCIQL & 31/40 (77.50) & 14/40 (35.00) & 9/40 (22.50)\\
HIQL & 34/40 (85.00) & 25/40 (62.50) & 17/40 (42.50)\\
HILP & 16/40 (40.00) & 5/40 (12.50) & 3/40 (7.50)\\
PLDM & 36/40 (90.00) & 26/40 (65.00) & 23/40 (57.50)\\
HWM & 40/40 (100.00) & 37/40 (92.50) & 31/40 (77.50)\\
ExAbs & 40/40 (100.00) & 39/40 (97.50) & 36/40 (90.00)\\
\midrule
Task & Flat & HWM & ExAbs\\
\midrule
Button--Window & 0/60 (0.00) & 0/60 (0.00) & 13/60 (21.67)\\
Reach-Wall & 31/96 (32.29) & 33/96 (34.38) & 44/96 (45.83)\\
Two-room & 0/64 (0.00) & 5/64 (7.81) & 13/64 (20.31)\\
Counterflow & 52/200 (26.00) & 71/200 (35.50) & 109/200 (54.50)\\
Basket transfer & 2/50 (4.00) & 10/50 (20.00) & 14/50 (28.00)\\
Drawer loading & 0/50 (0.00) & 5/50 (10.00) & 8/50 (16.00)\\
Raised transfer & 0/50 (0.00) & 12/50 (24.00) & 15/50 (30.00)\\
\bottomrule
\end{tabular*}
\endgroup
\end{table}

\subsection{Successful-trial step means}\label{app:I.2}

Step means average environment actions over each method's own successful trials, giving the conditional execution length given success. All scheduled trials contribute to task success rates.

\begin{table}[!htbp]
\centering
\caption{\textbf{Successful-trial step means.} Values plotted in Figure~\ref{fig:execution-steps}; each entry averages the corresponding method's own successful trials. HWM is the PLDM hierarchy in Maze and Hi-LeWM online in PushT and Cube.}
\label{tab:s1}
\begingroup\AMresulttable
\begin{tabularx}{\linewidth}{L{1.45}C{0.85}C{0.85}C{0.85}}
\toprule
Task and group & Flat & HWM & ExAbs \\
\midrule
Maze Easy & 405.56 & 103.43 & 86.78 \\
Maze Medium & 462.65 & 166.30 & 135.95 \\
Maze Hard & 482.00 & 244.19 & 219.89 \\
\midrule
PushT & 31.13 & 24.32 & 20.38 \\
Cube & 12.05 & 6.99 & 6.09 \\
\bottomrule
\end{tabularx}
\endgroup
\end{table}

\begin{figure}[!htbp]
\centering
\includegraphics[width=0.55\linewidth]{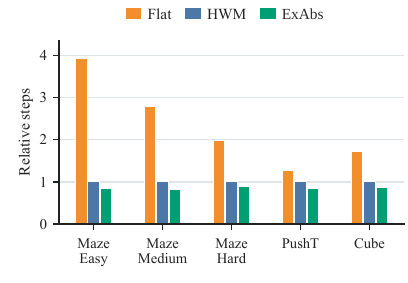}
\caption{\textbf{Successful-execution steps.} Mean environment steps over each method's own successful trials, normalized by the HWM mean in the same setting. Raw values are in Table~\ref{tab:s1}.}
\label{fig:execution-steps}\label{fig:manipulation-steps}
\end{figure}

Figure~\ref{fig:execution-steps} divides each mean by the HWM mean in the same setting, which displays relative differences while keeping each task on its own step scale. Flat denotes PLDM for Maze and LeWM for the manipulation tasks. ExAbs uses fewer steps than both references in all five settings, including Maze Easy, where ExAbs and HWM succeed on the same 40 queries.

\subsection{Figure and table conventions}\label{app:I.3}

Step figures display the conditional means defined above. Table bolding marks the largest observed mean, including ties. Qualitative comparisons use matched starts and goals and normalized display time. The waypoint columns contain representative predictions, with timing conventions specified in Appendix~\ref{app:sequences}. Both successful and unsuccessful executions are included.

\section{AM execution diagnostics}\label{app:am-diagnostics}

\subsection{Fixed-waypoint protocol and probability readouts}

Figure~\ref{fig:am-executability}a--b evaluates one frozen AM checkpoint, trained for the full-latent controller described below, on 400 observed source--waypoint transitions across six Maze layouts that are disjoint from the 25 layouts used to train AM. Candidates were observed forward transitions with recorded trajectory gaps of 8--32 actions, selected independently of execution outcomes and AM scores. Source states already satisfying the completion criterion were excluded. The six layouts contributed 67, 67, 67, 67, 66, and 66 attempts.

The frozen full-latent baseline controller, without PETAL, held each requested waypoint fixed while replanning from feedback. Its MPPI planner used a ten-action horizon, 500 candidates, one refinement, temperature 0.0025, and noise scale 5. Actions were replanned after every four environment control actions. Attempts were observed for at most 32 actions. Completion was the first post-action state with planar distance at most 0.5 from the waypoint or positive environment reward. The prespecified primary budget was ten actions, with 274 completed and 126 uncompleted requests.

AM supplied raw budget-dependent probabilities, without the held-out calibration used during planning. The distance comparator used negative latent endpoint mean-squared error as a ranking score. The constant prior was estimated independently from 18,473 validation records across four equally weighted layouts. Its ten-action probability was 0.642. Brier scores compare AM with the prior, while AUROC compares AM with latent distance (Table~\ref{tab:am-global-complete}).

\begin{table}[!htbp]
\centering
\caption{\textbf{Overall AM diagnosis at ten actions.} Estimates weight layouts equally. Brackets are 95\% layout-cluster bootstrap intervals. A dash denotes an inapplicable readout.}
\label{tab:am-global-complete}
\begingroup\AMresulttable
\begin{tabularx}{\linewidth}{L{0.95}C{1.025}C{1.025}}
\toprule
Scoring rule & AUROC $\uparrow$ & Brier $\downarrow$ \\
\midrule
AM & 0.793 [0.725, 0.860] & 0.191 [0.181, 0.200] \\
Latent distance & 0.547 [0.508, 0.592] & --- \\
Validation prior & --- & 0.218 [0.208, 0.230] \\
\bottomrule
\end{tabularx}
\AMtablenotes{The paired AM-minus-distance AUROC difference is 0.246 [0.153, 0.326]; the prior-minus-AM Brier reduction is 0.027 [0.019, 0.037].}
\endgroup
\end{table}

Overall statistics use an equal-layout mixture, with each query weighted inversely by its layout's query count. Uncertainty uses 2,000 percentile bootstrap resamples of the six layout clusters, preserving method pairing and shared attempts across budgets. A probability-bin analysis with bins of width 0.2 shows that the raw scores are well ordered but compressed: queries with mean predicted probability 0.538 complete at a rate of 0.270, whereas those with mean prediction 0.672 complete at a rate of 0.796. Planning therefore uses the per-budget calibrated scores of Appendix~\ref{app:B.3}.

\subsection{Within-source candidate comparisons}

The same 400 attempts formed 153 source groups. Each group shared its layout, source episode, timestep, and restored physical source state. The candidate analysis uses all 111 multi-candidate groups for selected completion and their 46 mixed-outcome groups for concordance; the 42 singleton groups do not admit within-source selection. Groups with identical outcomes remain in selection estimates but do not define success--failure rankings.

Concordance is the fraction of completed--uncompleted candidate pairs correctly ordered within a group, with half credit for tied scores. Selected completion is the observed completion indicator of the highest-scoring candidate, averaged uniformly over ties. Group summaries are averaged equally within each layout and then across layouts. The five scoring rules use the same eligible groups and paired layout resamples. Uniform selection averages the completion indicators of all candidates within each group, giving its expected completion rate. Figure~\ref{fig:am-executability}b displays this reference alongside latent-distance and AM selection. Physical distance and shorter recorded trajectory gap use information unavailable to the visual planner; Table~\ref{tab:am-source-controlled} reports both controls with their intervals.

\begin{table}[!htbp]
\centering
\caption{\textbf{Within-source diagnosis.} Concordance uses 46 mixed-outcome groups; selected completion uses all 111 multi-candidate groups. Brackets are 95\% percentile intervals from 2,000 paired layout-cluster bootstrap resamples.}
\label{tab:am-source-controlled}
\begingroup\AMresulttable
\begin{tabularx}{\linewidth}{L{0.95}C{1.025}C{1.025}}
\toprule
Scoring rule & Concordance $\uparrow$ & \shortstack{Selected completion\\(\%) $\uparrow$} \\
\midrule
Uniform & 0.500 [0.500, 0.500] & 67.10 [62.05, 71.73] \\
Latent distance & 0.689 [0.596, 0.796] & 71.49 [67.84, 75.96] \\
AM & 0.863 [0.768, 0.953] & 82.25 [77.32, 87.10] \\
\midrule
Physical distance$^{\dagger}$ & 0.988 [0.970, 1.000] & 86.82 [82.60, 90.70] \\
Shorter trajectory gap$^{\dagger}$ & 0.992 [0.977, 1.000] & 86.82 [82.60, 90.70] \\
\bottomrule
\end{tabularx}
\AMtablenotes{$^{\dagger}$Privileged diagnostic controls. The paired AM-minus-latent differences are 0.174 [0.030, 0.311] in concordance and 10.77 [4.60, 17.25] percentage points in selected completion, computed before rounding. Selected completion is evaluated retrospectively from the recorded fixed-waypoint attempts.}
\endgroup
\end{table}

AM ranks completion more accurately and selects more frequently completed waypoints than the backbone's latent matching rule, closing most of the gap between latent distance and the privileged references using only the planner's latent inputs.

\subsection{Budget-dependent prediction}

Table~\ref{tab:am-budget-summary} reports all evaluated budgets from the same 400 attempts. AM has higher AUROC than latent distance and lower Brier error than the validation prior at every evaluated budget, with the largest AUROC gains (0.30--0.37) at budgets of 16--32 actions. Each budget specifies a completion event and queried CDF value, while the local horizon and execution procedure remain fixed. Budget-specific priors and completion counts accompany the scores to show changes in completion prevalence.

\begin{table}[!htbp]
\centering
\caption{\textbf{Budget-dependent AM diagnosis.} All rows use the same 400 attempts and equal-layout weighting. Parenthetical completion counts are unweighted. Brackets denote 95\% layout-cluster bootstrap intervals.}
\label{tab:am-budget-summary}
\begingroup\AMresulttable
\setlength{\tabcolsep}{3pt}
\begin{tabularx}{\linewidth}{C{0.70}C{1.075}C{1.075}C{1.075}C{1.075}}
\toprule
\shortstack{Budget\\(completed)} & \shortstack{AM\\AUROC} & \shortstack{Latent distance\\AUROC} & \shortstack{AM\\Brier} & \shortstack{Prior\\Brier} \\
\midrule
\shortstack{8\\(215)} & \shortstack{0.733\\{[0.658, 0.811]}} & \shortstack{0.526\\{[0.485, 0.562]}} & \shortstack{0.240\\{[0.233, 0.246]}} & \shortstack{0.251\\{[0.250, 0.251]}} \\
\addlinespace[2pt]
\shortstack{10\\(274)} & \shortstack{0.793\\{[0.725, 0.860]}} & \shortstack{0.547\\{[0.508, 0.592]}} & \shortstack{0.191\\{[0.181, 0.200]}} & \shortstack{0.218\\{[0.208, 0.230]}} \\
\addlinespace[2pt]
\shortstack{16\\(339)} & \shortstack{0.871\\{[0.807, 0.926]}} & \shortstack{0.506\\{[0.452, 0.557]}} & \shortstack{0.109\\{[0.092, 0.123]}} & \shortstack{0.130\\{[0.110, 0.150]}} \\
\addlinespace[2pt]
\shortstack{24\\(364)} & \shortstack{0.908\\{[0.874, 0.937]}} & \shortstack{0.570\\{[0.495, 0.626]}} & \shortstack{0.069\\{[0.051, 0.090]}} & \shortstack{0.083\\{[0.062, 0.110]}} \\
\addlinespace[2pt]
\shortstack{32\\(372)} & \shortstack{0.879\\{[0.819, 0.925]}} & \shortstack{0.580\\{[0.437, 0.662]}} & \shortstack{0.056\\{[0.034, 0.081]}} & \shortstack{0.067\\{[0.043, 0.097]}} \\
\bottomrule
\end{tabularx}
\endgroup
\end{table}

\begin{figure}[!htbp]
\centering
\includegraphics[width=0.94\linewidth]{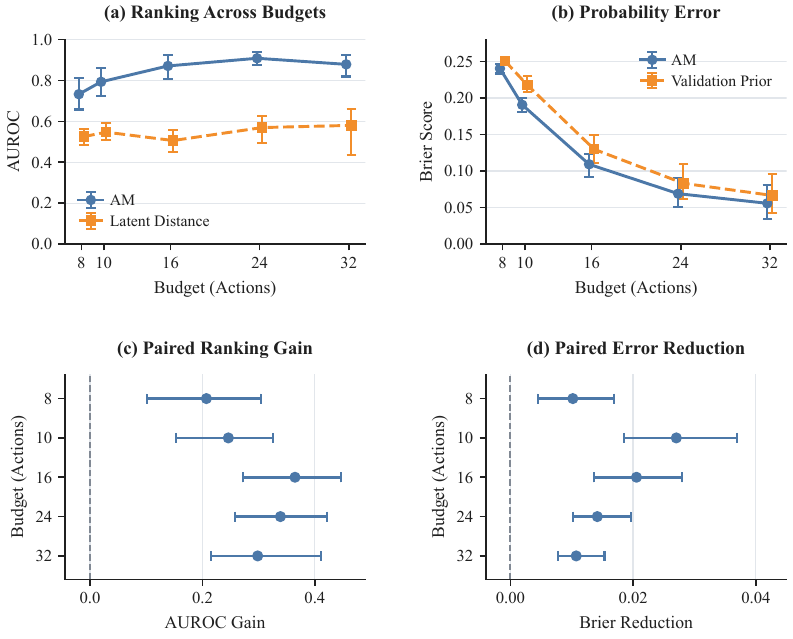}
\caption{\textbf{Budget-dependent prediction quality and paired improvements.} (a) AUROC for AM and negative latent distance. (b) Brier scores for AM and independent budget-specific validation priors. (c) AUROC gain, AM minus latent distance. (d) Brier reduction, validation prior minus AM. Positive values in the lower panels favor AM; dashed lines mark zero difference. Points are layout-balanced estimates; bars are 95\% percentile intervals from the same 2,000 layout-cluster resamples over six layouts. Upper-panel series are offset horizontally by 0.23 actions for readability. Budgets are 8, 10, 16, 24, and 32 actions from the same 400 attempts.}
\label{fig:am-budget-diagnostics}
\end{figure}

Figure~\ref{fig:am-budget-diagnostics} complements the marginal intervals with paired differences across budgets.

\FloatBarrier

\section{PETAL representation diagnostics}\label{app:petal-diagnostics}

\subsection{Frozen-model readout protocol}
Frozen-model diagnostics quantify motion readout, target-specific responses, and sensitivity to controlled appearance changes. All control models are fixed, three probe fits are averaged before resampling, and intervals resample each cohort's independent units.

The Reach-Wall readout uses 16,384 training windows, 1,019 calibration windows, and 1,029 diagnostic windows from 15 source episodes. Source episodes are the independent resampling units, with overlapping windows kept together. Each predicted transition is produced by the retrained high-level predictor (L2) from an executed action segment. PETAL and matched random use the same feature dimension, preprocessing, probe architecture, and fitting budget. The Full-state features reference retains the complete source-endpoint features and gives the probe a larger input. The two proprioception references read out displacement from the predicted low-dimensional proprioceptive state, a channel that directly encodes the target quantity. Table~\ref{tab:petal-probe-controls} reports all five readouts.

\begin{table}[!ht]
\centering
\AMresulttable
\caption{\textbf{Predicted-transition readout on Reach-Wall.} Mean Euclidean XYZ error is in millimeters; brackets give 95\% source-episode bootstrap intervals. Parameter counts refer only to the probe.}
\label{tab:petal-probe-controls}
\begin{tabular*}{\linewidth}{@{\extracolsep{\fill}}lrr@{}}
\toprule
Readout & Probe parameters & Error [95\% interval] \\
\midrule
PETAL & 6,916 & 17.53 [15.98, 19.19] \\
Matched random & 6,916 & 23.91 [20.89, 27.11] \\
Full-state features & 26,215,172 & 51.26 [48.32, 54.09] \\
Predicted proprioception, MLP & 1,796 & 17.57 [16.01, 19.23] \\
Direct predicted displacement & 0 & 17.59 [16.04, 19.23] \\
\bottomrule
\end{tabular*}
\end{table}

PETAL's mean error is lower than matched random in 13 of the 15 episode averages, an overall reduction of 26.7\%. It also matches the proprioception references (17.53 vs.\ 17.57 and 17.59\,mm), although PETAL is trained without displacement supervision. The table uses a 10,000-draw percentile bootstrap summary; the main figure uses a separate 5,000-draw summary of the same observations.

\subsection{Paired appearance intervention}
The appearance cohort comprises 96 executed 15-step action prefixes, separate from the preceding readout cohort. Native, cool, and warm material colors share physical transitions, endpoints, and camera geometry. Frozen representations are recomputed under each appearance without refitting the probes; predicted-transition probes receive model-predicted endpoints rather than true future states. The 288 renderings form three paired conditions over the physical prefixes. Native proprioceptive inputs remain available in every condition.

\begin{table}[!ht]
\centering
\AMresulttable
\setlength{\tabcolsep}{4pt}
\caption{\textbf{Displacement error under recoloring.} Absolute errors in millimeters. Means and 95\% paired query-bootstrap intervals use the same 96 physical prefixes.}
\label{tab:petal-appearance-error}
\begin{tabular*}{\linewidth}{@{\extracolsep{\fill}}lccc@{}}
\toprule
Readout & Native & Cool & Warm \\
\midrule
PETAL & \shortstack{28.80\\{}[25.74, 31.97]} & \shortstack{25.07\\{}[22.93, 27.26]} & \shortstack{28.31\\{}[25.93, 30.74]} \\
\addlinespace[3pt]
Matched random & \shortstack{91.17\\{}[85.84, 96.86]} & \shortstack{88.46\\{}[83.19, 94.03]} & \shortstack{109.94\\{}[103.78, 116.47]} \\
\addlinespace[3pt]
Full-state features & \shortstack{65.66\\{}[63.42, 67.96]} & \shortstack{68.24\\{}[64.50, 71.98]} & \shortstack{63.98\\{}[59.73, 68.37]} \\
\addlinespace[3pt]
Predicted proprioception, MLP & \shortstack{24.44\\{}[21.93, 27.10]} & \shortstack{20.80\\{}[18.95, 22.73]} & \shortstack{26.21\\{}[23.84, 28.67]} \\
\addlinespace[3pt]
Direct predicted displacement & \shortstack{24.20\\{}[21.49, 27.05]} & \shortstack{20.26\\{}[18.30, 22.29]} & \shortstack{26.08\\{}[23.55, 28.73]} \\
\bottomrule
\end{tabular*}
\end{table}
\begin{figure}[!ht]
\centering
\includegraphics[width=\linewidth]{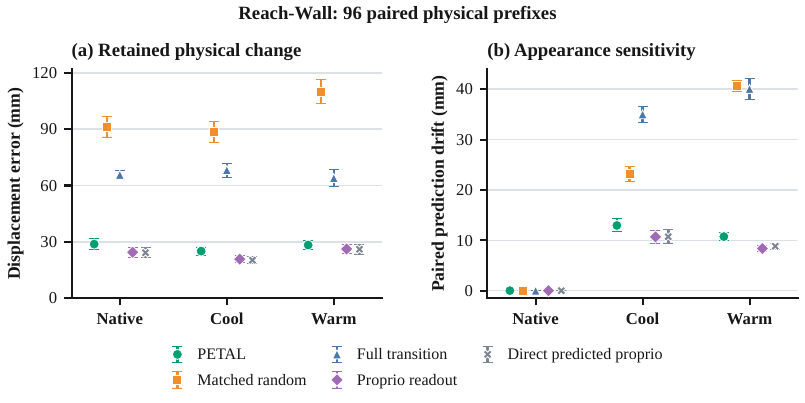}
\caption{\textbf{Appearance controls on matched physical transitions.} (a) Displacement readout error and (b) drift from the native-color readout for all five representations. Points show means and bars show 95\% paired query-bootstrap intervals over 96 physical prefixes, after averaging the three probe fits. Plot labels Full transition, Proprio readout, and Direct predicted proprio denote the Full-state features, Predicted proprioception (MLP), and Direct predicted displacement references. Native drift is zero by definition. Figure~\ref{fig:module-diagnostics}d summarizes the same cohort.}
\label{fig:petal-appearance-controls}
\end{figure}

\begin{table}[!ht]
\centering
\AMresulttable
\caption{\textbf{Recoloring-induced readout drift.} Same 96 prefixes as Table~\ref{tab:petal-appearance-error}. Values are means in millimeters with 95\% paired query-bootstrap intervals. Drift is the Euclidean distance from the native-color readout.}
\label{tab:petal-appearance-drift}
\begin{tabular*}{\linewidth}{@{\extracolsep{\fill}}lrr@{}}
\toprule
Readout & Cool & Warm \\
\midrule
PETAL & 12.94 [11.67, 14.31] & 10.74 [10.00, 11.53] \\
Matched random & 23.18 [21.69, 24.71] & 40.67 [39.50, 41.80] \\
Full-state features & 35.01 [33.34, 36.65] & 40.06 [38.02, 42.10] \\
Predicted proprioception, MLP & 10.67 [9.46, 12.00] & 8.36 [7.81, 8.95] \\
Direct predicted displacement & 10.72 [9.46, 12.10] & 8.81 [8.23, 9.40] \\
\bottomrule
\end{tabular*}
\end{table}

Under both recolorings, PETAL retains lower error and drift than matched random and Full-state features, reducing drift by 63.0\% and 73.2\% relative to Full-state features. Its drift approaches that of the proprioception references (Tables~\ref{tab:petal-appearance-error} and~\ref{tab:petal-appearance-drift}), indicating that in this out-of-distribution probe PETAL largely discounts appearance changes that leave the physical transition unchanged.
\subsection{Same-start target responses in Maze}
The Maze cohort contains eight maps and 32 starting states, each paired with two physically executed targets over the same 40-primitive-step window. It contains 32 target pairs and 64 transitions. Let $\Delta d$ denote the difference between the two executed displacements and $\Delta\hat d$ the corresponding difference between probe readouts. Positive alignment and signed response gain are defined as
\begin{equation*}
\mathbf{1}\!\left[\langle\Delta\hat d,\Delta d\rangle>0\right],
\qquad
g=\frac{\langle\Delta\hat d,\Delta d\rangle}{\|\Delta d\|_2^2}.
\end{equation*}
An exact target-induced displacement difference has gain one, while positive alignment measures agreement in direction. Table~\ref{tab:petal-maze-response} reports direction and magnitude together, averaging across three probe fits. Source only reads out from source-state features alone, so both targets receive the same readout.

\begin{table}[!ht]
\centering
\AMresulttable
\caption{\textbf{Target-specific responses in Maze.} Direction and magnitude over 32 pairs from eight maps. Alignment is the percentage of target pairs with a positive inner product between readout and executed displacement differences.}
\label{tab:petal-maze-response}
\begin{tabular*}{\linewidth}{@{\extracolsep{\fill}}lrr@{}}
\toprule
Readout & Positive alignment (\%) & Signed response gain \\
\midrule
PETAL & 100.00 & 0.302 \\
Matched random & 81.25 & 0.217 \\
Full-state features & 100.00 & 1.137 \\
Source only & 0.00 & 0.000 \\
\bottomrule
\end{tabular*}
\end{table}

\begin{figure}[!ht]
\centering
\includegraphics[width=\linewidth]{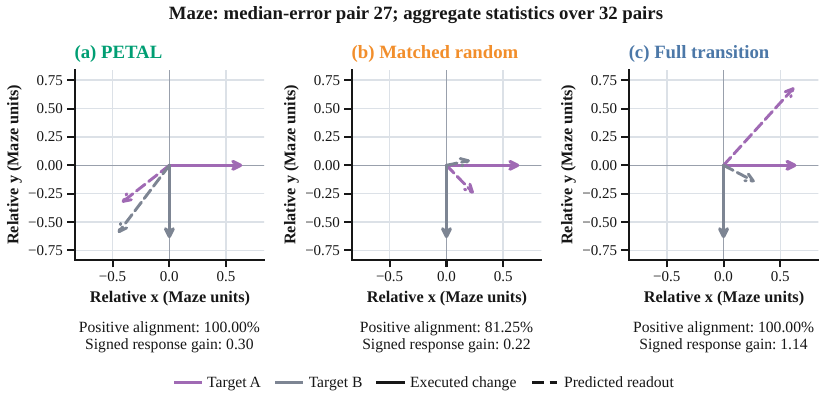}
\caption{\textbf{Target-specific motion readouts in Maze.} Solid arrows show executed displacements; dashed arrows show probe readouts for two targets sharing a starting state. Pair 27 has the upper-median PETAL pair error among the 32 pairs. The plot label Full transition denotes the Full-state features reference. Readout arrows are shown without bias removal or rescaling. Footer statistics summarize all 32 pairs, averaged over three fits.}
\label{fig:petal-maze-intent}
\end{figure}
\FloatBarrier

\subsection{Candidate selection and closed-loop control under background shifts}
\label{app:petal-bg-controls}

To test whether shared static scene content cancels in full-state latent comparisons, we evaluate four controlled interventions that modify only task-irrelevant background appearance while keeping camera geometry, initial states, physical goals, dynamics, models, and planning budgets fixed (online AM disabled throughout; Table~\ref{tab:petal-bg-controls}):
\begin{enumerate}
\item \textbf{Real outcomes (Control 1):} Fixed candidate action sequences and their ground-truth physical outcomes are rendered under a common background and rescored after changing that background. Because no predicted endpoint enters the score, prediction error and cross-level predictor mismatch play no role; changes in physical attainment of the selected candidate directly reflect encoder entanglement between background and pose.
\item \textbf{Episode-constant shift (Control 2):} Current, historical, and goal observations all share the modified background throughout closed-loop hierarchical execution, measuring full-task success.
\item \textbf{Expert local targets (Control 3):} Only the goal image is rendered on the modified background while pursuing fixed physical local endpoints from expert trajectories.
\item \textbf{Handoff local targets (Control 4):} Same setup as Control 3 using physical endpoints reached at the first hierarchical handoff.
\end{enumerate}
Complete numerical results across all four controls are reported in Table~\ref{tab:petal-bg-controls} (Appendix~\ref{app:extended-evaluations}). In Control~1, changing the shared background alters candidate rankings even on ground-truth physical outcomes, lowering base-scoring attainment in three of the five tasks: from 37.5\% to 15.6\% on Two-room (32-query medium group), 56.0\% to 44.0\% on PushT, and 78.0\% to 70.0\% on Cube. PETAL reduces the drop in each of those three tasks and preserves 97.0\% local attainment on Counterflow in Controls~3 and~4 versus 62.0\% and 55.5\% without PETAL.
\FloatBarrier

\section{Module ablations}
\label{app:ablation-details}

\subsection{Configurations and complete success summaries}

Five configurations cover six tasks and eleven settings. L2 is the high-level model retrained on AM-selected trajectory segments, evaluated without AM or PETAL scoring during deployment. Every augmented configuration uses L2 as the hierarchy's high-level world model and adds AM, PETAL, or both; the last is ExAbs. HWM is task specific and denotes Hi-LeWM online in PushT and Cube. Tables~\ref{tab:ablation-seed-details} and~\ref{tab:ablation-fixed-details} give the summaries underlying Table~\ref{tab:component-ablations}, and Appendix~\ref{app:I} reports completion steps.

\begin{table}[!htbp]
\centering
\caption{\textbf{Three-seed ablations.} Success rates (\%) are mean $\pm$ sample SD. All augmented columns use L2 as the high-level world model. Bold marks the highest mean, including ties.}
\label{tab:ablation-seed-details}
\begingroup
\footnotesize
\setlength{\tabcolsep}{3pt}
\renewcommand{\arraystretch}{1.18}
\begin{tabularx}{\linewidth}{L{1.3}C{0.94}C{0.94}C{0.94}C{0.94}C{0.94}}
\toprule
Setting & HWM & L2 & +AM & +PETAL & ExAbs \\
\midrule
PushT $d=25$ & $72.7\pm1.2$ & $81.3\pm1.2$ & $82.7\pm3.1$ & $81.3\pm1.2$ & $\mathbf{83.3}\pm3.1$ \\
PushT $d=50$ & $30.7\pm5.2$ & $28.7\pm1.9$ & $28.0\pm3.3$ & $32.7\pm3.4$ & $\mathbf{40.7}\pm2.5$ \\
PushT $d=75$ & $14.0\pm3.5$ & $19.3\pm1.2$ & $21.3\pm8.3$ & $22.0\pm3.5$ & $\mathbf{24.0}\pm3.5$ \\
\addlinespace[3pt]
Cube $d=25$ & $68.0\pm3.5$ & $64.7\pm5.0$ & $66.7\pm6.4$ & $66.7\pm3.1$ & $\mathbf{68.7}\pm3.1$ \\
Cube $d=50$ & $56.0\pm3.5$ & $58.7\pm4.2$ & $\mathbf{59.3}\pm6.4$ & $58.7\pm4.2$ & $\mathbf{59.3}\pm6.4$ \\
Cube $d=75$ & $68.7\pm8.3$ & $69.3\pm9.5$ & $68.7\pm10.3$ & $68.7\pm11.0$ & $\mathbf{72.7}\pm4.6$ \\
\bottomrule
\end{tabularx}
\endgroup
\end{table}

\begin{table}[!htbp]
\centering
\caption{\textbf{Fixed-set ablations.} Values are success rates (\%) from one evaluation per configuration. All augmented columns use L2 as the high-level world model. Bold marks the largest rate, including ties.}
\label{tab:ablation-fixed-details}
\begingroup
\small
\setlength{\tabcolsep}{3pt}
\renewcommand{\arraystretch}{1.15}
\begin{tabularx}{\linewidth}{L{1.3}C{0.94}C{0.94}C{0.94}C{0.94}C{0.94}}
\toprule
Setting & HWM & L2 & +AM & +PETAL & ExAbs \\
\midrule
Maze Medium & 92.50 & 95.00 & \textbf{97.50} & 92.50 & \textbf{97.50} \\
Maze Hard & 77.50 & 82.50 & 82.50 & 85.00 & \textbf{90.00} \\
Reach-Wall & 34.38 & 36.46 & 37.50 & \textbf{47.92} & 45.83 \\
Counterflow & 35.50 & 37.50 & 44.50 & \textbf{56.50} & 54.50 \\
Two-room & 7.81 & 9.38 & 15.63 & 15.63 & \textbf{20.31} \\
\bottomrule
\end{tabularx}
\endgroup
\end{table}

ExAbs improves success over HWM in all eleven settings and attains the highest or tied-highest success in nine of them. Retraining on AM-selected segments (L2) already improves over HWM in nine settings, and completion-aware selection and effect-based control add complementary, task-dependent gains on top of it.

\FloatBarrier
\subsection{Protocol distinctions}

\textbf{Reach-Wall.} All ablation rates use goal attainment within the same 100-step evaluation budget. The HWM reference is 33/96 (34.38\%), as in Table~\ref{tab:constraint-success}. The L2, +AM, +PETAL, and ExAbs counts are 35, 36, 46, and 44 out of 96. Appendix~\ref{app:H.1} specifies the completion rule and final direct-goal control phase.

\textbf{Cube.} +AM uses AM trained with the full-latent executor, and ExAbs uses AM trained with the PETAL-enabled executor, so each column pairs AM with the local-control objective that produced its labels.

\textbf{Two-room.} The module comparison uses the same 64 test episodes and 300-step budget as Table~\ref{tab:constraint-success}.

\subsection{Additional robustness checks}
\label{app:robustness}

\textbf{Counterflow: stronger baselines and sensitivity.} Table~\ref{tab:counterflow-robustness} reruns Counterflow on the same 200 tasks, 250-step budget, checkpoints, and planner seed as Table~\ref{tab:constraint-success}, changing one factor per row. Doubling HWM's candidates at both levels or lengthening its local horizon raises its success by at most 6.0 points, and both variants remain below ExAbs, so the gain is not explained by additional search. Across seven single-factor changes to ExAbs's AM weight $\lambda_{\mathrm{AM}}$, reference budget $B_0$, and threshold weight $\lambda_{\mathrm{bar}}$ (Equation~\eqref{eq:am-petal-8}), success stays within 50.5--56.5\%, and every paired interval against the default includes zero. All seven settings exceed every HWM variant.

\begin{table}[!htbp]
\centering
\caption{\textbf{Counterflow robustness.} Success counts (rates, \%) over the same 200 tasks, one evaluation per row. Differences are relative to default ExAbs in percentage points, with 95\% paired bootstrap intervals over tasks. Multipliers scale the default value.}
\label{tab:counterflow-robustness}
\begingroup
\small
\setlength{\tabcolsep}{3pt}
\renewcommand{\arraystretch}{1.15}
\begin{tabularx}{\linewidth}{L{0.95}L{1.35}C{0.8}C{0.9}}
\toprule
Method & Change & Success & $\Delta$ vs.\ ExAbs \\
\midrule
ExAbs & Default & 109/200 (54.50) & -- \\
\addlinespace[2pt]
HWM & Default & 71/200 (35.50) & $-19.0$ $[-28.0,-9.5]$ \\
HWM & $2\times$ candidates, both levels & 72/200 (36.00) & $-18.5$ $[-27.5,-9.5]$ \\
HWM & Local horizon $h{+}5$ & 83/200 (41.50) & $-13.0$ $[-22.5,-3.5]$ \\
\addlinespace[2pt]
ExAbs & $\lambda_{\mathrm{AM}}\times 2$ & 110/200 (55.00) & $+0.5$ $[-5.5,6.5]$ \\
ExAbs & $\lambda_{\mathrm{AM}}\times 0.5$ & 106/200 (53.00) & $-1.5$ $[-7.5,4.5]$ \\
ExAbs & $B_0\times 1.5$ & 106/200 (53.00) & $-1.5$ $[-7.5,4.5]$ \\
ExAbs & $B_0\times 0.5$ & 101/200 (50.50) & $-4.0$ $[-10.0,2.0]$ \\
ExAbs & $\lambda_{\mathrm{bar}}\times 2$ & 101/200 (50.50) & $-4.0$ $[-10.5,2.5]$ \\
ExAbs & $\lambda_{\mathrm{bar}}\times 0.5$ & 113/200 (56.50) & $+2.0$ $[-4.0,8.0]$ \\
ExAbs & $\lambda_{\mathrm{bar}}=0$ & 112/200 (56.00) & $+1.5$ $[-5.0,8.0]$ \\
\bottomrule
\end{tabularx}
\endgroup
\end{table}

\textbf{Two-room: additional planner seeds.} Table~\ref{tab:tworoom-seeds} repeats the Two-room comparison with two new planner seeds, keeping the frozen models, 64 test episodes, and 300-step budget fixed. ExAbs succeeds in 12 and 9 episodes, against 1 and 0 for HWM; averaged over the two seeds, the gain is 15.6 points (95\% interval $[7.8, 24.2]$, resampling test episodes).

\begin{table}[!htbp]
\centering
\caption{\textbf{Two-room with additional planner seeds.} Success counts (rates, \%) over 64 test episodes. $p$ is the two-sided exact McNemar test on paired episodes.}
\label{tab:tworoom-seeds}
\begingroup
\small
\setlength{\tabcolsep}{4pt}
\renewcommand{\arraystretch}{1.15}
\begin{tabularx}{\linewidth}{L{1.0}C{1.0}C{1.0}C{1.0}}
\toprule
Planner seed & HWM & ExAbs & $p$ \\
\midrule
Seed A & 1/64 (1.56) & \textbf{12/64 (18.75)} & 0.003 \\
Seed B & 0/64 (0.00) & \textbf{9/64 (14.06)} & 0.004 \\
\addlinespace[2pt]
Mean & 0.78 & \textbf{16.41} & -- \\
\bottomrule
\end{tabularx}
\endgroup
\end{table}

\FloatBarrier
\subsection{Extended tasks, background controls, internal PETAL ablations, and offline hierarchy baselines}
\label{app:extended-evaluations}

Table~\ref{tab:extended-tasks} summarizes the extended sequential and locomotion evaluations defined in Appendix~\ref{app:H.4}, and Table~\ref{tab:petal-bg-controls} reports the four background-shift controls defined in Appendix~\ref{app:petal-bg-controls}.

\begin{table}[!htbp]
\centering
\caption{\textbf{Extended sequential and locomotion benchmarks.} Entries show complete-task successes/trials and rates (\%); protocols in Appendix~\ref{app:H.4}.}
\label{tab:extended-tasks}
\begingroup\AMresulttable
\begin{tabularx}{\linewidth}{@{}l>{\raggedright\arraybackslash}Xrrr@{}}
\toprule
Task & Challenge & Flat & HWM & ExAbs \\
\midrule
Button--Window & Press button, then slide window & 0/60 (0.00) & 0/60 (0.00) & \textbf{13/60 (21.67)} \\
Button--Drawer & Press button, then open drawer & 0/60 (0.00) & 0/60 (0.00) & \textbf{11/60 (18.33)} \\
Visual AntMaze & 8-DoF quadruped locomotion and routing & 8/50 (16.00) & 18/50 (36.00) & \textbf{23/50 (46.00)} \\
\bottomrule
\end{tabularx}
\endgroup
\end{table}

\begin{table}[!htbp]
\centering
\caption{\textbf{Background-shift controls across five tasks covering all four protocols (native $\rightarrow$ modified background, \%).} Online AM is disabled in all arms (protocols in Appendix~\ref{app:petal-bg-controls}). Two-room uses the 32-query medium group; Control~2 averages three planning seeds on Counterflow, Cube, and Reach-Wall, and all other entries use one matched planning seed. Control~1 reports physical attainment of the selected real candidate; Control~2 reports full-task success; Controls~3--4 report local-target attainment. On Reach-Wall under Control~2, PETAL retains $47.9{\to}40.6\%$ versus $31.9{\to}20.5\%$ without PETAL; on Maze Medium and Hard under Control~3, PETAL retains $100{\to}90.0\%$ and $100{\to}87.5\%$ versus $100{\to}87.5\%$ and $100{\to}85.0\%$ without PETAL.}
\label{tab:petal-bg-controls}
\begingroup
\scriptsize
\setlength{\tabcolsep}{1.6pt}
\renewcommand{\arraystretch}{1.18}
\begin{tabular*}{\linewidth}{@{\extracolsep{\fill}}lcccc@{}}
\toprule
Task & \shortstack{Ctrl 1: Real\\(Base $\mid$ PETAL)} & \shortstack{Ctrl 2: Episode\\(w/o $\mid$ w/ PETAL)} & \shortstack{Ctrl 3: Expert\\(w/o $\mid$ w/ PETAL)} & \shortstack{Ctrl 4: Handoff\\(w/o $\mid$ w/ PETAL)} \\
\midrule
Counterflow & $82.0{\to}83.0 \mid \mathbf{93.0{\to}96.5}$ & $40.7{\to}19.2 \mid \mathbf{60.2{\to}50.8}$ & $100{\to}62.0 \mid \mathbf{99.5{\to}97.0}$ & $100{\to}55.5 \mid \mathbf{99.5{\to}97.0}$ \\
Cube ($d{=}50$) & $78.0{\to}70.0 \mid \mathbf{78.0{\to}74.0}$ & $57.3{\to}36.7 \mid \mathbf{56.7{\to}42.0}$ & $98.0{\to}54.0 \mid \mathbf{98.0{\to}78.0}$ & $98.0{\to}58.0 \mid \mathbf{98.0{\to}80.0}$ \\
Two-room (med.) & $37.5{\to}15.6 \mid \mathbf{40.6{\to}25.0}$ & $15.6{\to}12.5 \mid \mathbf{31.3{\to}28.1}$ & $96.9{\to}62.5 \mid \mathbf{93.8{\to}78.1}$ & $100{\to}75.0 \mid \mathbf{100{\to}81.3}$ \\
PushT ($d{=}50$) & $56.0{\to}44.0 \mid \mathbf{54.0{\to}48.0}$ & $28.0{\to}20.0 \mid \mathbf{32.0{\to}26.0}$ & $74.0{\to}52.0 \mid \mathbf{76.0{\to}64.0}$ & $80.0{\to}60.0 \mid \mathbf{82.0{\to}72.0}$ \\
Button--Window & $10.0{\to}10.0 \mid 10.0{\to}8.3$ & $1.7{\to}1.7 \mid \mathbf{18.3{\to}15.0}$ & $33.3{\to}20.0 \mid \mathbf{48.3{\to}51.7}$ & $10.0{\to}6.7 \mid \mathbf{16.7{\to}16.7}$ \\
\bottomrule
\end{tabular*}
\endgroup
\end{table}

\textbf{Path-aggregated versus endpoint-only base cost.} In the PLDM tasks where PETAL's anchor replaces temporal path aggregation, Table~\ref{tab:petal-endpoint-control} compares the native path-aggregated goal cost (T0) with endpoint-only distance (T1) when both PETAL and online AM are disabled. Endpoint-only scoring changes success by $-3.13$ to $+1.17$ percentage points, improving Counterflow slightly while lowering the other three settings.

\begin{table}[!htbp]
\centering
\caption{\textbf{Path-aggregated versus endpoint-only local scoring without PETAL (\%).} Online AM is disabled under matched evaluation protocols; Counterflow averages three planning seeds and the remaining rows use one matched seed.}
\label{tab:petal-endpoint-control}
\begingroup\AMresulttable
\begin{tabular*}{\linewidth}{@{\extracolsep{\fill}}lcccc@{}}
\toprule
Task & Queries & T0 (Native cost) & T1 (Endpoint only) & T1 $-$ T0 (pp) \\
\midrule
Counterflow & 200 & 40.67 & \textbf{41.83} & $+1.17$ \\
Two-room & 64 & \textbf{10.94} & 7.81 & $-3.13$ \\
Maze Medium & 40 & \textbf{95.00} & 92.50 & $-2.50$ \\
Maze Hard & 40 & \textbf{82.50} & 80.00 & $-2.50$ \\
\bottomrule
\end{tabular*}
\endgroup
\end{table}
\FloatBarrier

\textbf{Isolating the learned effect encoder and internal PETAL components.} Holding world models, high-level planner, anchor definition, task queries, and execution budget fixed (with online AM disabled across all arms), Table~\ref{tab:petal-arp} compares the anchor alone (\textbf{A}, $\omega=0$), a frozen randomly initialized encoder of identical architecture whose comparison network is retrained from scratch on the original teacher data (\textbf{R}), and full trained PETAL (\textbf{P}). Table~\ref{tab:petal-design-choices} further evaluates replacing the learned metric with squared Euclidean distance (\textbf{FixedD}), replacing selective support $\kappa^*$ with uniform spatial weights (\textbf{Uniform}), and scoring all candidates without the top-128 shortlist (\textbf{NoSL}).

\begin{table}[!htbp]
\centering
\caption{\textbf{Learned versus random effect representation (\%).} Paired single-seed evaluations under matched budgets and queries; online AM is disabled throughout (full ExAbs with online AM reaches 13/60 = 21.67\% on Button--Window in Table~\ref{tab:constraint-success}). Reach-Wall follows Table~\ref{tab:constraint-success}'s within-budget criterion. Tables~\ref{tab:petal-arp}--\ref{tab:petal-design-choices} are fresh paired evaluations run in a separate batch from Table~\ref{tab:component-ablations}, so P differs slightly from the +PETAL column there (e.g., Counterflow 54.50\% vs.\ 56.50\%; Maze Hard 87.50\% vs.\ 85.00\%), while all arms within each table share identical planning seeds and runtime settings.}
\label{tab:petal-arp}
\begingroup\small\setlength{\tabcolsep}{3pt}\renewcommand{\arraystretch}{1.12}
\begin{tabular*}{\linewidth}{@{\extracolsep{\fill}}lccccc@{}}
\toprule
Task (queries) & A ($\omega{=}0$) & R (Random $\Phi$) & P (Learned PETAL) & P $-$ A (pp) & P $-$ R (pp) \\
\midrule
Reach-Wall (96) & 35/96 (36.46) & 41/96 (42.71) & \textbf{46/96 (47.92)} & $+11.46$ & $+5.21$ \\
Counterflow (200) & 85/200 (42.50) & 81/200 (40.50) & \textbf{109/200 (54.50)} & $+12.00$ & $+14.00$ \\
Button--Window (60) & 2/60 (3.33) & 0/60 (0.00) & \textbf{11/60 (18.33)} & $+15.00$ & $+18.33$ \\
Two-room (64) & 7/64 (10.94) & 3/64 (4.69) & \textbf{10/64 (15.63)} & $+4.69$ & $+10.94$ \\
PushT $d{=}50$ (50) & 14/50 (28.00) & 11/50 (22.00) & \textbf{16/50 (32.00)} & $+4.00$ & $+10.00$ \\
Maze Hard (40) & 34/40 (85.00) & 32/40 (80.00) & \textbf{35/40 (87.50)} & $+2.50$ & $+7.50$ \\
Cube $d{=}50$ (50) & 30/50 (60.00) & 28/50 (56.00) & \textbf{31/50 (62.00)} & $+2.00$ & $+6.00$ \\
\midrule
Total (560) & 207/560 (36.96) & 196/560 (35.00) & \textbf{258/560 (46.07)} & $+9.11$ & $+11.07$ \\
\bottomrule
\end{tabular*}
\endgroup
\end{table}

\begin{table}[!htbp]
\centering
\caption{\textbf{PETAL metric, spatial-support, and shortlist ablations (\%).} Online AM is disabled under matched evaluation protocols (Counterflow and PushT average three matched planning seeds; other rows use one matched seed). Each ablation is evaluated across the tasks whose adapter includes that mechanism: (a) learned metric versus squared Euclidean distance (\textbf{FixedD}) across all nine settings; (b) selective support $\kappa^*$ versus uniform spatial pooling (\textbf{Uniform}) across all six spatial-grid settings (LeWM uses flat vector latents on PushT and Cube); and (c) top-128 shortlist versus full-pool scoring (\textbf{NoSL}) across the four settings that configure a candidate shortlist (other adapters score all candidates by default).}
\label{tab:petal-design-choices}
\begingroup\footnotesize\setlength{\tabcolsep}{3pt}\renewcommand{\arraystretch}{1.12}
\begin{minipage}[t]{0.48\linewidth}
\centering
\textbf{(a) Learned metric vs.\ FixedD}\par\vspace{2pt}
\begin{tabular*}{\linewidth}{@{\extracolsep{\fill}}lcc@{}}
\toprule
Task & P & FixedD \\
\midrule
Reach-Wall & \textbf{47.92} & 46.88 \\
Counterflow & \textbf{56.17} & \textbf{56.17} \\
Two-room & \textbf{15.63} & 14.06 \\
PushT $d{=}50$ & \textbf{30.00} & 28.00 \\
PushT $d{=}75$ & \textbf{18.67} & \textbf{18.67} \\
Maze Medium & \textbf{95.00} & 92.50 \\
Maze Hard & \textbf{87.50} & 85.00 \\
Cube $d{=}50$ & 62.00 & \textbf{64.00} \\
Button--Window & \textbf{18.33} & \textbf{18.33} \\
\bottomrule
\end{tabular*}
\end{minipage}\hfill
\begin{minipage}[t]{0.48\linewidth}
\centering
\textbf{(b) Selective $\kappa^*$ vs.\ Uniform}\par\vspace{2pt}
\begin{tabular*}{\linewidth}{@{\extracolsep{\fill}}lcc@{}}
\toprule
Spatial-grid task & P & Uniform \\
\midrule
Reach-Wall & \textbf{47.92} & 44.79 \\
Counterflow & \textbf{56.17} & 53.67 \\
Two-room & \textbf{15.63} & 14.06 \\
Maze Medium & \textbf{95.00} & \textbf{95.00} \\
Maze Hard & \textbf{87.50} & 85.00 \\
Button--Window & \textbf{18.33} & 16.67 \\
\bottomrule
\end{tabular*}\par\vspace{4pt}
\textbf{(c) Shortlist vs.\ full pool (NoSL)}\par\vspace{2pt}
\begin{tabular*}{\linewidth}{@{\extracolsep{\fill}}lcc@{}}
\toprule
Shortlisted task & P & NoSL \\
\midrule
Counterflow & 56.17 & \textbf{57.33} \\
Maze Medium & \textbf{95.00} & 92.50 \\
Maze Hard & \textbf{87.50} & \textbf{87.50} \\
Button--Window & 18.33 & \textbf{20.00} \\
\bottomrule
\end{tabular*}
\end{minipage}
\endgroup
\end{table}
\FloatBarrier

\textbf{Full-state scorer.} To determine whether PETAL's gain comes from a source-relative transition effect rather than from any scorer trained by the same planner distillation, PETAL is compared with a full-state scorer (FS) under the protocol of Table~\ref{tab:petal-arp}. PETAL's learned branch represents the change relative to the source, whereas FS encodes the goal and each candidate endpoint as complete latent states. The anchor and the remaining training and evaluation settings match PETAL, and online AM is disabled.

\begin{table}[!htbp]
\centering
\caption{\textbf{Full-state scorer versus PETAL (\%).} Paired single-seed evaluations under the protocol of Table~\ref{tab:petal-arp}; online AM is disabled. FS encodes complete endpoint latents, while PETAL represents the source-relative change. The anchor and the remaining training and evaluation settings match.}
\label{tab:fs-scorer}
\begingroup\small\setlength{\tabcolsep}{3pt}\renewcommand{\arraystretch}{1.12}
\begin{tabular*}{\linewidth}{@{\extracolsep{\fill}}lccc@{}}
\toprule
Task (queries) & FS & PETAL & PETAL $-$ FS (pp) \\
\midrule
Reach-Wall (96) & 41/96 (42.71) & \textbf{46/96 (47.92)} & $+5.21$ \\
Counterflow (200) & 89/200 (44.50) & \textbf{109/200 (54.50)} & $+10.00$ \\
Two-room (64) & 2/64 (3.13) & \textbf{10/64 (15.63)} & $+12.50$ \\
PushT $d{=}50$ (50) & 12/50 (24.00) & \textbf{16/50 (32.00)} & $+8.00$ \\
Maze Hard (40) & 33/40 (82.50) & \textbf{35/40 (87.50)} & $+5.00$ \\
Cube $d{=}50$ (50) & 28/50 (56.00) & \textbf{31/50 (62.00)} & $+6.00$ \\
\bottomrule
\end{tabular*}
\endgroup
\end{table}

PETAL attains higher success than FS on all six tasks, by 5.00 to 12.50 percentage points (Table~\ref{tab:fs-scorer}). The two scorers share the distillation and the anchor and differ in the learned representation. Local control in ExAbs uses this source-relative change. The margin reaches 12.50 and 10.00 points on Two-room and Counterflow, where progress depends on committing to a feasible route, and remains 5.00 to 8.00 points on Reach-Wall, Maze Hard, PushT, and Cube. The source-relative representation used by ExAbs therefore selects executable actions more effectively than a complete endpoint state.
\FloatBarrier

\textbf{Executor-matching control.} To test coupling between AM and the deployed PETAL controller, we fix the world model, high-level model, PETAL controller, queries, budgets, and planning seeds, and swap only AM: \emph{Matched AM} is trained on closed-loop outcomes of the PETAL controller, whereas \emph{Anchor-label AM} is trained and calibrated on outcomes of the anchor-only controller (Table~\ref{tab:executor-matching}).

\begin{table}[!htbp]
\centering
\caption{\textbf{Executor-matched versus anchor-labeled AM deployed with PETAL (\%).} Fresh single-seed paired evaluations sharing world models, high-level models, queries, budgets, and planning seeds (Matched AM rates thus differ slightly from the primary evaluations in Tables~\ref{tab:constraint-success}--\ref{tab:results-4}).}
\label{tab:executor-matching}
\begingroup\AMresulttable
\begin{tabular*}{\linewidth}{@{\extracolsep{\fill}}lccc@{}}
\toprule
Setting & Anchor-label AM + PETAL & Matched AM + PETAL & Gain (pp) \\
\midrule
Counterflow & 50.50 (101/200) & \textbf{57.50 (115/200)} & $+7.00$ \\
Reach-Wall & 40.63 (39/96) & \textbf{45.83 (44/96)} & $+5.21$ \\
Two-room & 17.19 (11/64) & \textbf{21.88 (14/64)} & $+4.69$ \\
Cube $d{=}50$ & 60.00 (30/50) & \textbf{62.00 (31/50)} & $+2.00$ \\
\midrule
Total (410 episodes) & 44.15 (181/410) & \textbf{49.76 (204/410)} & $+5.61$ \\
\bottomrule
\end{tabular*}
\endgroup
\end{table}
\FloatBarrier

\textbf{Comparisons with trajectory-supervised policy hierarchies.} Table~\ref{tab:supervised-hierarchy-baselines} compares ExAbs across six environments (12 settings) against HIQL \citep{park2023hiql}, hierarchical SVL (HSVL; \citealp{nguimatsiatiofack2026svl}), and hierarchical goal-conditioned behavioral cloning (HGCBC; \citealp{gupta2020relay,park2023hiql}). All three baselines train high-level subgoal selectors and low-level actor policies purely offline for 500,000 gradient steps (batch size 256) on the same trajectories, frozen visual encoders, proprioceptive channels, and evaluation budgets as ExAbs, whereas ExAbs trains no actor policy and plans over frozen world models (PETAL is distilled on offline states without environment execution, and preparation-stage controller rollouts are used only to fit AM).

\begin{table}[!htbp]
\centering
\caption{\textbf{Comparison with trajectory-supervised hierarchical policy learners (\%).} Cube and PushT report mean $\pm$ SD over three seeds; fixed-set tasks follow the sealed evaluation sets of Table~\ref{tab:fixed-counts}. $^{\dagger}$Entries from Table~\ref{tab:results-1}. $^{\ddagger}$Maze HGCBC did not train reliably under its state-encoder adaptation ($\le 5\%$); values are shown in parentheses for completeness and excluded from comparisons.}
\label{tab:supervised-hierarchy-baselines}
\begingroup\small\setlength{\tabcolsep}{4pt}\renewcommand{\arraystretch}{1.12}
\begin{tabular*}{\linewidth}{@{\extracolsep{\fill}}lcccc@{}}
\toprule
Environment & HIQL & HSVL & HGCBC & ExAbs \\
\midrule
Maze Easy & $85.00^{\dagger}$ & 60.00 & $(5.00)^{\ddagger}$ & \textbf{100.00} \\
Maze Medium & $62.50^{\dagger}$ & 40.00 & $(5.00)^{\ddagger}$ & \textbf{97.50} \\
Maze Hard & $42.50^{\dagger}$ & 5.00 & $(0.00)^{\ddagger}$ & \textbf{90.00} \\
Counterflow & 17.50 & 36.00 & 14.00 & \textbf{54.50} \\
Two-room & 6.25 & \textbf{28.13} & 4.69 & 20.31 \\
Reach-Wall & 68.75 & 25.00 & \textbf{88.54} & 45.83 \\
\addlinespace[2pt]
Cube $d{=}25$ & $62.7\pm5.8$ & $59.3\pm1.2$ & $56.0\pm0.0$ & $\mathbf{68.7}\pm3.1$ \\
Cube $d{=}50$ & $46.0\pm5.3$ & $\mathbf{66.0}\pm6.0$ & $54.0\pm3.5$ & $59.3\pm6.4$ \\
Cube $d{=}75$ & $52.7\pm3.1$ & $64.7\pm6.4$ & $60.0\pm3.5$ & $\mathbf{72.7}\pm4.6$ \\
\addlinespace[2pt]
PushT $d{=}25$ & $56.0\pm4.0$ & $56.0\pm4.0$ & $42.0\pm14.0$ & $\mathbf{83.3}\pm3.1$ \\
PushT $d{=}50$ & $35.3\pm4.2$ & $\mathbf{52.0}\pm4.0$ & $38.0\pm7.2$ & $40.7\pm2.5$ \\
PushT $d{=}75$ & $30.7\pm6.4$ & $\mathbf{46.7}\pm1.2$ & $26.7\pm2.3$ & $24.0\pm3.5$ \\
\bottomrule
\end{tabular*}
\endgroup
\end{table}
\FloatBarrier

\FloatBarrier
\Needspace{12\baselineskip}
\section{Qualitative execution sequences}
\label{app:sequences}

\subsection{Reading the simulation sequences}
\label{app:sequence-reading}
\begin{figure}[H]
  \centering
  \includegraphics[width=\linewidth]{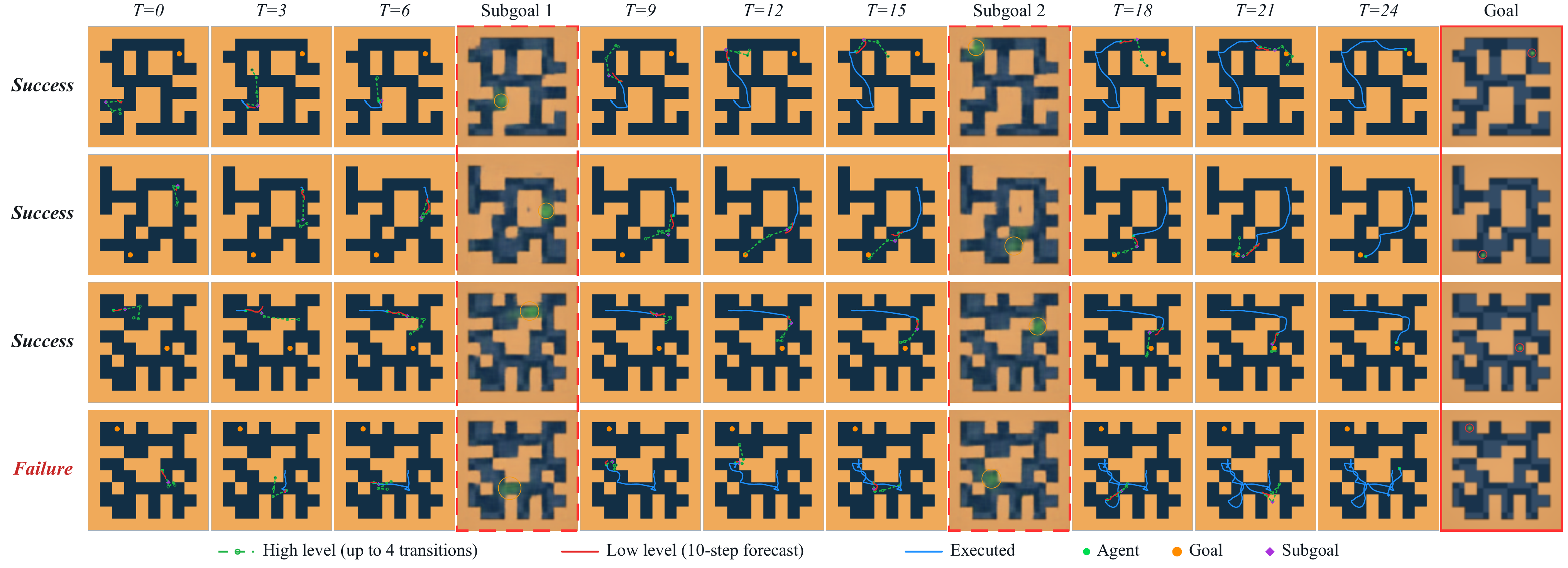}
  \caption{\textbf{Maze successes and failure.} Green dashed routes show up to four predicted macro-transitions, red routes show ten-step low-level forecasts, and blue routes show execution. Purple diamonds mark issued waypoints. Green and orange dots mark the agent and goal. Forecast positions use a shared trained readout. Straight lines connect predicted macro-states in temporal order.}
  \label{fig:seq-maze}
\end{figure}

\begin{figure}[H]
  \centering
  \includegraphics[width=\linewidth]{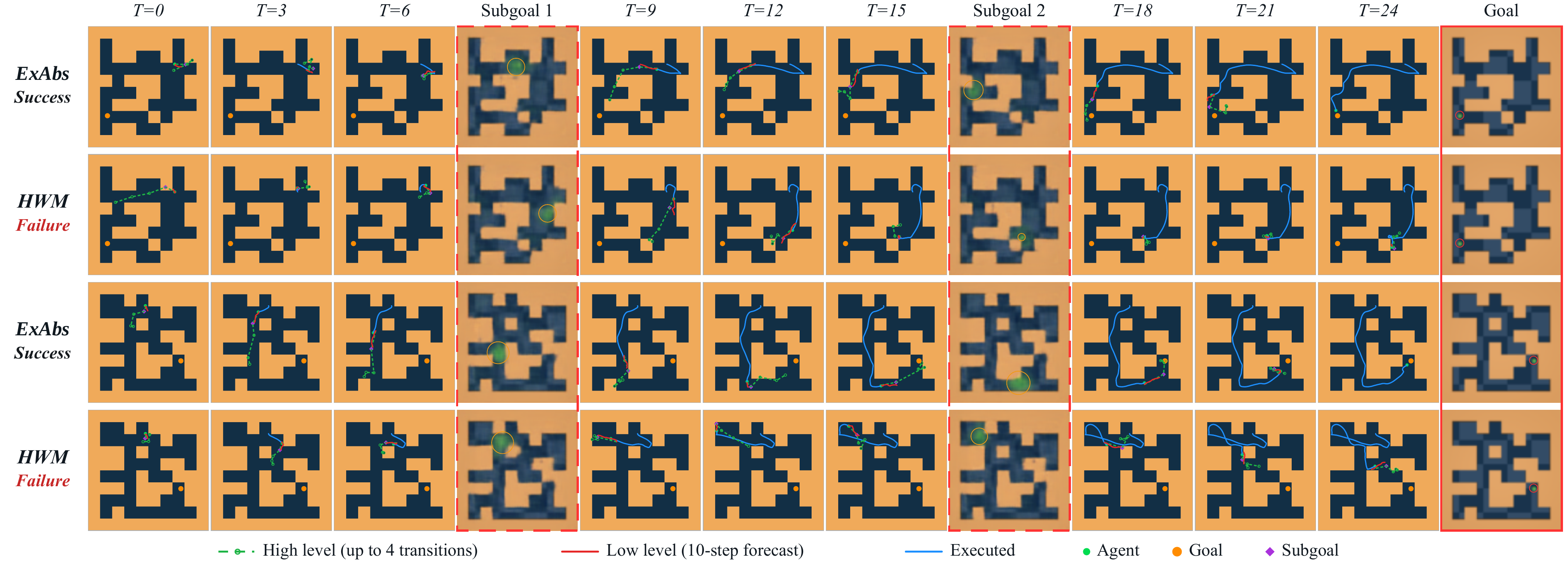}
  \caption{\textbf{Maze paired comparisons.} ExAbs follows the intervening passages to the goal, while the paired HWM executions remain unsuccessful within budget. Route colors follow Figure~\ref{fig:seq-maze}. The common display windows end at the first success of ExAbs.}
  \label{fig:seq-maze-pairs}
\end{figure}

\begin{figure}[H]
  \centering
  \includegraphics[width=\linewidth]{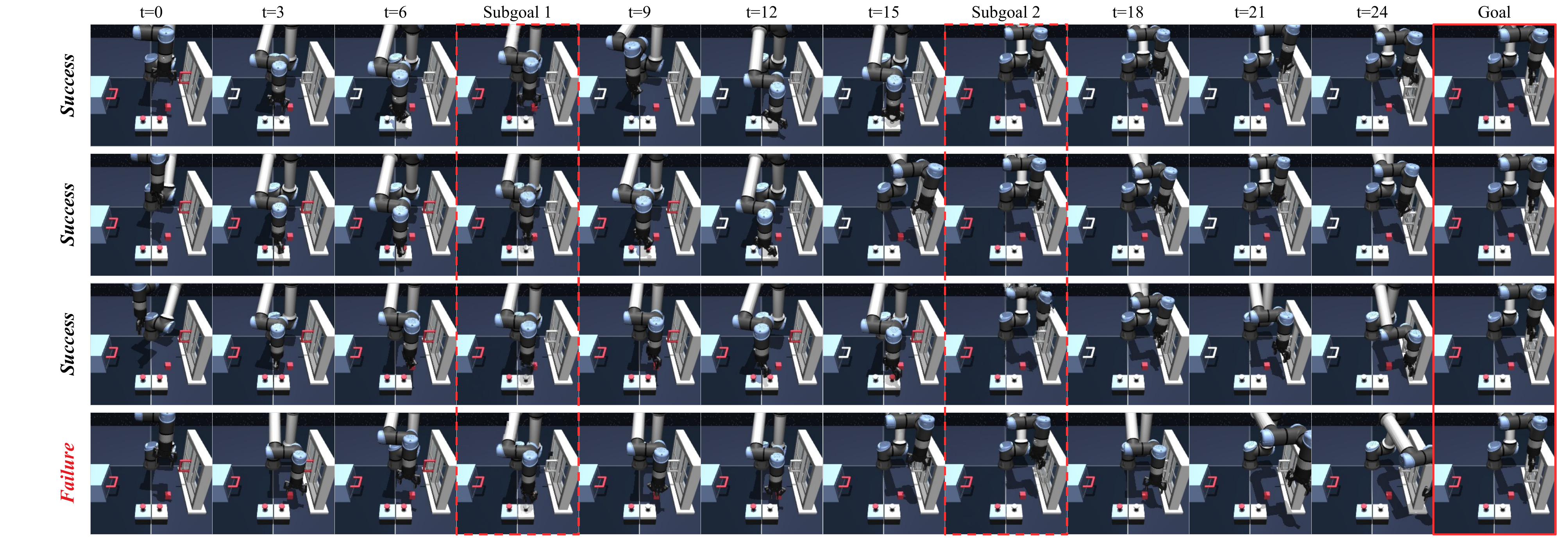}
  \caption{\textbf{Button--Window successes and failure.} Successful sequences progress from pressing the unlocking button to moving the window toward its target. The failed sequence predicts states near the relevant objects but does not complete the operation. Outcomes follow the simulator's lock and window states.}
  \label{fig:seq-button-window}
\end{figure}

\begin{figure}[H]
  \centering
  \includegraphics[width=\linewidth]{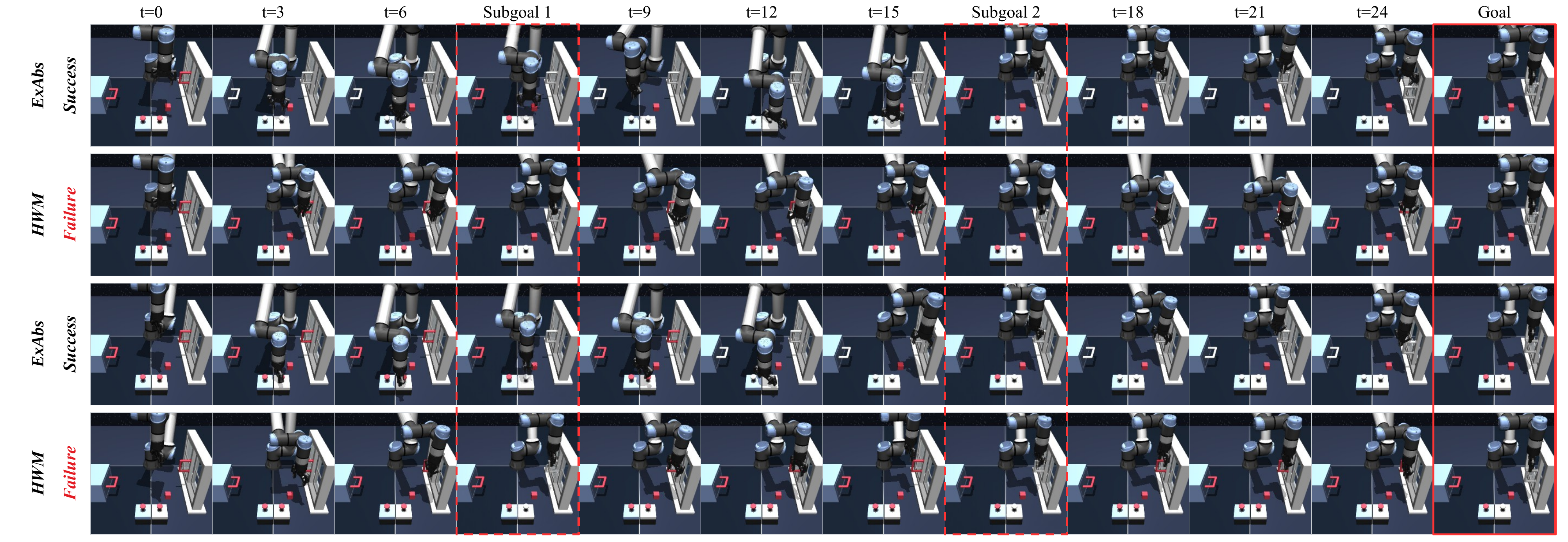}
  \caption{\textbf{Button--Window paired comparisons.} ExAbs completes the prerequisite button interaction and the subsequent window movement, while HWM remains unsuccessful over the complete budget. Each row includes its method's predicted waypoints. Paired rows share initial states, goals, and observed time points.}
  \label{fig:seq-button-window-pairs}
\end{figure}

\begin{figure}[H]
  \centering
  \includegraphics[width=\linewidth]{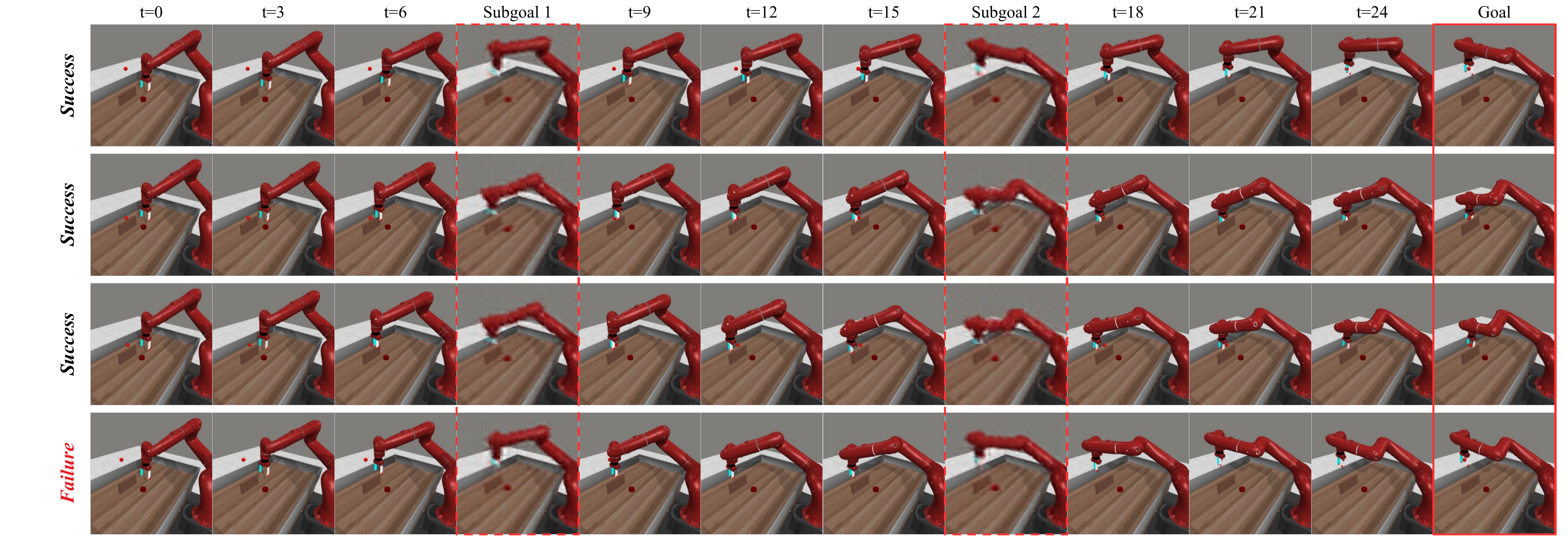}
  \caption{\textbf{Reach-Wall successes and failure.} Successful executions move the end effector across the wall into the target region. Success denotes the first satisfaction of the goal condition within budget. Decoded waypoints show requested states, and observed frames in successful rows show the end effector's passage across the wall.}
  \label{fig:seq-reachwall}
\end{figure}

\begin{figure}[H]
  \centering
  \includegraphics[width=\linewidth]{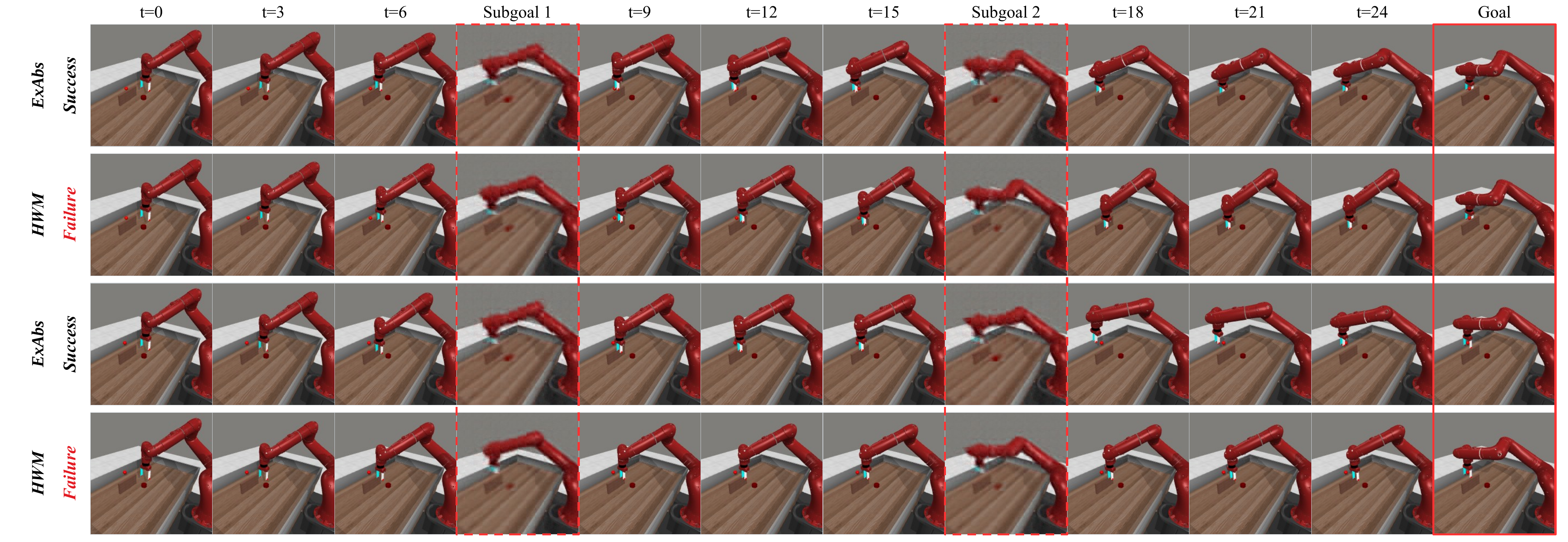}
  \caption{\textbf{Reach-Wall paired comparisons.} Both ExAbs executions cross the wall and reach the target, whereas neither HWM execution crosses the wall within budget. Success follows the first-hit criterion of Appendix~\ref{app:H.1}.}
  \label{fig:seq-reachwall-pairs}
\end{figure}

\begin{figure}[H]
  \centering
  \includegraphics[width=\linewidth]{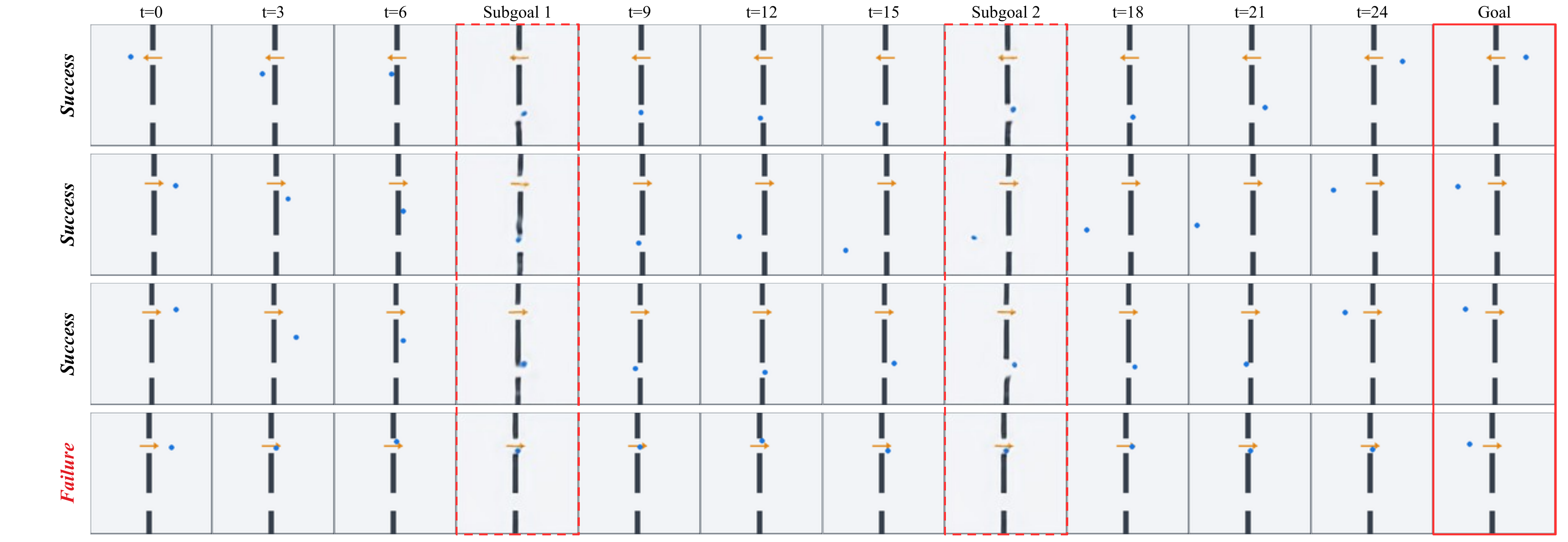}
  \caption{\textbf{Two-room successes and failure.} ExAbs traverses the accessible passage to reach the other room. The final phase of the task budget uses direct-goal low-level control. The failed sequence remains incomplete within budget.}
  \label{fig:seq-tworoom}
\end{figure}

\begin{figure}[H]
  \centering
  \includegraphics[width=\linewidth]{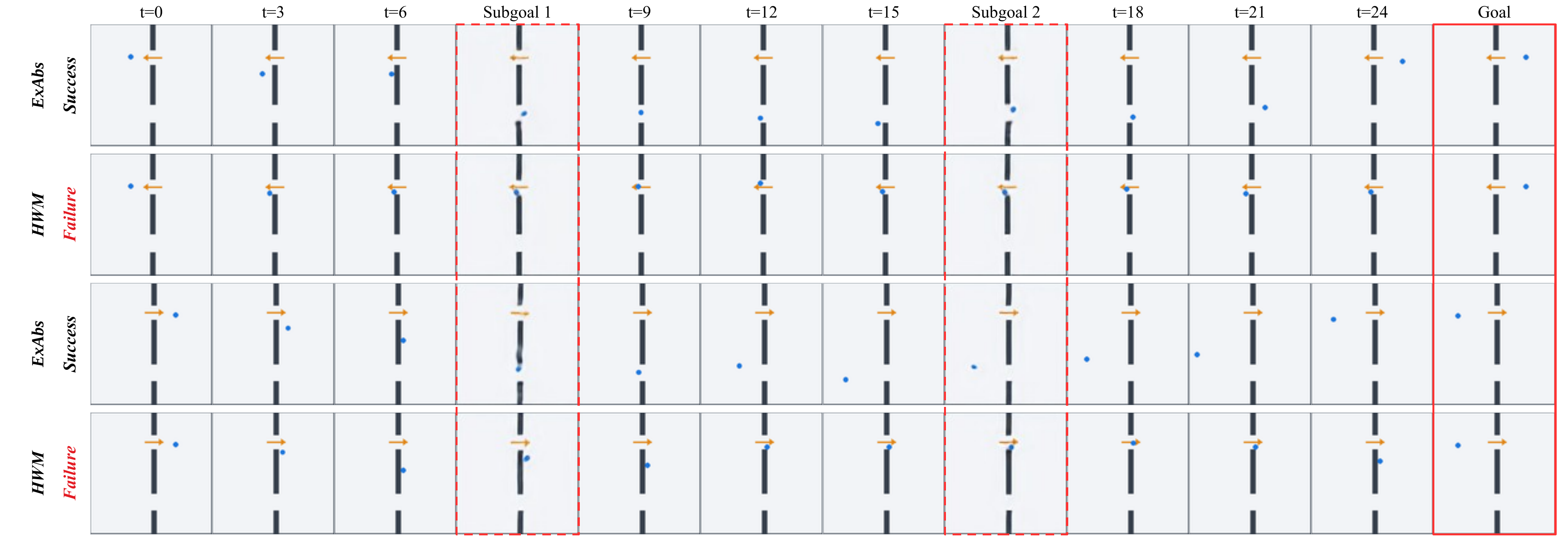}
  \caption{\textbf{Two-room paired comparisons.} ExAbs uses the accessible passage, while HWM remains near the wall and one-way-door region. Execution switches to direct-goal low-level control in the final phase of the task budget.}
  \label{fig:seq-tworoom-pairs}
\end{figure}

\begin{figure}[H]
  \centering
  \includegraphics[width=\linewidth]{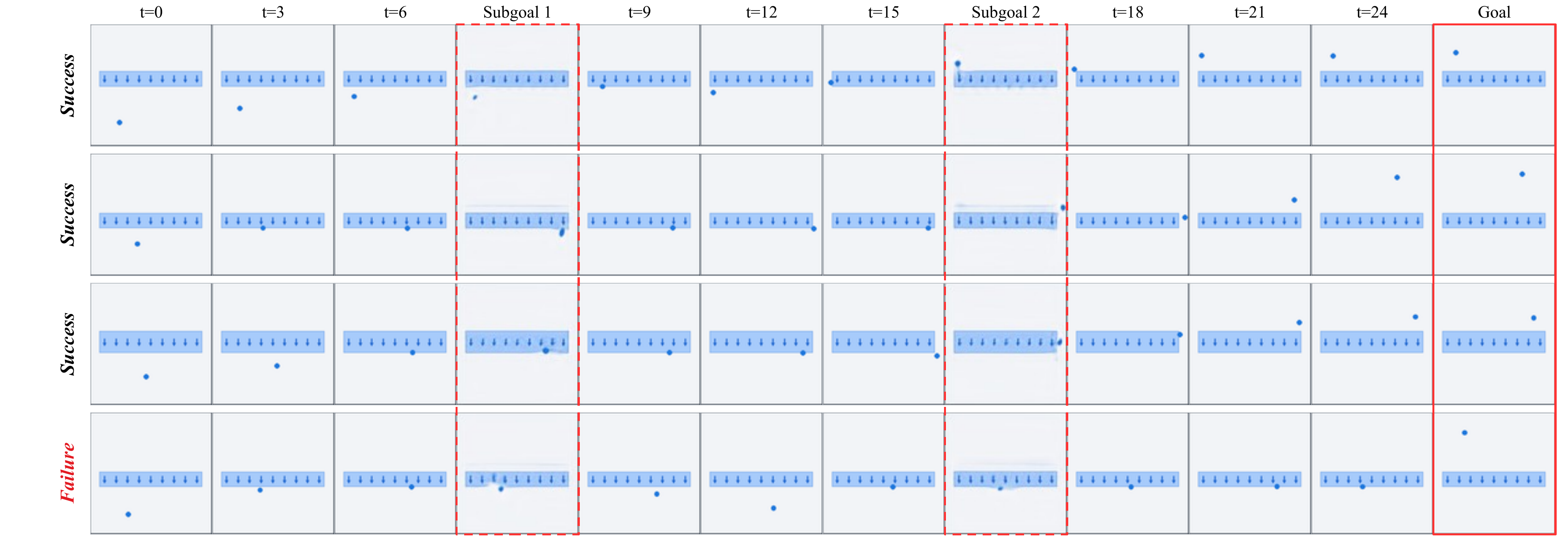}
  \caption{\textbf{Counterflow successes and failure.} The current acts inside the blue band, while narrow side passages permit progress toward the goal. The successful ExAbs sequences approach and traverse these passages. The failed sequence remains incomplete at the end of its budget.}
  \label{fig:seq-counterflow}
\end{figure}

\begin{figure}[H]
  \centering
  \includegraphics[width=\linewidth]{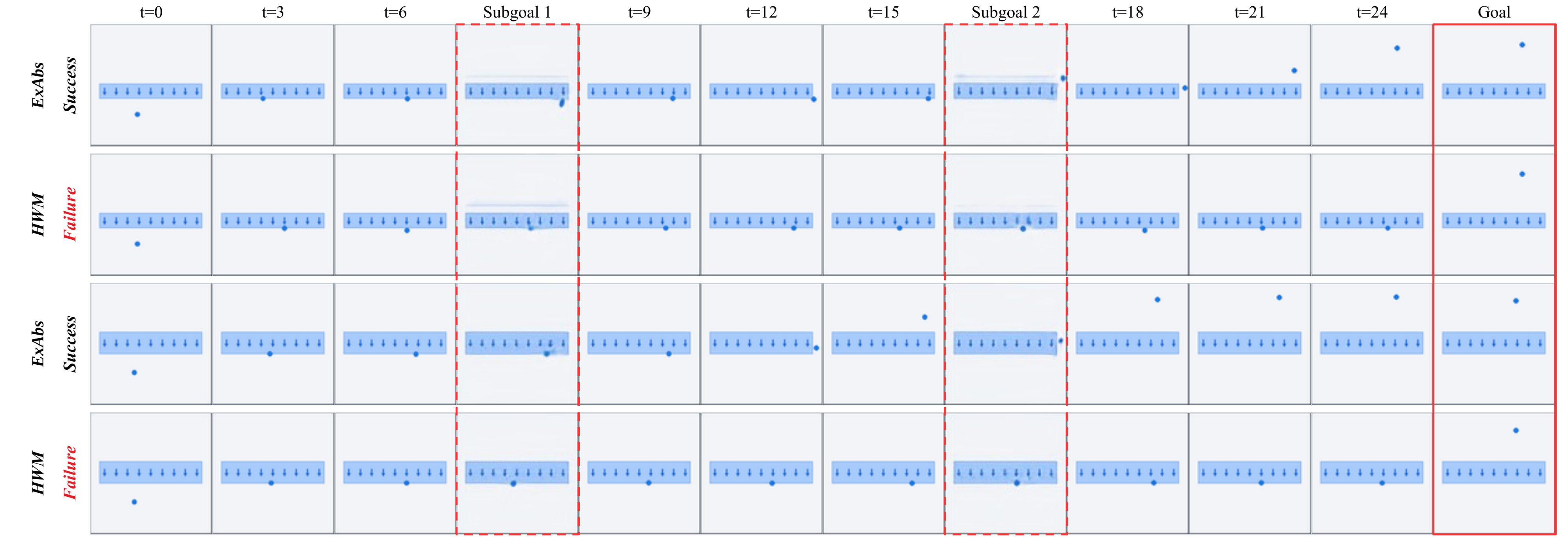}
  \caption{\textbf{Counterflow paired comparisons.} ExAbs progresses through the side passages, whereas HWM remains near the lower edge of the current band. The final phase uses direct-goal low-level control.}
  \label{fig:seq-counterflow-pairs}
\end{figure}

\begin{figure}[H]
  \centering
  \includegraphics[width=\linewidth]{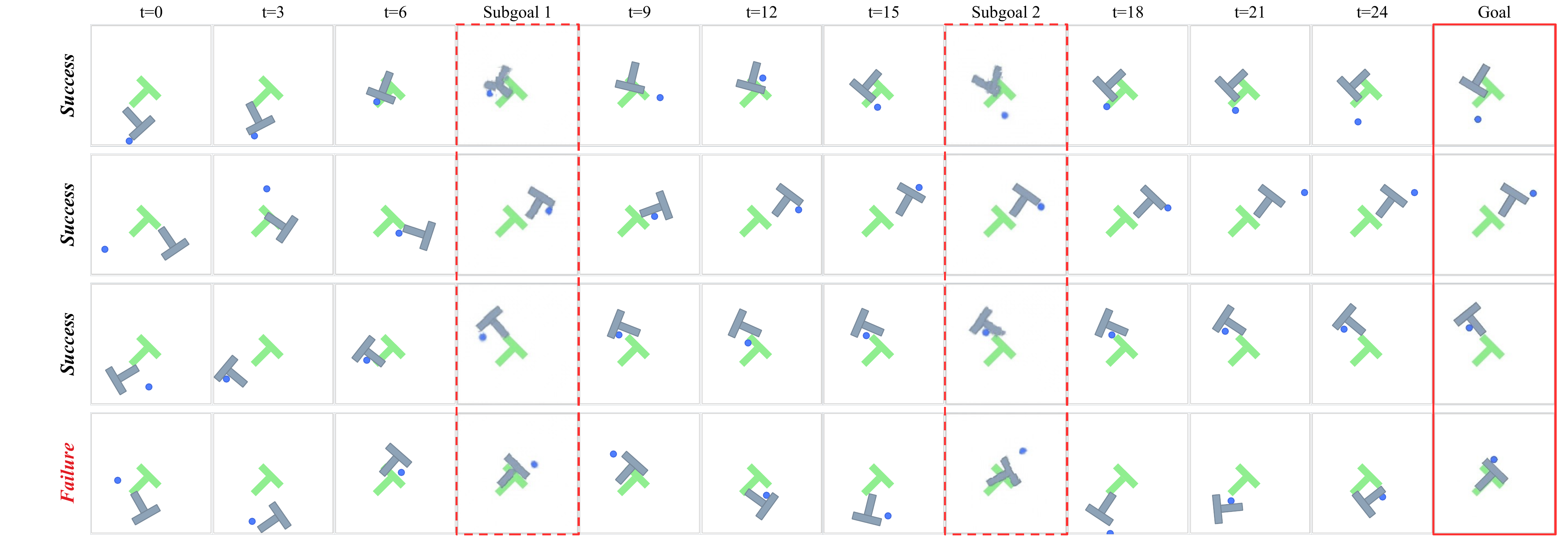}
  \caption{\textbf{PushT successes and failure.} The pusher establishes contact and translates or rotates the object toward the task goal. The fixed green silhouette is a scene reference, while the final goal column specifies the requested state.}
  \label{fig:seq-pusht}
\end{figure}

\begin{figure}[H]
  \centering
  \includegraphics[width=\linewidth]{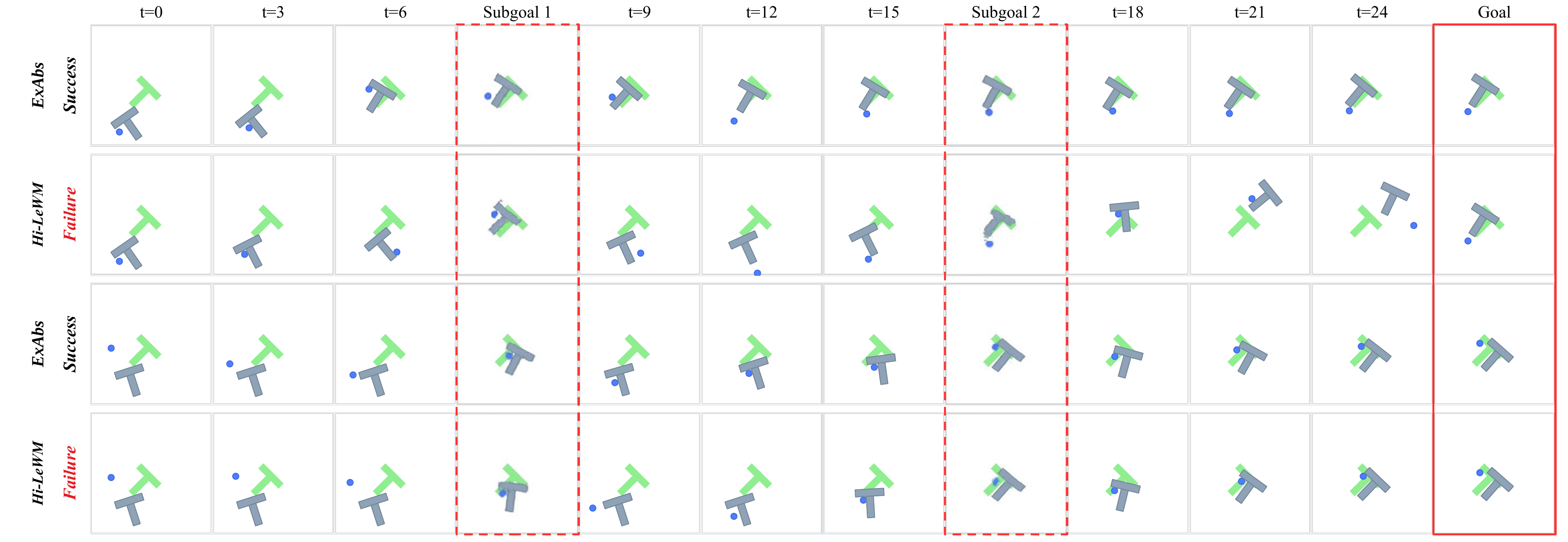}
  \caption{\textbf{PushT paired comparisons.} Hi-LeWM is the HWM-style hierarchy over LeWM. In the second pair, Hi-LeWM approaches the goal but remains outside the success tolerance. Observations and goal images are rendered from recorded physical states, and the waypoints are decoded predictions.}
  \label{fig:seq-pusht-pairs}
\end{figure}

\begin{figure}[H]
  \centering
  \includegraphics[width=\linewidth]{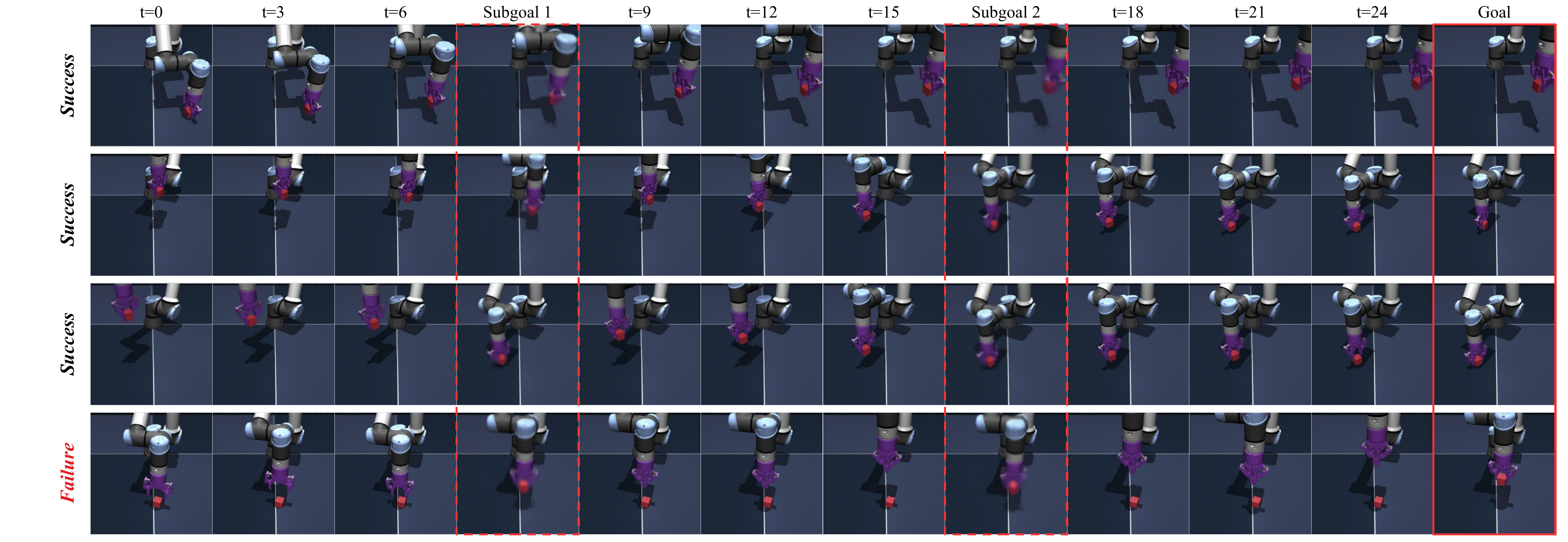}
  \caption{\textbf{Cube successes and failure.} These examples start with the red cube already held. Successful executions transport it to the target. In the failed example, object transport does not follow the gripper motion through to completion.}
  \label{fig:seq-cube}
\end{figure}

\begin{figure}[H]
  \centering
  \includegraphics[width=\linewidth]{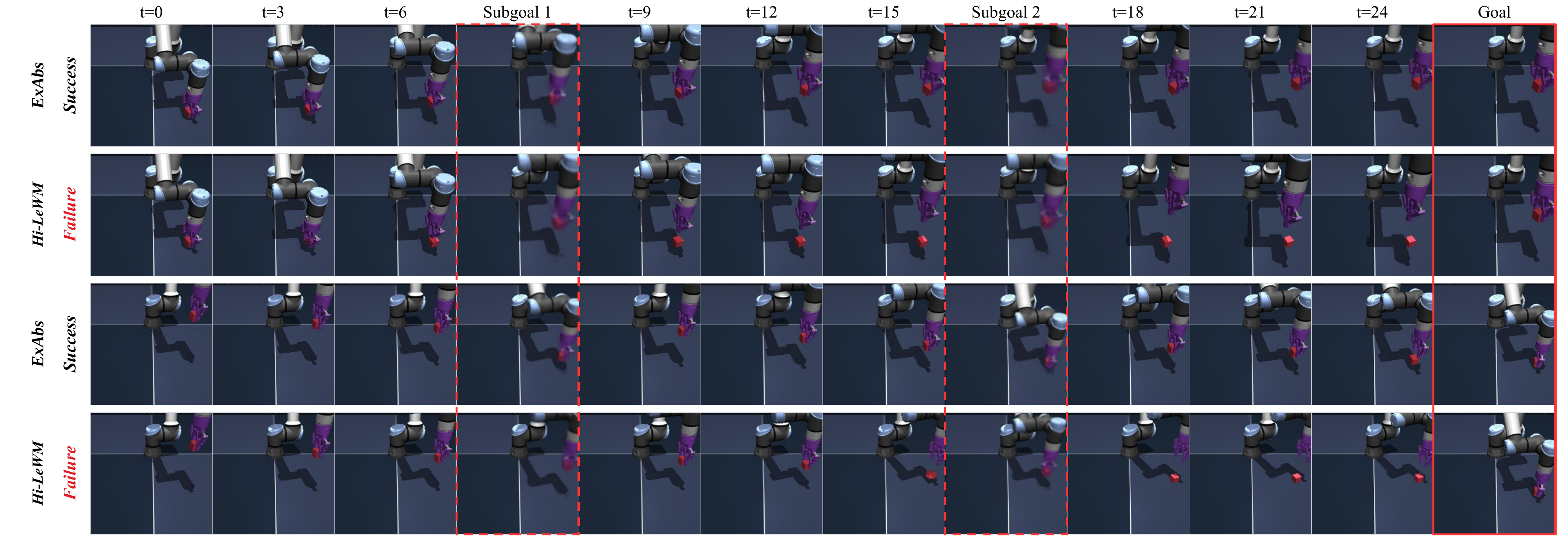}
  \caption{\textbf{Cube paired comparisons.} ExAbs completes the held-object transfers, while the Hi-LeWM counterparts remain unsuccessful within the full budget. Hi-LeWM is the HWM-style hierarchy over LeWM. Both methods use the same frozen decoder for the full-state waypoints.}
  \label{fig:seq-cube-pairs}
\end{figure}

Figures~\ref{fig:seq-maze}--\ref{fig:seq-cube-pairs} show selected executions from the seven simulated tasks. Each task has one block containing three selected successes and one failure of ExAbs, followed by two task-matched comparisons with ExAbs above the hierarchical baseline. Each row contains nine observed states or route snapshots, two reconstructions of high-level waypoints issued to the controller, and the task goal. Red dashed frames (columns labeled Subgoal) identify waypoints, and red solid frames identify goals. Waypoint images decode full-state latents with a frozen, visualization-only decoder shared within each task.

\begin{figure}[H]
\centering
\includegraphics[width=0.96\linewidth]{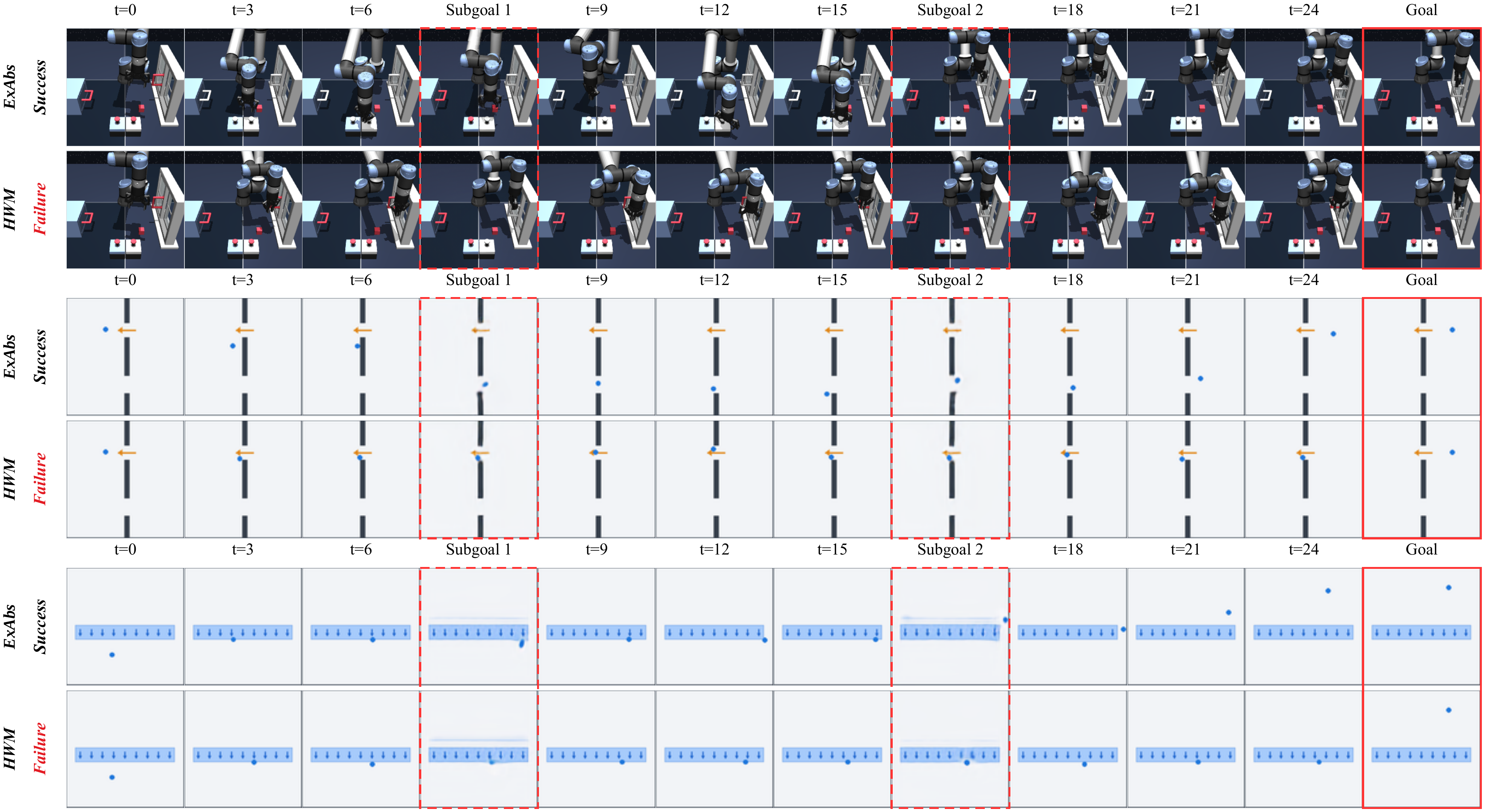}
\caption{\textbf{Execution under sequential and navigation constraints.} Button--Window, Two-room, and Counterflow, from top to bottom. Each pair shows ExAbs above HWM from matched starts and goals. Red dashed columns are reconstructed subgoals; other frames are observations. Time is normalized to the displayed window.}
\label{fig:paired-constraints}
\end{figure}

Display time is normalized to each shown window. The two methods in each pair use the same original observation times over a common window ending at the first success of ExAbs. Baseline failure is determined over the complete original evaluation budget. Waypoint columns show representative planner outputs placed for readability; intermediate replanning outputs are not shown. Figure~\ref{fig:paired-constraints} collects the paired Button--Window, Two-room, and Counterflow executions discussed in Section~\ref{sec:results-reach}.

\setcounter{topnumber}{3}
\setcounter{totalnumber}{3}

\Needspace{18\baselineskip}
\subsection{Physical-robot sequences}
\label{app:robot-sequences}
Figures~\ref{fig:robot-task1-sequences}--\ref{fig:robot-task3-sequences} show selected executions complementing the aggregate results in Table~\ref{tab:robot-success}. Red dashed frames mark model-predicted subgoals reconstructed by a frozen decoder used only for visualization; red solid frames contain deployment goal images. Other frames are observations. Normalized time labels refer to the first row; other rows align by action order and stage rather than elapsed time.

\begingroup
\setlength{\intextsep}{4pt}
\begin{figure}[!htbp]
  \centering
  \includegraphics[page=1,width=0.90\linewidth]{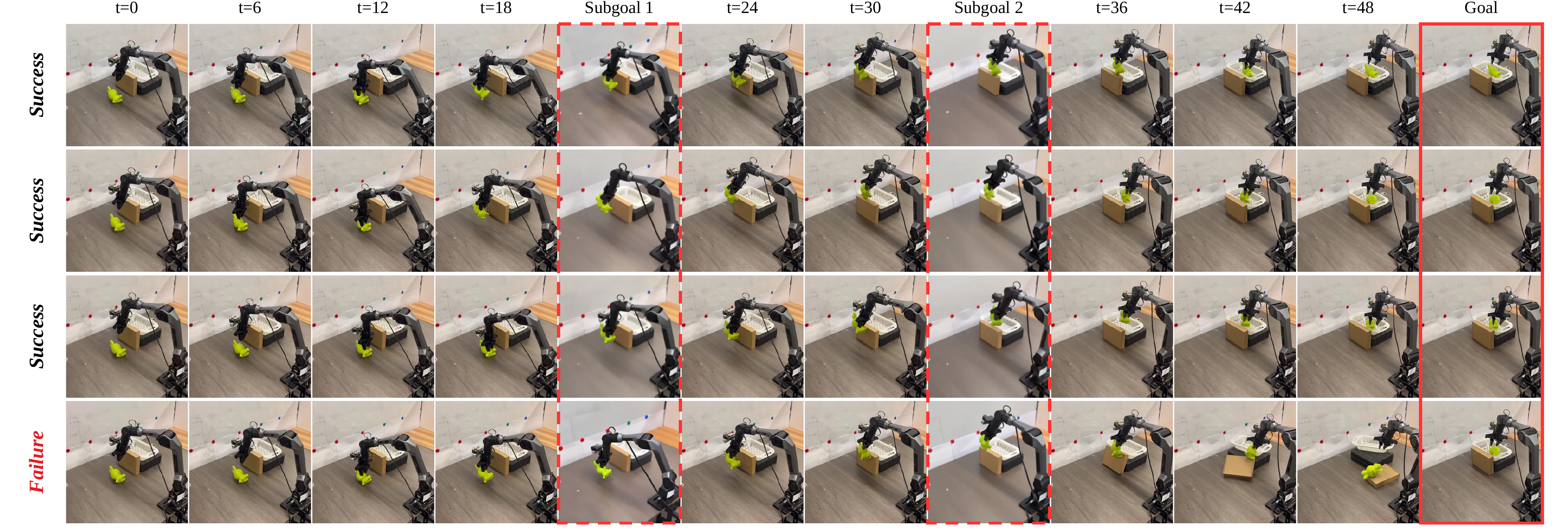}
  \caption{\textbf{Basket transfer.} Three selected successes and one failure.}
  \label{fig:robot-task1-sequences}
\end{figure}
\begin{figure}[!htbp]
  \centering
  \includegraphics[page=1,width=0.90\linewidth]{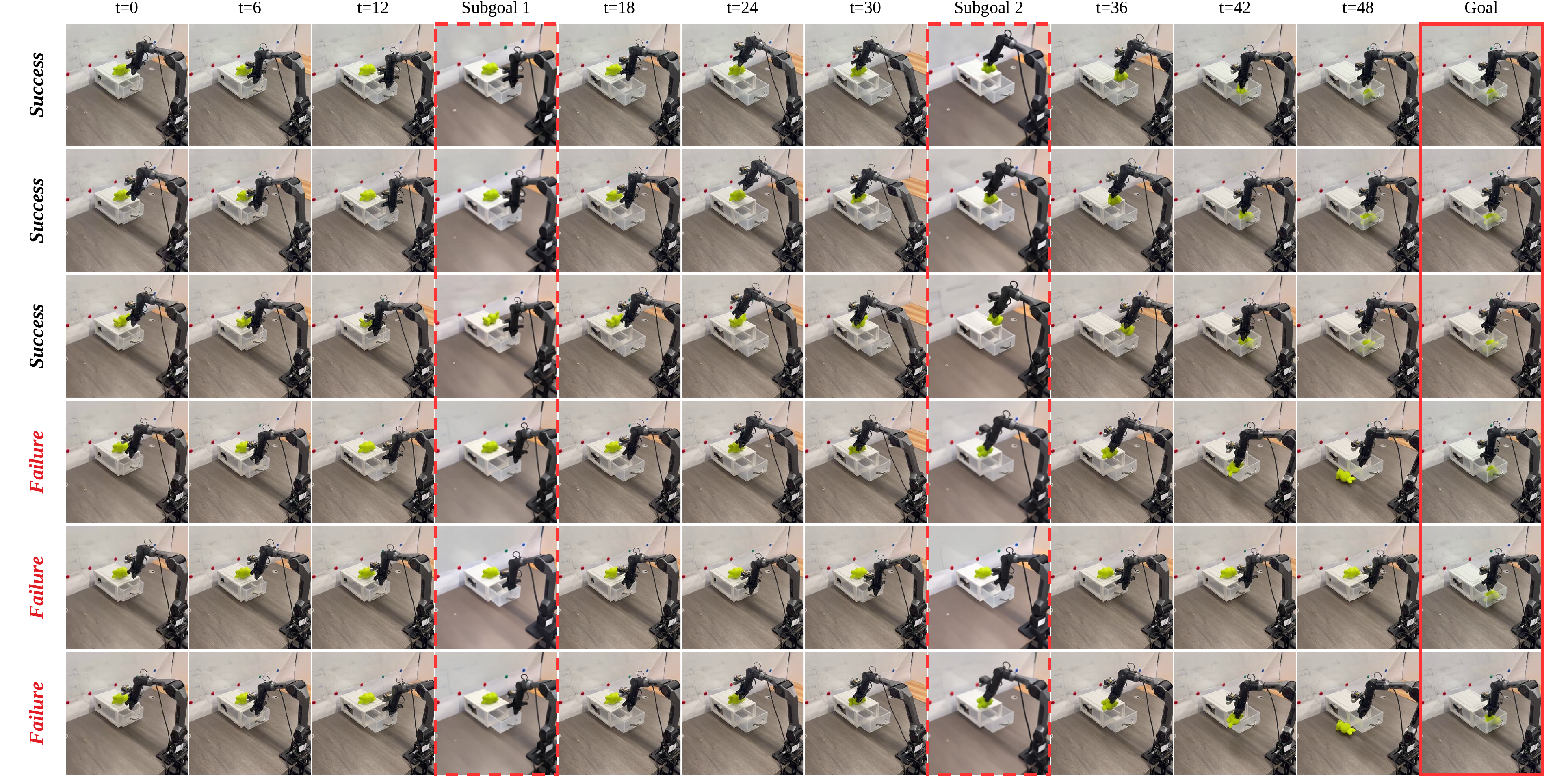}
  \caption{\textbf{Drawer loading.} Three selected successes and three failures.}
  \label{fig:robot-task2-sequences}
\end{figure}
\begin{figure}[!htbp]
  \centering
  \includegraphics[page=1,width=0.90\linewidth]{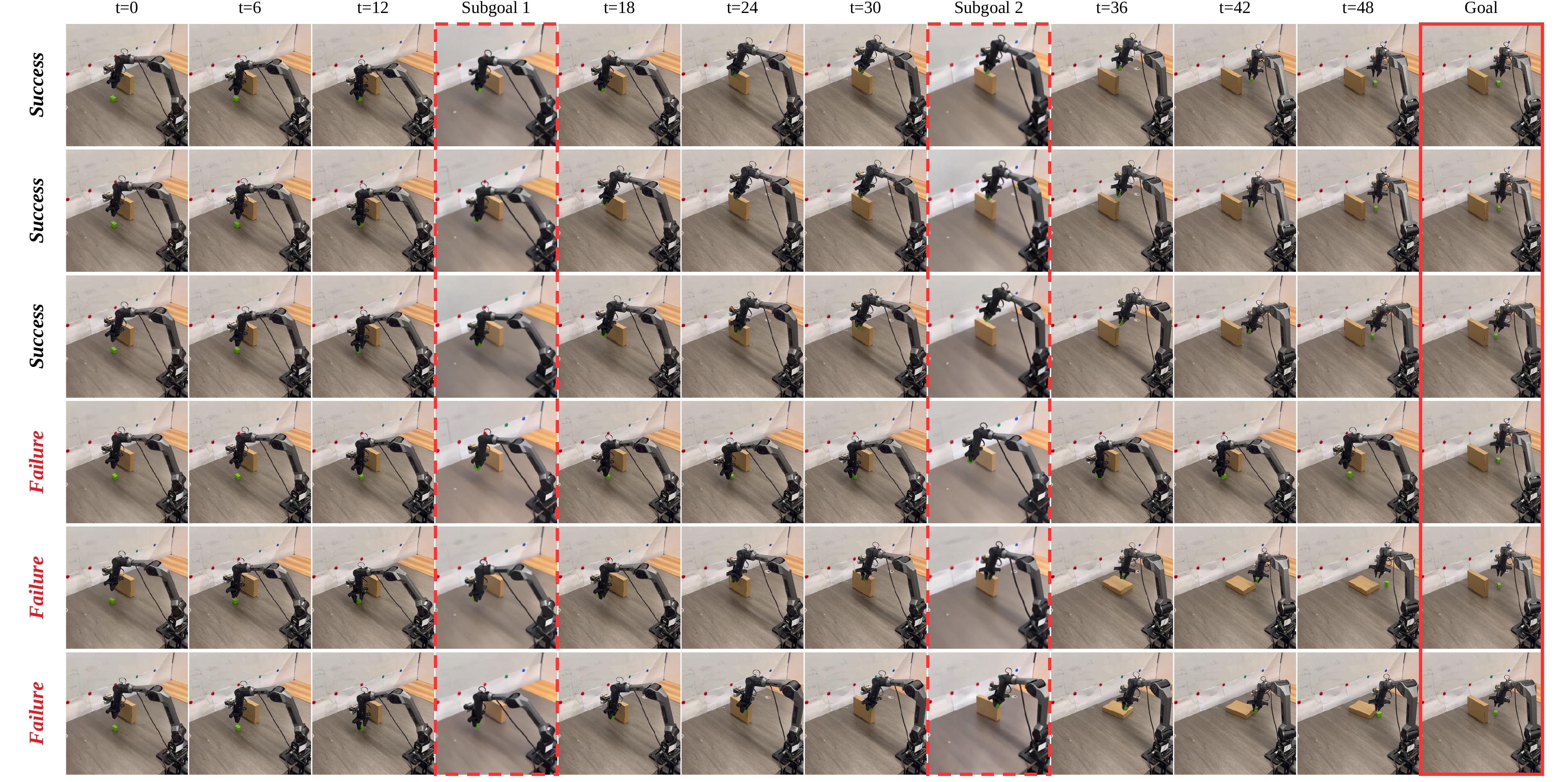}
  \caption{\textbf{Raised transfer.} Three selected successes and three failures.}
  \label{fig:robot-task3-sequences}
\end{figure}
\endgroup

\FloatBarrier

\end{document}